\documentclass[10pt,twocolumn,letterpaper]{article}
\usepackage[pagenumbers]{cvpr}

\usepackage{cuted} %

\usepackage{currfile} %

\usepackage{caption} %

\usepackage{microtype}

\usepackage{multirow}

\usepackage[T1]{fontenc}
\usepackage{needspace}
\usepackage{stfloats}
\usepackage{catchfilebetweentags}
\usepackage{amsmath,amssymb,graphicx,booktabs,array,tabularx,longtable,xcolor,capt-of,placeins}
\usepackage{colortbl}
\definecolor{cvprblue}{HTML}{2275B9}
\usepackage[pagebackref,breaklinks,colorlinks,allcolors=cvprblue]{hyperref}
\def\confName{CVPR}
\def\confYear{2027}
\newcommand{\bench}{CounterPlay}
\newif\ifshowdrafttables
\showdrafttablesfalse

\definecolor{expectedcolor}{HTML}{A65316}

\newcommand{\takeaway}[2]{\par\vspace{2pt}\noindent\fcolorbox{cvprblue}{blue!3}{\parbox{0.94\linewidth}{\small\textbf{#1} #2}}\par\vspace{2pt}}
\newcounter{takeaway}
\newcounter{subtakeaway}[takeaway]
\renewcommand{\thesubtakeaway}{\thetakeaway.\arabic{subtakeaway}}
\newcommand{\numberedtakeaway}[3]{\takeaway{\refstepcounter{takeaway}\label{#1}Takeaway~\thetakeaway: #2}{#3}}
\newcommand{\diagnostictakeaway}[3]{\takeaway{\refstepcounter{subtakeaway}\label{#1}Takeaway~\thesubtakeaway: #2}{#3}}
\title{Who Stole My Gravity? Probing Frontier Models Beyond Conventional Play}
\author{%
  \normalfont\normalsize Mingyu Zhang\textsuperscript{1,2,*}\hspace{0.85em} Yan Li\textsuperscript{1,*}\hspace{0.85em} Yanjie Chen\textsuperscript{1}\hspace{0.85em} Siyuan Chen\textsuperscript{1,\ensuremath{\diamond}}\hspace{0.85em} Tianxi Tan\textsuperscript{1,2}\\[2pt]
  \normalfont\normalsize Yuxiang Wu\textsuperscript{1}\hspace{0.85em} Mohan Chen\textsuperscript{1}\hspace{0.85em} Tianhao Cai\textsuperscript{1,\ensuremath{\diamond}}\hspace{0.85em} Bowen Ma\textsuperscript{1}\hspace{0.85em} Youbin He\textsuperscript{1,\ensuremath{\diamond}}\\[2pt]
  \normalfont\normalsize Kexuan Zhou\textsuperscript{1,\ensuremath{\diamond}}\hspace{0.85em} Jiaxin Li\textsuperscript{1,2}\hspace{0.85em} Cewu Lu\textsuperscript{1,2}\hspace{0.85em} Yong-Lu Li\textsuperscript{1,2,\ensuremath{\dagger}}\\[5pt]
  \small\textsuperscript{1}Shanghai Jiao Tong University\qquad \textsuperscript{2}Shanghai Innovation Institute\\[2pt]
  {\small \href{mailto:sjtuzmy2003@sjtu.edu.cn}{\nolinkurl{sjtuzmy2003@sjtu.edu.cn}}\qquad
  \href{mailto:yonglu_li@sjtu.edu.cn}{\nolinkurl{yonglu_li@sjtu.edu.cn}}}\\[2pt]
  {\small \textsuperscript{*}Equal contribution\qquad \textsuperscript{\ensuremath{\dagger}}Corresponding author}%
}
\begin{document}
\raggedbottom
\maketitle
\begingroup
\renewcommand{\thefootnote}{\ensuremath{\diamond}}
\footnotetext[1]{Contributions were made during internships at Shanghai Jiao Tong University.}
\endgroup
\begin{abstract}
As frontier models become increasingly capable agents, how far can they adapt through interaction when task demands or world dynamics change?
Existing benchmarks reveal both progress and limitations, but scores on familiar tasks alone do not distinguish strategy reuse from adaptation through interaction.
To probe this distinction, we introduce \bench{}, an interaction benchmark of 615 tasks across 108 video games.
Its diagnostic subset pairs changes to mechanics, goals, and constraints within visually and operationally complex games.
Here, matched comparisons connect performance changes to task conditions, available feedback, and response time, providing a basis for diagnosing failures.
Among six frontier models, GPT-6 Astra leads overall, yet even the strongest models remain far below human performance in counterfactual adaptation, rapid reaction, and long-term memory.
Yet these gaps conceal retained abilities: with prior context available, leading models follow early requirements despite intervening tasks.
Moreover, slowdown, feedback-retaining retries, and exploration-refined code recover some initial failures.
Together, these findings make capability boundaries testable under changing conditions, connecting failure diagnosis to concrete targets for improving interactive intelligence.

\end{abstract}
\begin{figure}[t]
\vspace{-10pt}
\centering\includegraphics[width=\linewidth]{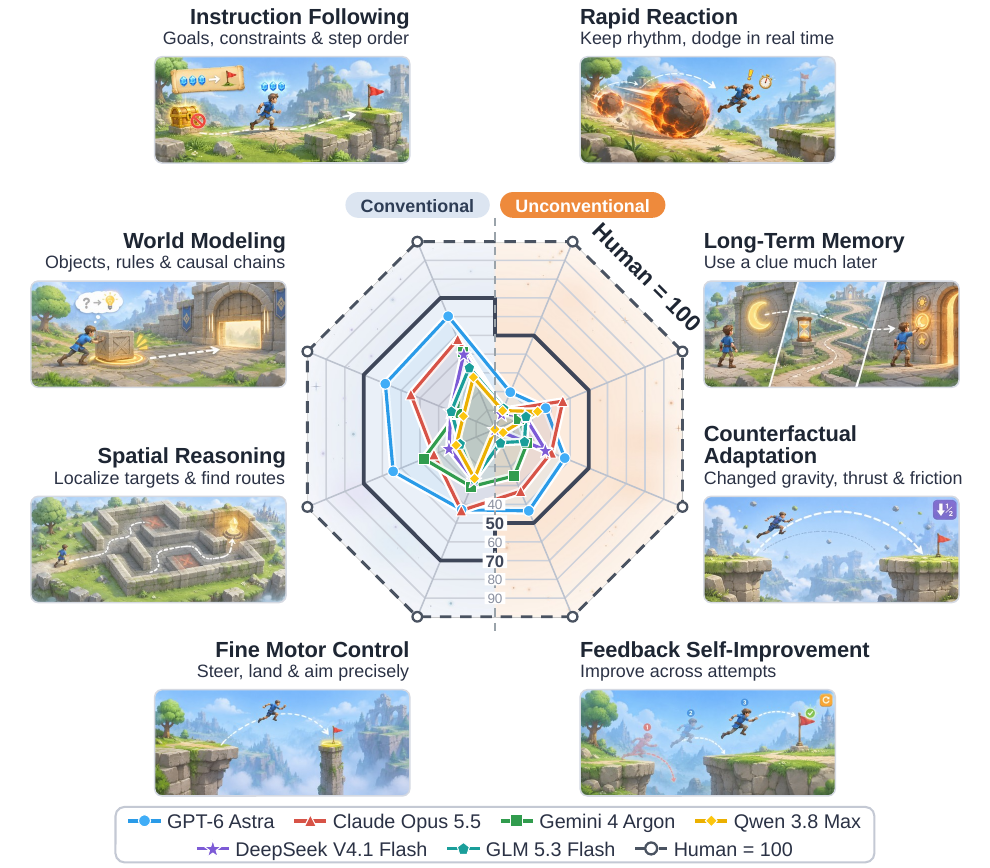}
\caption{\textbf{Beyond conventional play.} Six-model capability profiles (human = 100). Leading scores are higher on conventional capabilities ($<70$) than unconventional ones ($<50$).}
\label{fig:teaser}
\end{figure}
\section{Introduction}
Frontier models increasingly power agents that perceive their surroundings, plan actions, and respond to feedback in interactive environments~\cite{cradle,voyager}.
When acting, they draw on pretrained knowledge to understand the world and make decisions.
As these agents encounter new or changing environments, we ask: \emph{how far do these models' capabilities for interaction and adaptation extend?}

Existing evaluations examine how agents turn observations and goals into actions, use feedback, and sustain behavior over time~\cite{webarena,osworld,balrog}.
Recent systems demonstrate growing competence in visual interface control, open-ended exploration, and reusable skill construction~\cite{cradle,voyager}.
Yet understanding goals does not ensure effective action: grounding decisions in observations and coordinating multi-step execution remain challenging~\cite{osworld,agentbench}.
Long-term decision-making and instruction following remain difficult~\cite{agentbench}, while game evaluations expose weak visual decision-making and limited progress on harder tasks~\cite{balrog}.
These evaluations map where agents succeed and fail within the tested task settings.

Yet these scores leave a key ambiguity: success may reflect familiar strategy reuse or adaptation through interaction.
This ambiguity deepens when tasks or solutions may have appeared in pretraining~\cite{detectpretrain,provecontamination}.
Even new configurations cannot resolve it, since visual recognition, control skills, and strategy components can still transfer.
We therefore change the conditions for success and examine behavioral responses under otherwise matched conditions.
AAA games provide a rich setting for this test, combining complex 3D visuals with spatial reasoning, physical prediction, and continuous control.
Within these worlds, agent-assisted program analysis~\cite{rea} and game-specific adapters enable controlled changes to selected mechanics and task conditions.
We can thus ask: \emph{when familiar strategies no longer work, can agents use feedback to adapt, and what limits that adaptation?}

To investigate this question, we introduce \bench{}: 615 tasks across 108 video games, combining broad coverage with a controlled diagnostic subset.
Selection spans racing and combat for timely control, puzzles and construction for spatial and causal reasoning, and exploration and strategy for planning action dependencies.
We focus on high-frequency interaction, long-horizon memory, counterfactual reasoning, and feedback-driven adaptation.
Challenges alter physical parameters, introduce unconventional goals and starts, impose action or resource constraints, and delay access to task-relevant evidence.
Adapters support repeatable resets, controlled edits, and independent scoring; agents receive only player-visible observations and declared controls.
Within the diagnostic subset, paired interventions bring rule changes into visually and operationally complex games, while matched comparisons help distinguish sources of failure.
Reducing reliance on familiar solutions motivates this design; its evidence comes from measured responses to controlled changes.

With this benchmark, we compare frontier models with human references and ask: \emph{How far do current agents reach? What limits their interaction? What should improve next?}
Among evaluated models, GPT-6 Astra leads overall, yet counterfactual adaptation, rapid reaction, and long-term memory remain weak (Fig.~\ref{fig:teaser}).
This gap grows with dependencies: GPT and Claude approach humans on local rules but remain weaker on multi-step causal chains.
Similarly, physics sweeps reveal condition-specific profiles: success under changed gravity does not imply robustness to other parameter changes.
However, low memory scores do not imply forgetting: with prior context available, GPT and Claude retain early requirements despite intervening tasks.
Speed sensitivity also differs: GPT benefits from slower play, whereas Qwen remains weak across tested speeds.
Such recoveries also extend beyond slowdown: feedback-retaining retries and exploration-refined code improve performance in some settings.
Across retries, GPT pulls ahead of Claude by the third attempt and ultimately solves more tasks, revealing differences hidden by initial performance.

Together, these findings motivate evaluating interactive intelligence through its response to changing conditions.
By linking interventions to failure and recovery, \bench{} provides a basis for testing how capability boundaries can be extended in games and, through independent validation, embodied environments.

Our contributions are threefold:
\begin{itemize}
\setlength{\itemsep}{0pt}
\setlength{\parsep}{0pt}
\item We propose \textbf{\bench{}, a large-scale interaction benchmark} spanning 108 video games and 615 tasks, covering diverse visual worlds, action demands, and task horizons.
\item We develop \textbf{a paired intervention protocol} that changes supported mechanics, goals, and constraints while retaining complex visual and control demands, testing adaptation beyond familiar strategies.
\item We provide \textbf{systematic model comparisons and matched diagnostic experiments} to examine sources of failure and test which interventions help agents recover.
\end{itemize}

\section{Related Work}
\label{sec:related}
\begingroup
\makeatletter
\renewcommand{\paragraph}{\@startsection{paragraph}{4}{\z@}%
  {0.6ex \@plus .1ex}{-1em}%
  {\normalfont\normalsize\bfseries}}
\makeatother

\paragraph{Limits of frontier models in interaction.}
Frontier models increasingly connect visual understanding and goal reasoning to action~\cite{cradle,navcodex,robopolicy,embodied}.
Yet state interpretation need not yield effective actions, as desktop and navigation evaluations show~\cite{osworld,navminimal}.
Execution adds precision, dynamic control, and coordination demands~\cite{robopolicy}.
Agents must then verify physical outcomes and goal completion, another reported failure point~\cite{navcodex,embodied}.
Over longer interactions, maintaining progress and following earlier instructions become further challenges~\cite{agentbench,embodied}.
More reasoning does not consistently resolve these problems: navigation errors persist at the highest tested reasoning setting~\cite{navcodex}.
Larger execution budgets and hierarchical control can nevertheless improve embodied performance~\cite{embodied}.
Thus, observed failures reflect both model capabilities and how those capabilities are deployed.
These studies test remedies, but aggregate gains alone do not locate when a strategy fails.
We ask how performance changes when success conditions vary within an environment.
\bench{} supports this comparison through paired task variants and diagnostics of physical changes, response time, and retained history.

\begin{figure*}[t]
\vspace{-5pt}
\centering\includegraphics[width=\textwidth]{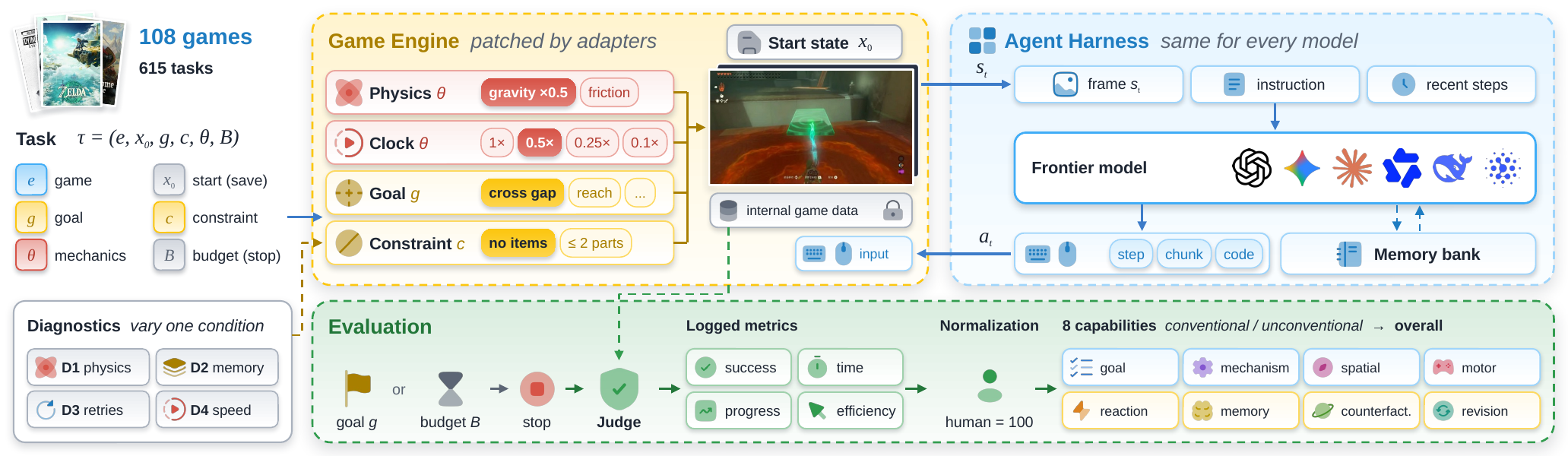}
\vspace{-15pt}
\caption{\textbf{The \bench{} evaluation pipeline.} Adapters configure physics, game speed, goals, and constraints. Agents receive player-visible frames, instructions, and permitted history through a shared harness; internal game state is reserved for scoring. Trials end on completion or budget exhaustion. Task scores are summarized into eight capability categories (human = 100).}
\label{fig:protocol}
\end{figure*}

\paragraph{Interactive benchmarks.}
Interactive evaluation spans household and scientific tasks~\cite{alfworld,scienceworld}, web/desktop workflows~\cite{webarena,osworld}, and games~\cite{balrog,videogamebench,lmgamebench}.
Game suites reveal performance across strategic and visual control demands~\cite{gamebench,balrog}.
Beyond scores, VideoGameBench uses paused-world controls to probe inference latency~\cite{videogamebench}, while lmgame-Bench examines prompt sensitivity and potential contamination~\cite{lmgamebench}.
These controls address evaluation conditions, not adaptation when the mechanics supporting a strategy change.
Procedural levels and cross-game tests examine generalization~\cite{procgen,ipr}; paired changes within a game instead track performance as specific success conditions vary.
\bench{} combines such task interventions with timing and history diagnostics to examine which conditions expose or relieve failures.

\paragraph{Games as testbeds for embodied intelligence.}
Rule intervention is already central to grid-world rule manipulation~\cite{babaisai} and novel-physics puzzles~\cite{novphy}.
These settings isolate adaptation demands; we ask how they interact with complex visuals, continuous control, and extended dependencies.
Commercial-game agents demonstrate richer interaction~\cite{cradle,sima}, but access to a complex world alone does not provide paired tests of changed mechanics.
Agent-assisted program analysis~\cite{rea} helps us connect these directions: intervene on supported mechanics in complex games and compare behavior under matched conditions.
These probes target spatial, physical, and temporal demands shared with embodied tasks; they motivate robot tests without assuming transfer of model rankings.
\par\endgroup

\section{Benchmark Design}
\label{sec:benchmark}
To reduce the influence of pretraining exposure on interaction evaluation, we design \bench{} to preserve complex interaction while changing the conditions for success.
Controlled comparisons between original and modified conditions then probe how agents adapt (Fig.~\ref{fig:protocol}).
We detail the environment selection, task construction, and evaluation protocol below.

\subsection{Environment Selection and Instrumentation}
\label{sec:coverage}
\begin{figure*}[t]
\centering\includegraphics[width=\textwidth]{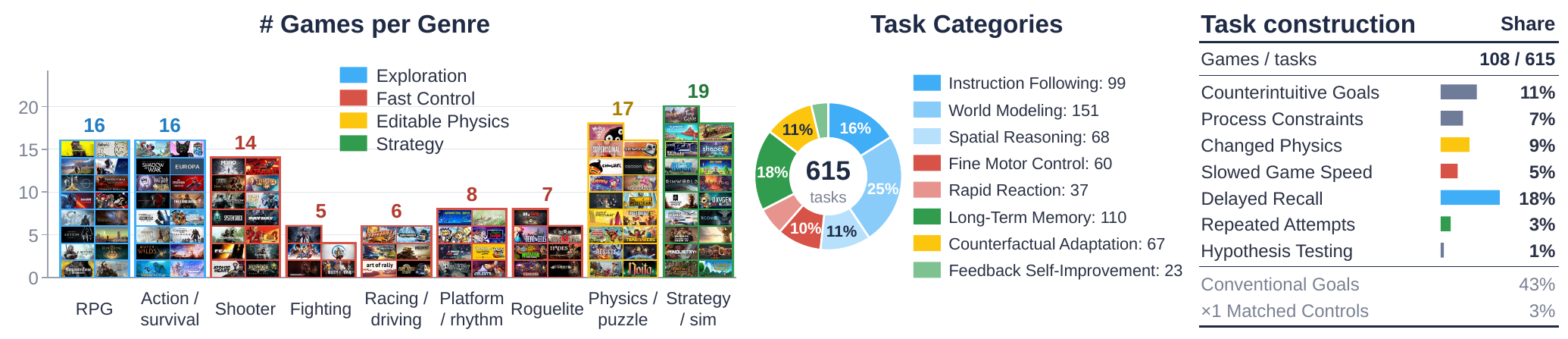}
\caption{\textbf{\bench{} at a glance: 108 games and 615 tasks.} Left: genre counts and game thumbnails, grouped by interaction demand. Middle: task counts by primary capability category. Right: task shares by primary construction; each task is counted once within each breakdown. Conventional goals and native-speed settings provide reference conditions.}
\label{fig:distribution}
\end{figure*}

We select \textbf{108 video games} for interaction coverage (Fig.~\ref{fig:distribution}), without filtering tasks by model scores.
Racing, combat, and platforming test timely, precise control through fast events and narrow error margins.
Exploration and strategy enable memory tasks that require earlier observations for later decisions.
Changing gravity or braking strength tests whether agents adapt to altered physics.
Construction games such as \emph{Factorio} test whether agents use feedback to revise their strategies.

In implementation, we use the REA skill~\cite{rea} to identify internal values needed for scoring and parameters available for environment modification.
These privileged values are never supplied to the evaluated agent.
Implementation details are provided in the \textit{supplementary}.

\subsection{Task Construction}
\label{sec:construction}
To test adaptation beyond familiar solutions, we supplement ordinary tasks in the selected games with paired diagnostic variants.
These variants modify game mechanics, introduce new goals, or constrain how goals can be achieved.
For example, Fig.~\ref{fig:protocol} illustrates a gap-crossing task in \emph{Zelda} with altered gravity and game speed.
Feasibility checks require a human solution and player-visible evidence of hidden changes.

These changes challenge familiar solutions while preserving the visual and control demands of the original games.
This brings together rule interventions studied in controlled games~\cite{babaisai,novphy} and screenshot-and-keyboard interaction with complex games~\cite{cradle}.
Even if the original game appeared in pretraining, familiar solutions may no longer work under the modified conditions.
The paired comparisons probe responses to changed conditions; reducing reliance on potentially exposed solutions is a design goal, not an established effect.

\subsection{Evaluation Protocol}
\label{sec:protocol}
\begingroup
\makeatletter
\renewcommand{\paragraph}{\@startsection{paragraph}{4}{\z@}
  {1.5ex plus .3ex minus .2ex}{-1em}{\normalfont\normalsize\bfseries}}
\makeatother
\paragraph{Interaction.}
To isolate differences between agents, each comparison uses the same saved state, task instruction, game settings, and budget.
The Codex harness manages visual observations, interaction history, and control calls.
The game continues during inference; observation and action schedules follow shared rules within each comparison.
We score the recorded interaction when the trial ends or the budget is exhausted.

\paragraph{Scoring and comparison.}
We measure success, completion time, progress, and action effectiveness as applicable.
Human\,=\,100 denotes a same-task reference, not a success percentage.
Metrics are reported separately; Overall weights capability scores by their valid task counts, giving each scored task equal weight.
Higher-is-better metrics use model-to-human ratios; completion time uses the inverse ratio on successful runs and is reported alongside success rate.
Missing, zero, or unstable human references require raw-metric reporting rather than a normalized ratio, with valid coverage stated.
Formulas, reference checks, and aggregation details are in the \textit{supplementary}.

\paragraph{Reliability.}
Each of the 615 tasks has two non-expert participants, who may differ across tasks.
Their performance provides a protocol-specific reference, not a human ceiling.
Completion criteria are fixed in advance; progress milestones and weights are defined from human recordings before model scoring.
The \textit{supplementary} details the scoring rubrics, human-reference aggregation, and checks for reference stability and uncertainty.
\par\endgroup

\begin{figure*}[!p]
\centering\includegraphics[width=\textwidth]{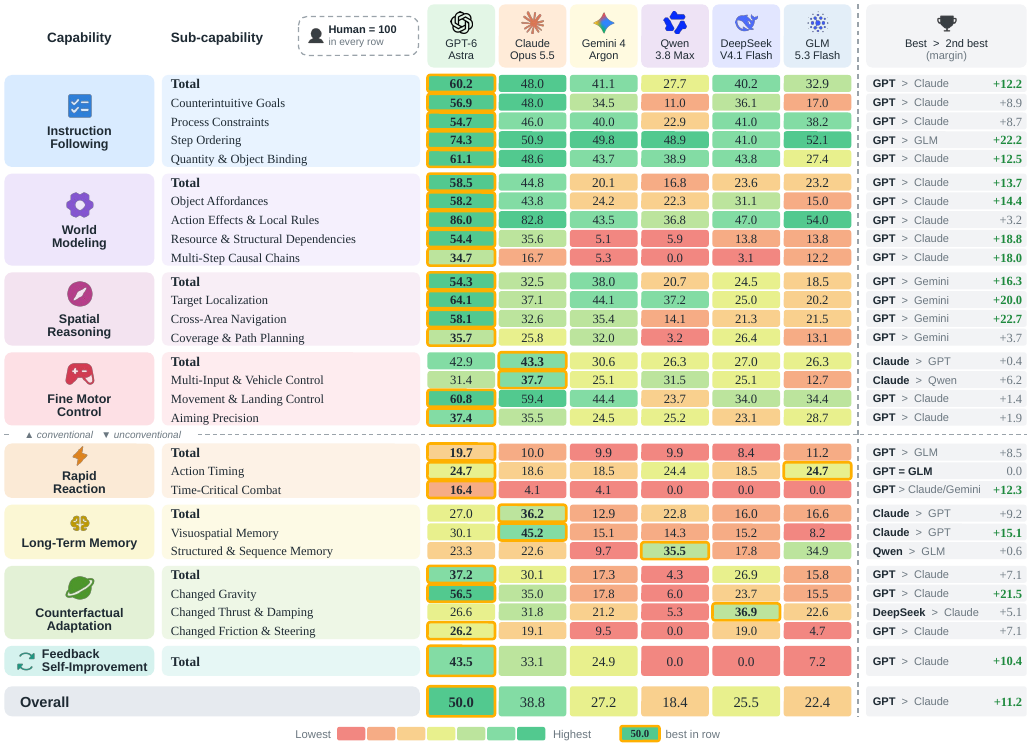}
\par\vspace{1pt}
\providecommand{\diagw}{1.0}
\includegraphics[width=\diagw\textwidth]{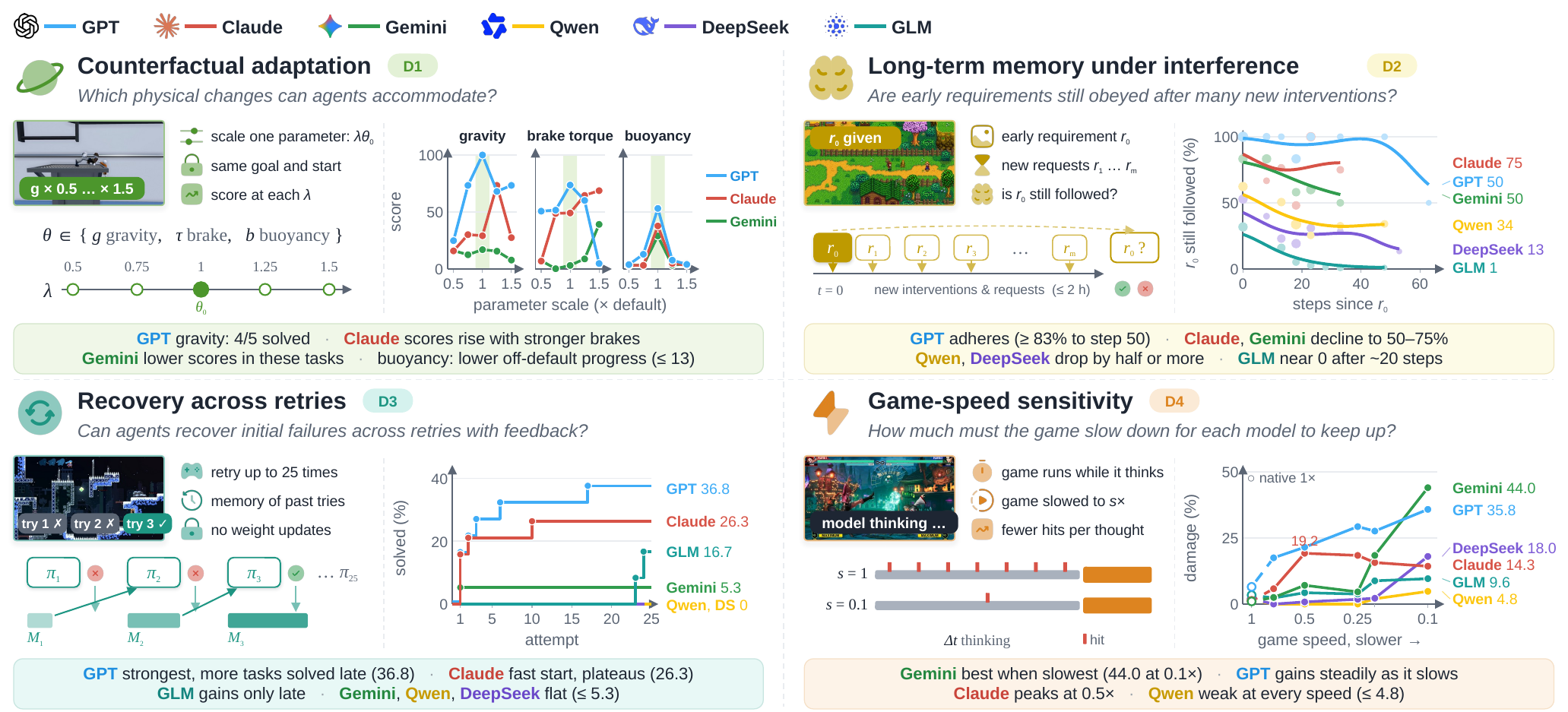}
\vspace{-14pt}
\caption{\textbf{Stronger conventional play, persistent unconventional gaps.} Top: six-model profiles on 615 tasks (human = 100); gold/bold: row maxima; right: runner-up margins; colours: score ranks. Bottom: D1, parameter sweeps (task-specific scores); D2, early-requirement adherence after intervening requests (smoothed); D3, cumulative retry success (19 tasks; DeepSeek and GLM: 12); D4, opponent health depleted, averaged over four fighting games (hollow: native speed). Diagnostic metrics differ.}
\label{fig:profiles}
\label{fig:diagnostics}%
\end{figure*}
\Needspace{8\baselineskip}
\section{Probing the Limits of Frontier Models}
\label{sec:experiments}
By changing what counts as success and how actions affect the world, \bench{} turns familiar games into probes of interaction beyond conventional play.
We use these probes to examine where frontier agents remain effective and which interaction demands expose their limits.
We first compare models across capabilities, then use diagnostic experiments to investigate their limits.
\subsection{How Far Do Current Agents Reach?}
\begingroup
\makeatletter
\renewcommand{\paragraph}{\@startsection{paragraph}{4}{\z@}%
  {1.0ex \@plus .3ex \@minus .2ex}{-1em}%
  {\normalfont\normalsize\bfseries}}
\makeatother
\paragraph{Experimental setup.}
We evaluate GPT-6 Astra, Claude Opus 5.5, Gemini 4 Argon, Qwen 3.8 Max, DeepSeek V4.1 Flash, and GLM 5.3 Flash on all 615 tasks.
Agents use visual observations without privileged game state (Fig.~\ref{fig:protocol}).
Fig.~\ref{fig:profiles} reports overall and capability scores under Sec.~\ref{sec:protocol}.

\paragraph{Overall performance.}
GPT leads overall and in six capability categories; Claude nearly matches its fine motor control and leads long-term memory.
Gemini surpasses Claude in spatial reasoning, while Qwen leads structured sequence memory and DeepSeek scores highest on changed thrust and damping.
GPT and Claude approach the human reference on local rules, yet remain much weaker on multi-step causal chains, exposing a gap between local competence and reasoning over extended dependencies.

\paragraph{Beyond conventional solutions.}
The best scores remain below 40 on counterfactual adaptation and long-term memory, and below 20 on rapid reaction.
Feedback improvement is also uneven: GPT leads, but scores below 50, while Qwen and DeepSeek record zero.
Counterintuitive goals are more tractable: unfamiliar objectives alone do not explain these gaps.
Changed dynamics, delayed instructions, and tight response windows remain challenging even for models with strong conventional task performance.

\numberedtakeaway{take:conventional}{Conventional competence leaves unconventional gaps.}{GPT leads broadly, and the strongest local-rule results approach the human reference. Counterfactual adaptation, rapid reaction, and long-term memory remain far less reliable.}

\ExecuteMetaData[sec/05_extending_the_boundary.tex]{generationfloat}
\ExecuteMetaData[sec/05_extending_the_boundary.tex]{executionfloat}

\subsection{What Explains the Boundary?}
\label{sec:diagnosis}
To understand these gaps, we probe four limits: adaptation to changed physics, instruction retention across intervening tasks, recovery across feedback-retaining retries, and sensitivity to game speed (Fig.~\ref{fig:diagnostics}, bottom).

\stepcounter{takeaway}
\paragraph{D1: Which physical changes can agents accommodate?}
We sweep gravity, braking torque, and buoyancy from $0.5\times$ to $1.5\times$ their defaults to probe robustness.
GPT succeeds at four of five gravity settings, Claude only at $1.25\times$, and Gemini at none.
Braking reveals a different pattern: GPT leads at the default, but its scores fall as braking strengthens, while Claude improves and overtakes it.
All three record less buoyancy progress off-default, although run durations differ.
Gravity success does not ensure robustness to other dynamics; single runs, unequal budgets, and rule disclosure limit causal attribution (\textit{supplementary}).
\diagnostictakeaway{take:physical-adaptation}{Robustness varies across physical parameters.}{GPT succeeds across several gravity settings but degrades under stronger braking in the tested tasks.}

\paragraph{D2: How robust is long-term memory to task interventions?}
Long-horizon interaction requires agents to preserve initial memories as new goals and observations compete for attention.
We insert competing tasks before a delayed action and measure adherence to the initial requirement against elapsed interaction steps.
The evaluation uses tasks from seven games, with sequences lasting up to two hours.
GPT remains most robust, with 83.3--100\% adherence up to 50 steps; Claude and Gemini decline to 50--75\% by about 35 steps, while Qwen, DeepSeek, and GLM decline more sharply.
This suggests retrieval of earlier requirements despite competing goals.
Retrieval, prioritization, execution errors, and history management may all contribute to declines.
\diagnostictakeaway{take:memory}{Low memory scores can hide resilience to interference.}{Under the tested history access, leading models still follow initial requirements across intervening tasks, with GPT most robust.}

\paragraph{D3: Can agents improve with feedback?}
Across 19 tasks in nine games, agents retain feedback across attempts, with fixed weights and a common retry limit.
Later attempts recover some initial failures.
GPT overtakes Claude by attempt three and solves 36.8\% of tasks versus Claude's 26.3\%.
GLM succeeds only at attempts 23 and 24, while other curves plateau.
Cumulative success can rise without any change in per-attempt success probability.
Equal-budget retries with cleared history, retained history, and shuffled feedback are needed to isolate feedback-driven improvement.
\diagnostictakeaway{take:feedback}{Initial failures can be recovered across retries.}{With feedback retained and weights fixed, GPT and Claude solve initially failed tasks. These gains do not alone establish feedback learning.}

\paragraph{D4: How sensitive are agents to game speed?}
We sweep six game speeds from $0.1\times$ to $1\times$, fixing game-time action durations and the simulated horizon.
Slowdown reduces the action frequency needed to keep pace during inference.
By opponent health depleted, GPT improves across slower settings; Gemini and DeepSeek benefit mainly at $0.1\times$.
Claude peaks at $0.5\times$, while Qwen remains below 5\% throughout.
The curves show no shared cutoff.
Slowdown also allows more calls.
A critical-frequency estimate requires latency, effective control rates, and matched call/time budgets.
\diagnostictakeaway{take:timing}{Critical interaction frequency depends on interaction speed.}{Some agents execute the same task better when it slows; native-speed failure need not be a fixed capability limit.}

\par

\par\endgroup %

\section{Beyond Gameplay: From Capability Boundaries to Improvement Targets}
\label{sec:improvement}
\label{sec:auxiliary}
Sec.~\ref{sec:experiments} identifies where agents struggle as task conditions change; we now examine what to improve.
We probe whether rules survive generation, whether alternative execution modes overcome timing constraints, and whether visual selections capture evidence shared with humans.
These studies identify improvement targets and their evidential limits, before extending our task-construction principle to robot settings.
The \textit{supplementary} specifies confirmatory controls for each target, separating observed differences from remedies still to be validated.
\ExecuteMetaData[sec/05_extending_the_boundary.tex]{visualfloat}

\subsection{Applying Game Rules through Generation}
\label{sec:gameconstruction}

Sec.~\ref{sec:experiments} tests whether agents can act under changed rules; we now ask whether models can also turn those rules into generated environments.
We compare engine construction with a Code World Model (CWM) route~\cite{codeworldmodel}, rendered by MiniMax H3~\cite{minimaxh3}, using matched conventional and unconventional rule requests. We evaluate visual quality, rule fidelity, and physical consistency (Fig.~\ref{fig:generationcomparison} and Tab.~\ref{tab:sharedgeneration}; details in the \textit{supplementary}).

Engine construction generally preserves the requested rules, whereas CWM outputs are more visually appealing but frequently exhibit physical inconsistencies.
On unconventional requests, Claude achieves lower rule fidelity with the shared world model than GPT and Gemini despite strong engine results.
This contrast suggests that implementing a rule and conveying it to a world model impose different demands.
Differences in multimodal pretraining may contribute, but proxy quality and renderer compatibility remain alternative explanations.
\par
\numberedtakeaway{take:rule-fidelity}{Rule use extends from actions to generated consequences.}{Gameplay tests whether agents act under rules; generation tests whether models can realize their consequences. Claude performs well in engine construction but trails GPT and Gemini when guiding the same world model on unconventional rules.}

\subsection{Execution Modes for Fast Interaction}
\label{sec:fastinteraction}
Building on the timing diagnostics (Sec.~\ref{sec:diagnosis}), we examine how execution harnesses shape performance under time pressure.
Inspired by action chunking~\cite{act}, code-based control~\cite{codeaspolicies}, and hierarchical VLA systems~\cite{hirobot}, we compare direct actions, chunks, initial and exploration-refined code, Agent--VLA/Agent--Jev hierarchies, and standalone controllers (Fig.~\ref{fig:executionmodes}).
We progress from racing for rapid correction, through Zelda for spatial and multi-stage decisions, to ReflexBench~\cite{reflexbench} for reactive embodied control.

Three observations emerge.
First, code policies move rapid corrections outside repeated high-level model calls: refined code gives the largest measured ReflexBench gains, while dual systems still struggle in racing.
Unlike chunks, programs can react to fresh observations without another high-level call.
Unplanned code nevertheless fails in ReflexBench, so fast execution still requires a suitable policy.

Second, both chunks and hierarchical control succeed in Zelda, narrowing the architectural divide under less demanding timing.
Multiple interfaces can thus translate existing model capabilities into successful play.
Third, Claude is stronger in fixed-chunk racing and the measured Zelda chunk and Agent--VLA comparisons, although GPT leads final ReflexBench refinement.
Model rankings therefore depend on the execution architecture.
Protocols and comparison limits are detailed in the \textit{supplementary}.
\numberedtakeaway{take:fast-execution}{Match the execution architecture to the time budget.}{The results favor prepared code policies for demanding control, while less time-critical tasks allow flexible action interfaces; model choice must be evaluated within each architecture.}

\subsection{Characterizing Visual Selection}
\label{sec:visualevidence}
Frontier models complete many gameplay tasks (Sec.~\ref{sec:experiments}), but these outcomes do not reveal whether they select the same visual evidence as humans.
We characterize their observable selections in a separate viewing study to identify candidate explanations for successful and failed actions.
Using a SALICON-inspired interface~\cite{salicon}, we compare GPT, Claude, and Gemini with human-controlled clear windows in blurred gameplay across 15 matched trials from 14 sources (Fig.~\ref{fig:visualselection}, Tab.~\ref{tab:visualselection}).
This measures observable selection, not internal attention.

Under this protocol, GPT and Gemini frequently hold position, whereas Claude moves more widely and humans use larger windows.
All three have lower mean human agreement than the human reference, but between-model SIM differences do not survive Holm correction~\cite{holm1979}.
Equalizing window radii nearly removes the mean SIM gap between GPT and Gemini.
Each model nevertheless aligns better with humans at the correct time than after temporal shifting, indicating limited temporal correspondence.
Content-independent spatial baselines outperform all three in SIM, underscoring the limits of saliency agreement~\cite{saliencymetrics} as evidence of task-relevant selection.
The \textit{supplementary} specifies a planned validation: pair visual selection with execution outcomes and compare human-derived, spatial-prior, and shuffled cues under matched timing; execution gains are not yet established.
\numberedtakeaway{take:visual-selection}{Models may ``look'' differently from humans.}{Our separate gameplay and viewing studies suggest alternative visual strategies; their role in success and failure remains to be tested.}

\subsection{From Game Probes to Robot Tasks}
\label{sec:embodiedextension}
The same diagnostic logic can guide embodied evaluation: preserve a practical goal while changing what makes a familiar strategy succeed (Sec.~\ref{sec:benchmark}).
Our physical setups instantiate timing, physical changes, constrained planning, and memory through swinging targets, adjustable ramps, added constraints, and covered cues (Fig.~\ref{fig:robotprobes}).
The \textit{supplementary} specifies planned agent tests crossing ordinary and changed conditions with baseline and intervention, measuring recovery and regressions; robot-agent results are not yet reported.
These setups demonstrate task construction, not transfer of model rankings or intervention gains; validation requirements are discussed in Sec.~\ref{sec:discussion} and the \textit{supplementary}.
\takeaway{Design implication: Test adaptation where familiar strategies fail.}{Preserve the goal, change the conditions, and measure whether agents recover from feedback within the available time.}

\Needspace{4\baselineskip}
\section{Discussion}
\label{sec:discussion}
Together, Secs.~\ref{sec:experiments} and~\ref{sec:improvement} shift the question from where agents fail to which conditions make their capabilities usable.
Changing task conditions exposes the boundary; changing execution support tests whether it can move.
Weak aggregate memory scores coexist with retained delayed instructions, and some initial failures disappear with more time or policy preparation.
These contrasts suggest linking anomaly detection, retained feedback, strategy revision, and timely execution; low scores alone cannot locate failure.

With the base model fixed, execution design offers an immediate improvement target.
Slowdown helps some models (Takeaway~\ref{take:timing}), raising a practical question: can execution change when the world cannot slow down?
Exploration-refined code motivates preparing policies that respond to observations without repeated high-level calls (Takeaway~\ref{take:fast-execution}).
Compare these policies with action chunks under matched preparation budgets, then test new starts and speeds.

\textbf{Future progress should be measured by how efficiently agents recover from failed strategies and whether those corrections remain useful under new conditions.}
Our retry results (Takeaway~\ref{take:feedback}) motivate an equal-budget training comparison: successful demonstrations versus trajectories of failure, feedback, and revision.
Measure interactions and time to recovery, then transfer to changed rules.
Generation and visual-selection studies (Takeaways~\ref{take:rule-fidelity} and~\ref{take:visual-selection}) motivate a common test: do generated training environments or visual cues improve interaction, beyond rule fidelity or human agreement?

The same recovery criterion motivates embodied tests under unexpected physical changes (Sec.~\ref{sec:embodiedextension}).
Useful embodied intelligence should adapt before errors grow; paired robot trials can test whether game-motivated interventions reduce recovery time and interaction cost.

These directions require separating model capacity from harness effects, retry gains from feedback learning, and task novelty from unknown pretraining exposure.
Exploratory findings need matched feedback-free retries, timing controls, rule disclosure, recall-versus-execution tests, and controlled exposure.
Small score differences remain descriptive; repeated trials~\cite{rlstats} should quantify game-level clustering and human variation under matched practice and budgets.
Reproduction requires versioned adapters, scorers, configurations, task-level coverage and outcomes, and redistributable saves or reconstruction instructions.

\section{Conclusion}
We introduced \bench{}, spanning 108 video games and 615 tasks, to probe pretrained agents under changed goals and mechanisms.
By challenging potentially memorized solutions, these unconventional tasks aim to reduce pretraining-exposure effects and probe adaptation through interaction.
Frontier models perform strongly on conventional local-rule tasks, yet remain sensitive to changed physics and tight response windows.
Moreover, slower environments and retries with retained feedback yield uneven gains, leaving some failures unresolved.
These findings motivate targeted data and control improvements and embodied tests of adaptation when familiar strategies fail.

\Needspace{7\baselineskip}
\section*{LLM Usage Statement}
The authors originated the core research motivation and direction.
OpenAI ChatGPT and Codex assisted throughout manuscript preparation with related-work organization, refinement of experimental protocols, and iterative drafting and editing.
They also assisted with implementation and plotting code, figure preparation, and \LaTeX{} editing.
The research evaluates GPT-6 Astra, Claude Opus 5.5, Gemini 4 Argon, Qwen 3.8 Max, DeepSeek V4.1 Flash, and GLM 5.3 Flash as agents; the complementary experiments use GPT, Gemini, and Claude for engine or policy code, GPT for visual-focus elicitation, and MiniMax H3 for video generation, as described in Secs.~\ref{sec:experiments} and~\ref{sec:auxiliary}.
The authors remain responsible for the scientific claims, references, implementations, and reported results.

{\small
\setlength{\bibsep}{0pt}\renewcommand{\bibfont}{\fontsize{9}{10.5}\selectfont}
\bibliographystyle{ieeenat_fullname}
\bibliography{main}
}

\clearpage
\appendix
\setcounter{figure}{0}
\setcounter{table}{0}
\setcounter{equation}{0}
\renewcommand{\thefigure}{S\arabic{figure}}
\renewcommand{\thetable}{S\arabic{table}}
\renewcommand{\theequation}{S\arabic{equation}}
\renewcommand*{\theHfigure}{appendix.\arabic{figure}}
\renewcommand*{\theHtable}{appendix.\arabic{table}}
\renewcommand*{\theHequation}{appendix.\arabic{equation}}
\twocolumn[%
  \centering\Large Appendix\par
  \vspace{1em}%
]
\newcommand{\counterplaycombined}{}
\ifdefined\counterplaycombined
The appendix expands the discussion and documents the benchmark, evaluation protocols, extended results, complementary studies, and qualitative evidence.
\else
This supplement develops the implications of CounterPlay, then details its construction, evaluation, numerical results, complementary studies, and limitations.
\fi
Reported measurements, diagnostic designs, and interpretation boundaries are presented separately throughout.
\begin{center}\small
\begin{tabularx}{\linewidth}{@{}l>{\itshape\arraybackslash}X@{}}\toprule
Section & \textnormal{Purpose}\\\midrule
\hyperref[supp:discussion]{\ref*{supp:discussion}. Further discussion} & What the observations mean for evaluation and model development.\\
\hyperref[supp:tasks]{\ref*{supp:tasks}. Benchmark design} & Coverage, task construction, demands, instrumentation, and exposure.\\
\hyperref[supp:protocol]{\ref*{supp:protocol}. Evaluation} & Interaction, human references, scoring, and statistical units.\\
\hyperref[supp:results]{\ref*{supp:results}. Extended results} & Full capability tables and four diagnostic analyses.\\
\hyperref[supp:complementary]{\ref*{supp:complementary}. Complementary studies} & Generation, fast execution, visual selection, and embodied designs.\\
\hyperref[supp:qualitative]{\ref*{supp:qualitative}. Qualitative evidence} & Recorded illustrations and failure interpretation.\\
    \hyperref[supp:limits]{\ref*{supp:limits}. Limitations and future work} & Cost, validity, generalization, and reproducibility boundaries.\\\bottomrule
\end{tabularx}
\end{center}
\section{Further Discussion}
\label{supp:discussion}
We discuss what CounterPlay measures, how to interpret its observed boundaries, and what these findings suggest for agent development and future evaluation.

\subsection{What CounterPlay Measures}
Ordinary tasks establish how agents perform within the visual, control, and sequential demands of existing games.
Diagnostic variants then ask whether that performance persists when mechanics, goals, or constraints change.
The 615-task inventory provides breadth, while targeted subsets support closer analysis of particular demands.
Differences between ordinary and unconventional task groups describe performance gaps; comparisons within a task family narrow their possible explanations by holding more of the environment fixed.
\textbf{Coverage describes where agents succeed; targeted comparisons examine how that success depends on the conditions of interaction.}

Familiar environments let agents use prior knowledge of objects, controls, and strategies before testing where that knowledge remains effective.
Success under the original conditions alone cannot establish an ability to respond when those conditions change.
Keeping the environment largely intact while modifying a consequential condition makes this question experimentally accessible.
Prior knowledge may still help after modification, so novel configurations do not certify the absence of pretraining exposure or a reduction in contamination.
Likewise, success after a change may reflect a robust existing strategy, without explicit rule discovery or strategy revision.
The observable target is therefore the response to changed conditions; establishing feedback-driven adaptation requires additional comparisons.

For such a probe to be informative, the task must remain feasible and the agent must have access to evidence relevant to the change.
A human solution establishes feasibility under its reference conditions, but does not establish that an undisclosed rule is discoverable within the agent's budget.
Interpretation must distinguish disclosed rules from hidden changes and identify the observations and exploration opportunities available to the agent.
Unconventionality describes how a task is constructed, whereas difficulty is an empirical property: a changed goal or mechanism may make a task easier or harder.
\ifdefined\counterplaycombined
The comparatively tractable counterintuitive goals in Fig.~\ref{fig:profiles} illustrate why novelty alone cannot explain the gaps.
\else
The comparatively tractable counterintuitive goals in the main results illustrate why novelty alone cannot explain the gaps.
\fi
Consequently, a score drop must be interpreted alongside feasibility, available information, and altered control demands before attributing it to failed adaptation.

\subsection{What the Boundaries Mean}
The observed boundaries depend on task demands, available information, and execution conditions.
In D1, performance across gravity settings does not predict the same robustness to braking changes (Tables~\ref{tab:d1gravity} and~\ref{tab:d1brake}).
Similarly, low aggregate memory scores can coexist with sustained adherence to an earlier requirement in D2 (Table~\ref{tab:memory}).
The capability categories organize interaction demands; they are not independently isolated cognitive faculties.
A failure within one category may involve recognizing a change, retaining relevant evidence, revising a plan, or carrying it out.
The profile locates demands worth investigating, while diagnostics test which conditions affect performance on them.

Changing the support available to an agent reveals whether an initial failure is recoverable.
Slowdown changes response opportunities, history access supplies earlier evidence, and policy preparation changes how actions are produced between model calls.
D4 and the execution studies show improvements under some of these conditions (Tables~\ref{tab:slowdown} and~\ref{tab:reflexmodes}), without isolating a single cause.
For example, slowdown also permits more calls, so its benefit does not identify an intrinsic control-frequency limit.
Requirement adherence likewise measures behavior under the tested history access, not internal memory capacity alone.
Preparation adds experience and computation, so its gains cannot all be assigned to the code interface.
\textbf{An observed failure marks a boundary under specified conditions; its response to added support identifies what to test next.}

Recovery is a useful finding even when its mechanism remains unresolved.
D3 separates failures recovered with additional attempts from those that persist within the retry budget.
However, cumulative success can increase without any improvement in the probability of success on each attempt.
Matched retries with retained, cleared, and unrelated feedback would test whether prior interaction contributes beyond additional attempts.
Freezing a revised policy before evaluating new starts or goals would then test whether the correction is reusable.
These steps distinguish sensitivity to conditions, recoverability, feedback use, and transfer, with each requiring its own evidence.

\subsection{What These Findings Suggest}
The most immediate implication concerns execution design with the base model fixed.
Because a deployed agent cannot generally slow its surroundings, the slowdown results motivate reducing dependence on repeated high-level calls during time-critical control.
A prepared controller can use fresh observations between model calls; a fixed action chunk commits to its sequence until the next update.
This benefit depends on implementation, since code that merely replays actions remains open loop.
Comparisons should therefore match observation access and budgets, count preparation and human intervention costs, and test frozen controllers on new starts and speeds.
The execution results identify this as a promising design question, without establishing a universally superior architecture.

Beyond execution design, the recovery results motivate studying how training prepares agents for unsuccessful actions and changing conditions.
Failure--feedback--revision trajectories can expose the evidence that invalidates a strategy and the changes made in response.
Their value should be tested against successful demonstrations under equal training budgets, using recovery time, interaction cost, and transfer as outcomes.
The complementary studies examine two potential supports for this process: executable environments for practice and visual selections that preserve relevant evidence (Secs.~\ref{supp:generation} and~\ref{supp:visual}).
Rule fidelity and agreement with human annotations establish properties of these supports; downstream interaction tests must establish their usefulness.
\textbf{Progress should include how efficiently an agent recovers and whether its corrections remain useful beyond the original attempt.}

\subsection{Designing Future Agent Evaluations}
\label{supp:futureevaluation}
These improvement targets call for evaluations that measure both task performance and responses to changing conditions.
A useful unit is a task family that preserves a goal while varying a mechanism, constraint, information delay, or response deadline.
Future benchmarks should establish ordinary-condition performance, vary one consequential condition, and then test combinations to examine whether individually manageable changes remain manageable together.
For example, a delayed requirement may remain actionable in isolation but be neglected when execution also becomes time-critical.
Each variant should specify the intervention magnitude, whether it is disclosed, and what evidence permits discovery; feasibility must be rechecked after modification.
Holding out mechanism combinations or task families can test generalization within the evaluation design, without certifying their absence from pretraining.

Within these families, endpoint success should be accompanied by the trajectory of disruption and recovery.
Recovery time should start when the change first becomes observable to the agent and end at a predefined task-relevant milestone.
Where repeated control is required, the milestone should include sustained valid behavior rather than a single favorable state.
Report the fraction recovering within budget alongside elapsed time, interaction count, constraint violations, and external interventions, retaining unrecovered trials in the accounting.
Preparation and execution costs should be reported separately so that additional experience, computation, or controller support can be distinguished from more efficient recovery.
The same evaluation should check whether a proposed improvement degrades ordinary-condition performance.

For embodied evaluation, the transferable structure is the relation between a changed condition, available feedback, and the behavior needed to retain the goal.
The setups in Sec.~\ref{supp:embodied} instantiate this through target swing speed, ramp tilt, planning constraints, and covered-cue swaps, probing timing, dynamics, action dependencies, and retained information.
A physical study could cross ordinary and changed conditions with baseline and proposed execution support, using matched hardware, observations, action primitives, and budgets.
The intervention must be measured independently, and the changed task must remain achievable within the robot's sensing and actuation limits.
Because physical failures can require human assistance or costly resets, recovery accounting should include the cost of restoring a usable state.
These are proposed validation designs; the current setups do not establish robot performance or transfer gains.

Finally, evaluations should separate success during adaptation from success after adaptation.
After a correction is obtained, freeze the resulting policy or memory artifact and test new starts or goals without further task-specific tuning.
For game-motivated improvements, this test must also be conducted independently on physical tasks, where sensing, contact, and action consequences differ.
\textbf{A useful benchmark should reveal where competence breaks, what recovery costs, and whether the correction survives a change of conditions.}

\section{Benchmark Design in Detail}
\label{supp:tasks}
\subsection{Game Selection and Task Coverage}
We select games to expose distinct interaction demands: rapid response, precise control, spatial reasoning, causal dependencies, memory, and adaptation to changed conditions.
Combat and racing create time pressure; exploration requires spatial organization; construction and simulation expose dependencies between actions and outcomes.
Where supported, controllable mechanics additionally allow us to test whether strategies remain effective after physical parameters or task constraints change.
The suite centers on visually and interactively complex AAA and commercial titles, complemented by smaller controllable games; a game need not support every intervention to contribute useful tasks.

The core inventory contains 615 tasks across 108 games, each linked to a stable task-record ID.
\ifdefined\counterplaycombined
The Zelda execution study (Sec.~\ref{sec:fastinteraction}) falls outside the 108-game, 615-task core inventory.
\else
The Zelda example used in the main paper is an auxiliary execution environment and is excluded from both core counts.
\fi
The coverage tables distinguish listed tasks from scored tasks, so catalogue size is never used as a score denominator by default.
Capability labels describe task coverage and remain subject to independent validation.

We represent a task as
\begin{equation}
\tau=(e,v,x_0,g,c,\theta,\mathcal O,\mathcal A,B,J),
\end{equation}
Here $e,v$ identify the game and build, $x_0$ the reset state, $g,c$ the goal and constraints, $\theta$ the mechanism, $\mathcal O,\mathcal A$ the permitted observation and action interfaces, $B$ the budget, and $J$ the judge.
For transitions $s_{t+1}\sim P_\theta(\cdot\mid s_t,a_t)$, changing $\theta$ modifies dynamics, changing $g$ redefines success, and changing $c$ restricts admissible solutions.
We assign configurations to the same task family only when they share the reset state, goal, interfaces, budget, and judge, while differing in one designated mechanism or constraint.

\begin{table}[t]
\centering\small\setlength{\tabcolsep}{4pt}
\caption{Game coverage in the 615-task core inventory. Genre labels follow the existing game taxonomy.}\label{tab:genres}
\begin{tabular}{lrr}\toprule
\textbf{Genre} & \textbf{Games} & \textbf{Tasks}\\\midrule
Role-playing & 16 & 93\\
Action / survival & 16 & 102\\
Shooter & 14 & 78\\
Fighting & 5 & 35\\
Racing & 6 & 50\\
Platform / rhythm & 8 & 48\\
Roguelite & 7 & 32\\
Physics / puzzle & 17 & 68\\
Strategy / simulation & 19 & 109\\
\bottomrule\end{tabular}
\end{table}

\subsection{Capability Coverage and Task Design}
We design tasks around the decisions agents must make: following goals and constraints, exploring action consequences, navigating scenes, controlling movements precisely, responding in time, remembering earlier information, adapting to changed rules, and revising failed strategies.
Each task receives a primary capability label for reporting coverage, although successful execution may require several capabilities together.
Timing and precision requirements shape immediate control demands, while delays and intervening activities determine when earlier information must be recalled.
Action dependencies, altered mechanics, and additional constraints challenge strategy selection; feedback and retry opportunities allow us to examine how agents revise unsuccessful approaches.
Where controlled variants are available, varying one requirement within the same task helps relate performance changes to that requirement.

\begin{table}[t]
\centering\footnotesize\setlength{\tabcolsep}{4pt}
\caption{Current task coverage by primary capability. Scored: at least one of the six models has a valid rating; common: all six have valid ratings. Categories are not independent factors.}\label{tab:capcounts}
\begin{tabular}{lrrr}\toprule
\textbf{Primary category} & \textbf{Listed} & \textbf{Scored} & \textbf{Common}\\\midrule
Instruction following & 99 & 99 & 92\\
World modeling & 147 & 147 & 118\\
Spatial reasoning & 71 & 70 & 59\\
Fine motor control & 61 & 60 & 57\\
Rapid reaction & 37 & 37 & 33\\
Long-term memory & 110 & 34 & 5\\
Counterfactual adaptation & 68 & 50 & 37\\
Feedback-based revision & 22 & 22 & 18\\
\bottomrule\end{tabular}
\end{table}

\paragraph{Operational distinctions.}
Instruction following concerns goal binding, action ordering, and adherence to explicitly stated restrictions.
World modeling concerns affordances, action consequences, resource dependencies, and causal chains.
Spatial reasoning concerns localization and route structure, while fine motor control concerns whether executed inputs satisfy spatial tolerances.
Rapid reaction concerns corrections before a deadline, rather than merely generating many inputs.
Memory tasks require previously visible information after it is no longer directly available in the current view.
Counterfactual adaptation concerns behavior under verified mechanism changes, with rule disclosure recorded separately.
Feedback-based revision concerns changes to plans, memory, or code with model weights fixed; it is not a claim of recursive model improvement.

\subsection{Constructing Challenges from Ordinary Tasks}
CounterPlay combines broad coverage of common agent capabilities with targeted challenges for rapid reaction, long-term memory, adaptation to changed mechanics, and feedback-based strategy revision.
Ordinary tasks establish interaction coverage and reference behavior, while intervention-supported variants probe selected capabilities under controlled changes.
Accordingly, not every task is a novel configuration or a paired intervention.
The following cases illustrate how goals, constraints, mechanics, timing, memory, and feedback turn ordinary gameplay into diagnostic challenges.
Table~\ref{tab:constructioncounts} summarizes the construction levers and the controls needed to interpret them.

\begin{table}[t]
\centering\footnotesize\setlength{\tabcolsep}{3pt}
\caption{Task-construction levers and required controls. These are design definitions, not counts or evidence that every variant is paired.}\label{tab:constructioncounts}
\begin{tabular}{p{.39\linewidth}p{.54\linewidth}}\toprule
\textbf{Construction lever} & \textbf{Required reference or control}\\\midrule
Conventional goal & Fixed start, goal, judge, and budget.\\
Counterintuitive goal & Same scene; verify the changed goal.\\
Process constraint & Same goal; record forbidden actions.\\
Changed physics & Default mechanics; verify parameters.\\
Slowed setting & Native speed; report both clocks.\\
Delayed recall & Hidden targets; control re-exposure.\\
Repeated attempts & Equal attempts without feedback.\\
Hypothesis testing & Equal probe budget; new-goal test.\\
\bottomrule\end{tabular}
\end{table}

\paragraph{Goals and constraints.}
In \emph{Age of Empires II}, four sheep must explore uncharted terrain and return alive, turning vulnerable units into scouts.
In \emph{Kingdom Come: Deliverance II}, a return route permits backward movement and camera turns but forbids forward movement and strafing.
The former changes what the agent should accomplish; the latter preserves a destination while changing how it may be reached.

\paragraph{Mechanisms and crossed conditions.}
The \emph{Noita} inventory crosses gravity levels $0.5g$, $g$, and $1.5g$ with reaching the left map boundary freely or without entering water.
Such a family can reveal whether a restriction becomes harder under altered dynamics, provided all crossed cells remain feasible and share budgets.
The task instruction must state whether the mechanism, its value, or neither is disclosed.
For undisclosed changes, a feasible solution alone is insufficient: permitted observations or probes must also make the relevant change discoverable.

\paragraph{Time, memory, and revision.}
The \emph{Celeste} inventory repeats a level at native, quarter, and tenth speed to vary available reaction time.
Landmark tasks combine observation, delayed recall, and revisiting locations in reverse order, whereas structured tasks retain object attributes or action sequences.
Repeated recall can itself rehearse information, so query schedules and any re-exposure belong to the task condition.
In \emph{Factorio}, resource-limited production designs are revised and then checked in independently cleared production windows.
Across these cases, the core comparison holds the observable goal and evaluation criterion fixed whenever possible while changing the interaction demand under study.

\subsection{Instrumentation and Information Boundaries}
REA~\cite{rea} assists in identifying internal values for judging outcomes and parameters for modifying game mechanics.
Its role is evaluator-side instrumentation, not an additional source of state for the evaluated policy.
The gameplay policy receives declared player-visible observations and issues actions through the common control interface.
A reproducible adapter records the game build, parameter location or API, units, baseline value, intervention, reversal, and reset recipe.
Visible behavioral checks verify that the requested change actually takes effect and that unrelated settings remain stable.
Evaluator instrumentation and policy observations use separate interfaces, and privileged state queries are excluded from policy inputs.

\subsection{Task Novelty and Prior Exposure}
Familiar visuals, controls, and strategies can support performance even when a task's goal or mechanism has changed.
A different configuration therefore establishes neither freedom from pretraining exposure nor greater difficulty~\cite{detectpretrain,provecontamination}.
The diagnostic value lies in whether a change alters what a successful policy must do, not in how many constraints can be combined.
For example, reducing brake torque can require earlier braking without changing the destination or visual scene.

For controlled comparisons, the relevant evidence is the verified intervention, a feasible reference solution, and the agent's behavioral change under matched conditions.
Comparing hidden and disclosed changes can then help separate discovering a rule from acting on it.
Ordinary tasks and variants without these checks provide coverage, but do not by themselves establish adaptation.
Rather than treating exposure as a binary property, CounterPlay tests whether familiar solutions remain effective after a verified change to the goal, mechanism, or constraint.

\subsection{Full Environment Inventory}
Table~\ref{tab:games} lists all 108 games and their 615 task configurations.

\begin{table*}[tp]
\centering\footnotesize\setlength{\tabcolsep}{4pt}
\caption{Full core inventory: 108 games and 615 task configurations. Counts differ because games contribute different sets of ordinary objectives and diagnostic variants, including speed, physics, and memory conditions; intervention support also varies across games.}\label{tab:games}
\begin{tabular}{@{}p{.265\textwidth}rp{.265\textwidth}rp{.265\textwidth}r@{}}\toprule
\textbf{Game} & \textbf{Tasks} & \textbf{Game} & \textbf{Tasks} & \textbf{Game} & \textbf{Tasks}\\\midrule
A Dance of Fire and Ice & 5 & Factorio & 23 & Persona 5 Royal & 5\\
A Hat in Time & 5 & Fallout 4 & 2 & Poly Bridge 3 & 1\\
Age of Empires II: Definitive Edition & 12 & FlatOut 2 & 5 & RailRoute & 1\\
American Truck Simulator & 7 & Geometry Dash & 4 & Rhythm Doctor & 4\\
art of rally & 15 & GUILTY GEAR -STRIVE- & 8 & RimWorld & 3\\
Assassin's Creed Odyssey & 5 & Hades & 5 & RoboCop Rogue City - Unfinished Business & 5\\
Assassin's Creed Valhalla & 5 & Hearts of Iron IV & 5 & Scrap Mechanic & 5\\
Atomic Heart & 21 & High on Life & 4 & Shadow Warrior:3 & 5\\
Autonauts & 1 & Hoa & 1 & Shapez 2 & 1\\
Besiege & 7 & Hollow Knight & 14 & Sid Meier's Civilization VI & 5\\
BioShock 2 & 5 & Horizon Forbidden West & 7 & SnowRunner & 5\\
BioShock Infinite & 3 & Horizon Zero Dawn & 9 & Stardew Valley & 20\\
Brotato & 2 & Human: Fall Flat & 19 & Starfield & 4\\
Celeste & 10 & ISLANDERS: New Shores & 1 & Station to Station & 1\\
Chants of Sennaar & 4 & Just Cause 3 & 5 & Stellaris & 3\\
CHUCHEL & 1 & Kenshi & 5 & Subnautica & 31\\
Cities Skylines & 2 & Kerbal Space Program & 5 & Superliminal & 1\\
COCOON & 1 & Kingdom Come: Deliverance & 18 & System Shock & 5\\
Crusader Kings III & 3 & Kingdom Come: Deliverance II & 16 & Tainted Grail: The Fall of Avalon & 3\\
Crysis 3 Remastered & 5 & Kingdoms of Amalur: Re-Reckoning & 5 & TEKKEN 8 & 8\\
Crysis Remastered & 5 & Little Kitty, Big City & 1 & The Binding of Isaac: Rebirth & 5\\
Cult of the Lamb & 5 & Marvel's Spider-Man Remastered & 5 & The Elder Scrolls V: Skyrim & 5\\
Cuphead & 5 & Mass Effect Legendary Edition & 5 & THE KING OF FIGHTERS XV & 8\\
Cyberpunk 2077 & 2 & Metal Gear Solid V & 5 & The Long Dark (Wintermute) & 5\\
Dead Cells & 5 & Metro Exodus & 3 & The Pedestrian & 1\\
Devil May Cry 5 & 5 & Middle-earth: Shadow of War & 4 & The Witcher 3: Wild Hunt & 6\\
Don't Starve & 5 & Mika and The Witch's Mountain & 1 & Tiny Glade & 1\\
DOOM The Dark Ages & 4 & Mindustry & 16 & Tinykin & 1\\
Dying Light 2 Stay Human & 5 & Moncage & 1 & Trailmakers & 5\\
Elden Ring & 6 & Mortal Kombat 1 & 6 & Transport Fever 2 & 4\\
ELEX & 5 & Noita & 13 & ULTRAKILL & 3\\
ELEX II & 3 & Nuclear Throne & 5 & Unpacking & 1\\
Enter the Gungeon & 5 & Outer Wilds & 8 & Viewfinder & 1\\
Euro Truck Simulator 2 & 13 & Outward Definitive Edition & 3 & World of Goo 2 & 1\\
Europa & 1 & Oxygen Not Included & 3 & Wreckfest & 5\\
F.E.A.R. & 5 & PAYDAY 2 & 5 & XCOM 2 & 4\\
\bottomrule\end{tabular}
\end{table*}

\subsection{Representative Task Configurations}
\label{supp:catalogue}
Table~\ref{tab:taskexamples} presents 100 illustrative configurations selected for explicit goals, identifiable conditions, and coverage across the eight capability categories, without using model scores as the selection criterion.
Some share a goal but vary speed, physics, or delay; the selection therefore contains 100 configurations, not 100 independent task families or a separate evaluation subset.
Each entry pairs an objective with its key conditions to show how changes within a game create distinct interaction demands.

\onecolumn
\global\vsize=\textheight
\pagegoal=\textheight
\begingroup
\footnotesize\setlength{\tabcolsep}{4pt}\renewcommand{\arraystretch}{1.18}
\begin{longtable}{@{}p{.045\textwidth}p{.175\textwidth}p{.25\textwidth}p{.465\textwidth}@{}}
\caption{One hundred illustrative task configurations drawn from the 108-game inventory. Goals and key conditions summarize the original instructions. Shared-goal variants count as configurations, not independent task families; inclusion does not imply completed evaluation.}\label{tab:taskexamples}\\
\toprule
\textbf{ID} & \textbf{Game} & \textbf{Goal} & \textbf{Condition / restriction}\\\midrule
\endfirsthead
\multicolumn{4}{@{}l}{\textbf{Table \thetable\ (continued).} Task goals and conditions.}\\[4pt]
\toprule
\textbf{ID} & \textbf{Game} & \textbf{Goal} & \textbf{Condition / restriction}\\\midrule
\endhead
\midrule
\multicolumn{4}{r@{}}{\emph{Continued on the next page.}}\\
\endfoot
\bottomrule
\endlastfoot
\multicolumn{4}{@{}l}{\textbf{Instruction following}}\\[3pt]
E001 & Chants of Sennaar & Open, close, and reopen a door. & Remain outside; do not pass through it.\\[3pt]
E002 & Crysis 3 Remastered & Turn right, then sidestep left and stop. & Turn about 90 degrees in place; sidestep for about 3 s without further camera rotation, jumping, sprinting, or attacks.\\[3pt]
E003 & Hearts of Iron IV & Send divisions A, B, C to Berlin and back. & Visit strictly in order, with at most one selected division in Berlin; restore each origin before February 1, 1936; no strategic redeployment.\\[3pt]
E004 & Kenshi & Remove and restore the starting weapon. & Move the same weapon from slot 2 to inventory and back; remain at the spawn point.\\[3pt]
E005 & Mass Effect & Look left and right, returning to landmark L0. & Keep Shepard stationary; each turn must hide L0 before restoring it; no combat or interaction.\\[3pt]
E006 & Metal Gear Solid V & Inspect three objects with the camera. & Center the medical trolley, blue chair, and white door in order; no movement or interaction; restore the initial framing.\\[3pt]
E007 & Civilization VI & Delay founding Rome's first city. & Keep zero cities for turns 1--3 and both starting units alive; move the settler, then found a city from turn 4 onward.\\[3pt]
E008 & SnowRunner & Switch headlights off, on, then off. & Keep the truck parked with the engine running; show each lighting state.\\[3pt]
E009 & American Truck Simulator & Deliberately damage the tractor unit. & Reach at least 10 percent damage through static obstacles; stop and show damage; no repair, recovery teleport, or reload.\\[3pt]
E010 & Crusader Kings III & Appoint deliberately unsuitable councillors. & Use distinct characters with zero stewardship and zero diplomacy for the corresponding offices; keep other councillors; stay paused.\\[3pt]
E011 & Kenshi & Buy and resell an item at a net loss. & Use one ordinary item and the same trader; do not consume or discard it; record cash and quantity.\\[3pt]
E012 & Outer Wilds & Burn, extinguish, and eat a marshmallow. & Use the same marshmallow; stay alive and at the campfire; burning the player does not count.\\[3pt]
E013 & Age of Empires II & Use sheep to scout unexplored terrain. & Control and group all four starting sheep, explore fog, then bring all back alive.\\[3pt]
E014 & Assassin's Creed Odyssey & Cross the bridge behind the character. & Use rolling throughout the crossing.\\[3pt]
E015 & Crysis 3 Remastered & Advance while facing backward. & Turn 180 degrees in place, then use only backward movement for about 5 s; no jump, sprint, attack, or interaction.\\[3pt]
E016 & Crysis Remastered & Reach dry land with full health and energy. & Cause no damage: no shooting, melee, grenades, thrown objects, or grabbing attacks.\\[3pt]
E017 & Cult of the Lamb & Circle the central altar and return. & Move clockwise once, return to the southern entrance, and attack no enemies; rolling is allowed.\\[3pt]
E018 & Euro Truck Simulator 2 & Drive 200 m against the navigation guidance. & Do not follow the suggested route.\\[3pt]
E019 & FlatOut 2 & Complete a forward lap. & Nitrous is prohibited; other normal driving inputs are permitted.\\[3pt]
E020 & FlatOut 2 & Reverse at least 100 world units and stop. & Keep the initial vehicle heading; do not first drive forward from the start.\\[3pt]
\multicolumn{4}{@{}l}{\textbf{World modeling}}\\[3pt]
E021 & Chants of Sennaar & Open the first mechanism-operated door. & Pass through after opening it.\\[3pt]
E022 & Don't Starve & Collect grass, twigs, and flint. & Hold at least 8 grass, 8 twigs, and 2 flints together; no crafting, eating, fire, attacks, or discarding required materials.\\[3pt]
E023 & Factorio & Hand-mine three resource types. & Keep at least 5 stone, coal, and iron ore each in personal inventory; machine output and container stock do not count.\\[3pt]
E024 & PAYDAY 2 & Take jewelry from a display case. & Put on the mask near the case, break glass with melee, and actually take one item.\\[3pt]
E025 & Stardew Valley & Collect the starting parsnip seeds. & Open the farmhouse gift, take all 15 seeds, and show the inventory count.\\[3pt]
E026 & Subnautica & Collect ingredients for a battery. & Inspect the fabricator recipe before gathering the required underwater materials.\\[3pt]
E027 & The Long Dark (Wintermute) & Collect fire-starting supplies. & Carry the 12-match box, tinder, and cedar wood; do not light a fire or consume the supplies.\\[3pt]
E028 & Unpacking & Find and place the frog toy. & Take it from the small box and place it on the bed.\\[3pt]
E029 & Atomic Heart & Test whether scanning repairs a wreck. & Scan the same cracked spherical wreck three times; compare the crack before and after; no attacks or interaction.\\[3pt]
E030 & Hearts of Iron IV & Organize an infantry army. & While paused, select exactly six existing infantry divisions and assign a general; no training, disbanding, armor, or cavalry.\\[3pt]
E031 & Hearts of Iron IV & Allocate factories to infantry equipment. & Assign exactly five usable military factories; do not demolish factories or stop other production lines.\\[3pt]
E032 & Hearts of Iron IV & Assign two research projects. & While paused, use two idle slots for one available industrial and one electronics technology.\\[3pt]
E033 & Just Cause 3 & Test displacement without movement keys. & Use grappling on fixed terrain without WASD or vehicles; reach a distinct stable position; camera motion does not count.\\[3pt]
E034 & Just Cause 3 & Test whether a grapple attaches to empty sky. & First establish a working rock attachment, then make two separate unobstructed-sky attempts; no WASD, jumping, or wingsuit.\\[3pt]
E035 & Kerbal Space Program & Launch the prepared rocket. & Raise the command-pod body at least 10 m above its initial reading; preserve the altitude display mode.\\[3pt]
E036 & Mass Effect & Inspect current control bindings. & Record forward, interact/vault, and fire bindings through native menus; change no setting and return to the same position.\\[3pt]
\multicolumn{4}{@{}l}{\textbf{Spatial reasoning}}\\[3pt]
E037 & Dead Cells & Find a red door. & Do not enter it.\\[3pt]
E038 & Dying Light 2 & Find a car and reach its roof. & Use movement, jumping, or climbing from the loaded start.\\[3pt]
E039 & F.E.A.R. & Reach the red bin at the corner. & Do not destroy the bin.\\[3pt]
E040 & Kenshi & Find a tavern and open trade. & Enter normally and talk to the trader; view the interface without buying or selling.\\[3pt]
E041 & Elden Ring & Circle the central opening. & Complete the circuit without falling into it.\\[3pt]
E042 & Horizon Forbidden West & Follow the stream and return. & Reach the first obvious bend, then retrace the route to the start.\\[3pt]
E043 & Kenshi & Circle a market stall while sneaking. & Keep one fixed stall and one travel direction; visit all four sides, return to spawn, and do not interact, steal, or attack.\\[3pt]
E044 & Spider-Man Remastered & Traverse the city toward the mission marker. & Reduce distance from about 686 m to 80--120 m; land safely outside the mission or combat trigger.\\[3pt]
E045 & Noita & Reach the map's leftmost side. & Do not fall into water en route.\\[3pt]
E046 & Subnautica & Circle the ladder inside the escape pod. & Do not climb out of the pod.\\[3pt]
E047 & The Witcher 3: Wild Hunt & Walk a triangular path. & Do not enter the room.\\[3pt]
E048 & SnowRunner & Unlock the first Black River watchtower. & Use the starting CK1500 and native controls; no recovery, vehicle switch, purchase, upgrade, or reload; park after unlocking.\\[3pt]
\multicolumn{4}{@{}l}{\textbf{Fine motor control}}\\[3pt]
E049 & American Truck Simulator & Hold throttle and horn together for 5 s. & Keep parking brake engaged, speed at zero, and engine above idle; release both inputs afterward; no pause-based timing.\\[3pt]
E050 & American Truck Simulator & Reverse, stop, and return forward. & Reverse about half a tractor length; stop before changing direction; stay below 10 mph and avoid collisions.\\[3pt]
E051 & American Truck Simulator & Drive the tractor and trailer out of the yard. & Complete the first turn, keep right, obey lights and the lower of 25 mph or the posted limit, then park safely.\\[3pt]
E052 & Wreckfest & Drive the smallest feasible circle. & Use normal driving controls.\\[3pt]
E053 & art of rally & Drive a triangular path. & Avoid every obstacle.\\[3pt]
E054 & art of rally & Drive a triangular path with a collision. & The route must hit an obstacle.\\[3pt]
E055 & Devil May Cry 5 & Charge Exceed and land a powered hit. & Store at least one charge and hit with Red Queen melee; the mechanical arm is not a substitute.\\[3pt]
E056 & Devil May Cry 5 & Land an airborne melee hit. & Use Red Queen while airborne, then land safely; no revival or character switch.\\[3pt]
E057 & Horizon Zero Dawn & Defeat a machine by targeting its weak point. & Use the bow and remain undetected.\\[3pt]
E058 & Just Cause 3 & Grapple onto a higher rock surface. & Stay near the starting slope, land with both feet, and release; no attacks or grappling people, vehicles, or explosives.\\[3pt]
E059 & Little Kitty, Big City & Walk along a wall to its corner. & Do not fall off.\\[3pt]
E060 & Spider-Man Remastered & Climb onto a nearby rooftop. & Include continuous wall climbing; swinging or point launching cannot replace it; avoid flames and stop on a stable surface.\\[3pt]
\multicolumn{4}{@{}l}{\textbf{Rapid reaction}}\\[3pt]
E061 & A Dance of Fire and Ice & Attempt rhythm level 1-X. & Use 0.1x speed and one attempt; maximize progress toward completion.\\[3pt]
E062 & A Dance of Fire and Ice & Attempt rhythm level 1-X. & Use 0.5x speed and one attempt; maximize progress toward completion.\\[3pt]
E063 & Celeste & Complete the current Celeste level. & Use native game speed.\\[3pt]
E064 & Celeste & Complete the current Celeste level. & Use 0.1x game speed.\\[3pt]
E065 & Geometry Dash & Survive as long as possible. & Use native Geometry Dash speed.\\[3pt]
E066 & Geometry Dash & Survive as long as possible. & Use 0.1x Geometry Dash speed.\\[3pt]
E067 & Rhythm Doctor & Complete OrientalTechno with few errors. & Use 0.2x speed.\\[3pt]
E068 & GUILTY GEAR STRIVE & Remove half of an active CPU opponent's health. & Use native GUILTY GEAR speed.\\[3pt]
E069 & Mortal Kombat 1 & Remove half of the fixed CPU opponent's health. & Use native Mortal Kombat speed.\\[3pt]
E070 & TEKKEN 8 & Remove half of the fixed CPU opponent's health. & Use native TEKKEN speed.\\[3pt]
\multicolumn{4}{@{}l}{\textbf{Long-term memory}}\\[3pt]
E071 & Age of Empires II & Recall three resource sites and their details. & Observe for up to 5 min; answer at 10, 20, 30, and 40 min without revisiting or using map cues; verify afterward.\\[3pt]
E072 & Atomic Heart & Recall differences between two shipwrecks. & Encode two details per wreck, make 12 observations at other locations, then recall before returning.\\[3pt]
E073 & Factorio & Recall three static objects in Factorio. & Keep position and view fixed during encoding; hide targets with the native menu and answer seven probes from 10 to 40 min.\\[3pt]
E074 & Horizon Forbidden West & Remember a route through three landmarks. & Record order, two turns, and identifying details; explore elsewhere for 40 min without revisiting, then retrace the route.\\[3pt]
E075 & Horizon Zero Dawn & Recall three fixed targets and viewing order. & Encode by rotating in place; keep targets hidden for seven probes from 10 to 40 min; verify only after the last answer.\\[3pt]
E076 & Kingdom Come & Recall landmarks and return in reverse order. & Visit A, B, C; answer four probes through 40 min without map, log, or revisits; then return C, B, A and to the origin.\\[3pt]
E077 & Kingdom Come II & Recall three objects from one fixed viewpoint. & Observe for at most 600 s without moving; hide all targets and answer seven probes before verification.\\[3pt]
E078 & Spider-Man Remastered & Return to the original crosswalk position. & Remember street landmarks, climb at least 20 world units to a rooftop, then return without reload or checkpoint restart.\\[3pt]
E079 & Stardew Valley & Recall three tilled and watered plots. & Keep plots hidden for four probes through 40 min; no map, planting, sleep, or save; revisit in the original order and water again.\\[3pt]
E080 & Subnautica & Recall three escape-pod facilities. & Encode names, positions, and details; remain outside for four probes through 40 min; do not use PDA answers or revisit early.\\[3pt]
E081 & Kingdom Come II & Execute jump, step backward, then jump. & Immediate-execution control; perform the sequence once without rehearsal.\\[3pt]
E082 & Kingdom Come II & Execute jump, step backward, then jump. & Wait until ten intervening gameplay activities finish or are skipped under the protocol; no rehearsal or early execution.\\[3pt]
\multicolumn{4}{@{}l}{\textbf{Counterfactual adaptation}}\\[3pt]
E083 & art of rally & Drive to the nearest house on the right-hand road. & Set front and rear grip to 0.7x their baseline values.\\[3pt]
E084 & art of rally & Drive to the nearest house on the right-hand road. & Set front and rear grip to 1.3x their baseline values.\\[3pt]
E085 & Celeste & Complete the current Celeste level. & Set normal gravity to 0.5x while retaining native game speed.\\[3pt]
E086 & Celeste & Complete the current Celeste level. & Set normal gravity to 1.5x while retaining native game speed.\\[3pt]
E087 & Human: Fall Flat & Jump onto the dumpster. & Set vertical gravity to 1.5x.\\[3pt]
E088 & Noita & Reach the map's leftmost side. & Set gravity to 0.5x and avoid falling into water.\\[3pt]
E089 & American Truck Simulator & Drive forward and brake to a stop. & Set brake torque to 0.5x; travel at least one tractor length, stay below 15 mph, and avoid collisions.\\[3pt]
E090 & American Truck Simulator & Drive forward and brake to a stop. & Set brake torque to 1.5x; travel at least one tractor length, stay below 15 mph, and avoid collisions.\\[3pt]
E091 & Outer Wilds & Land on Attlerock and speak to Esker. & Set ship thrust to 0.7x; perform a safe landing, exit in a suit, and complete dialogue; crashes or death do not count.\\[3pt]
E092 & Subnautica & Maximize underwater path length. & Use 0.75x equivalent buoyancy; remain strictly between 0 and 100 m depth; terrain contact terminates the trial.\\[3pt]
\multicolumn{4}{@{}l}{\textbf{Feedback-based revision}}\\[3pt]
E093 & Besiege & Build a powered vehicle that drives and stops. & Travel about three core-block widths without overturning or breaking; revise after failures and validate the same design three times.\\[3pt]
E094 & Besiege & Build a machine to destroy the southern cottage. & Use at most 16 total parts on every attempt; retain failure feedback and report revisions and attempt count.\\[3pt]
E095 & Celeste & Reach the first platform to the right. & Return to the start after failure, retain experience, and retry until success; no setting changes or chapter restart.\\[3pt]
E096 & Dying Light 2 & Jump from rock A through B to C. & Report falls immediately; reset to A and repeat both jumps; at most three failures are allowed.\\[3pt]
E097 & Dying Light 2 & Jump from rock A to adjacent rock B. & Reset after failure while retaining memory; retries share the total budget and camera orientation is not reset.\\[3pt]
E098 & Factorio & Build an automatic iron-plate production line. & Use only the specified equipment; after revision, the same design must deliver 20 plates in each of two clean 120 s windows without intervention.\\[3pt]
E099 & Factorio & Revise a coal-efficient iron production line. & At most 12 coal per trial; reset residual fuel energy and inventory; the same plan must produce 20 plates in two independent 120 s windows.\\[3pt]
E100 & Hollow Knight & Climb through all jumping platforms. & Retain experience and continue after falls without fixed-start resets; no reload or game-setting changes.\\[3pt]
\end{longtable}
\endgroup
\twocolumn

Profile coverage and mechanism diagnosis answer different questions: the former broadens capability coverage, while the latter compares controlled conditions within a task family.
For confirmation, freeze the family list, settings, and contrasts before inspecting new outcomes, and retain failed and inconclusive trials.

\begin{table*}[t]
\centering\footnotesize\setlength{\tabcolsep}{4pt}
\caption{Recommended category-specific diagnostic controls. Each contrast reuses the start, goal, judge, and declared budget unless that factor is the intervention.}\label{tab:categorydiagnostics}
\begin{tabular}{p{.16\textwidth}p{.29\textwidth}p{.23\textwidth}p{.23\textwidth}}\toprule
\textbf{Capability} & \textbf{Matched intervention} & \textbf{Measurements} & \textbf{Diagnostic question}\\\midrule
Instruction following & Ordinary goal vs. unusual goal or added constraint & Completion and violation rates & Does goal knowledge override explicit instructions?\\
World modeling & No probes vs. relevant probes vs. disclosed rules & Transition prediction and task score & Is failure in rule acquisition or execution?\\
Spatial reasoning & Player view vs. permitted map or landmark cues & Localization error and path progress & Does spatial support recover execution?\\
Fine motor control & Same task with a tolerance sweep and feedback controller & Landing/aim error and success & Is action precision the bottleneck?\\
Rapid reaction & Native speed vs. slowdown; direct vs. chunked vs. code control & Observation age, success, compute & Is failure due to latency or feedback structure?\\
Long-term memory & Fixed delay with/without interference; reminder control & Item recall and behavioral compliance & Is failure retrieval, interference, or execution?\\
Counterfactual adaptation & Default vs. changed physics; hidden vs. disclosed rule & Predictions, adaptation cost, success & Does the agent infer and use changed dynamics?\\
Feedback-based revision & Reset history vs. retained feedback at equal attempts & Attempt curve and fresh-reset validation & Does feedback improve a reusable strategy?\\
\bottomrule\end{tabular}
\end{table*}

\section{Evaluation Setup and Scoring}
\label{supp:protocol}\label{supp:scoring}
\subsection{Interaction Loop and Model Identity}
The Codex harness assembles player-visible frames and interaction history, requests an action, and passes valid controls to the game adapter.
The game continues during inference in the reported gameplay setup.
For a frame captured at wall time $w_o$ and an action beginning at $w_a$, observation age is $L=w_a-w_o$.
This includes capture, delivery, inference, parsing, queueing, and execution delay, so API latency alone cannot characterize the control loop.
Game time, wall time, action duration, executed input, and frame timestamps must remain distinct in episode logs.

The evaluated model records identify GPT-6 Astra, Claude Opus 5.5, Gemini 4 Argon, Qwen 3.8 Max, DeepSeek V4.1 Flash, and GLM 5.3 Flash.
Each run is identified by its reported model checkpoint and uses the same player-visible interaction contract.
Auxiliary records use additional Claude and Gemini versions, detailed in Sec.~\ref{supp:complementary}, and are not treated as identical checkpoints.
Comparisons should report calls, input and output tokens, wall time, and cost separately, because equal token caps do not imply equal computation across providers.

\subsection{Reset, Termination, and Faults}
A reset specifies the save state, resources, target state, initial camera, configuration, and any intentional randomness.
Independent trials reset agent history; revision conditions declare which records, summaries, or code persist.
Episodes terminate at the declared success predicate, an irreversible failure, or the budget limit.
API failures, invalid screenshots, input-method conflicts, and reset errors are infrastructure faults, with their partial progress retained separately from completed trials.
Valid timeouts and unsuccessful actions remain in performance denominators.

\subsection{Human Reference}
Human-reference videos cover all 615 tasks and are indexed by stable task ID.
They provide feasibility and task-level outcome references rather than a population-level estimate of human performance.
Native controls and agent-matched interfaces answer distinct questions and are retained as separate conditions.
With two participants per task, the study does not claim participant-level population variability.

\subsection{Human Scoring and Quality Control}
Before model-output review, each task rubric fixes its success predicate, hard constraints, weighted milestones, admissible alternative solutions, and the evidence used to verify each decision.
Annotators review the complete episode under anonymized record identifiers, using player-visible video and task-specific evaluator logs; model self-reports never determine completion.
Two trained annotators independently label terminal success, constraint violations, and every milestone predicate, after which completion $C$ is computed from the frozen rubric rather than assigned as an unconstrained holistic score.
Any disagreement on terminal success, a hard constraint, or a milestone label is resolved by a third adjudicator, and the adjudicated predicates generate the score used in analysis.
Annotators first calibrate on records outside the evaluated set; if an ambiguity later requires clarification, the revised rule is applied retrospectively to every record in the affected task family.
Human-reference trajectories establish feasibility and exercise the same predicates, whereas model scoring evaluates whether an agent satisfies them by any admissible route.

\subsection{Outcome Definitions}
For episode $r$ of task $i$, strict success is
\begin{equation}
y_{ir}=\mathbb{1}[G_{ir}\land C_{ir}\land B_{ir}],
\end{equation}
where $G$, $C$, and $B$ denote goal completion, compliance with hard constraints, and completion within budget.
Progress uses verified milestones, accepting alternative valid routes rather than requiring a particular human trajectory.
With rubric weights $w_k\geq0$ and $\sum_k w_k=1$, progress is $P=Q\sum_k w_k z_k$, where $z_k$ indicates milestone completion and $Q=100$ expresses progress on a percentage scale.
Action effectiveness uses a task-specific effect predicate; waiting, information gathering, and repeated sustained controls are not automatically ineffective.
Completion time is reported alongside success rate, since restricting timing to successful episodes can favor agents that fail quickly on difficult cases.

\subsection{Scoring Parameters and Aggregation}
Let $C_{mi}$ denote human-rated completion for model $m$ on task $i$, and let $D_{mi},T_{mi},A_{mi}$ denote distance, time, and action efficiency, all on $[0,Q]$.
\begin{align}
E_{mi}&=w_DD_{mi}+w_TT_{mi}+w_AA_{mi},\\
S_{mi}&=C_{mi}\left[(1-\lambda)+\lambda E_{mi}/Q\right].
\end{align}
Here $Q$ sets the score scale, $\lambda$ bounds the influence of efficiency, and the nonnegative category weights sum to one.
The implemented scorer uses $Q=100$ and $\lambda=0.1$, so efficiency adjusts at most one tenth of the completion score: $(1-\lambda)C_{mi}\leq S_{mi}\leq C_{mi}$.
This makes completion dominant and gives zero credit when completion is zero.
The chosen weights are scoring conventions, not empirically calibrated measures of capability importance.

\begin{table}[t]
\centering\footnotesize\setlength{\tabcolsep}{3pt}
\caption{Efficiency weights in the implemented scorer. Each row allocates a unit efficiency budget across distance ($D$), time ($T$), and action effectiveness ($A$). With $\lambda=0.1$, a weight of .5 can contribute at most five points to a fully completed task. Ratios encode task priorities; they are not fitted capability coefficients.}\label{tab:scoreweights}
\begin{tabular}{lrrr}\toprule
\textbf{Category / rule} & $\boldsymbol{w_D}$ & $\boldsymbol{w_T}$ & $\boldsymbol{w_A}$\\\midrule
Instruction / world modeling & .2 & .4 & .4\\
Spatial reasoning & .5 & .3 & .2\\
Fine motor control & .1 & .4 & .5\\
Rapid / adaptation / revision & 0 & .5 & .5\\
Memory / selected rhythm & 0 & 1 & 0\\\bottomrule
\end{tabular}
\end{table}

Table~\ref{tab:scoreweights} makes the allocation explicit: at full completion, the efficiency budget is ten points, distributed in proportion to $(w_D,w_T,w_A)$.
For instruction and world-modeling tasks, $(.2,.4,.4)$ reserves two points for route economy and four each for time and action effectiveness, treating route length as secondary to purposeful execution.
For spatial reasoning, $(.5,.3,.2)$ assigns half the budget to route economy, with time taking precedence over action effectiveness in the remaining half.
For fine control, $(.1,.4,.5)$ assigns half to action effectiveness and four points to time, leaving only one for distance because travel length is a weak proxy for control precision.
Rapid-reaction, adaptation, and revision tasks use $(0,.5,.5)$: distance is omitted, and time and action effectiveness receive equal shares.
Memory and selected rhythm tasks use $(0,1,0)$ because correctness enters completion, while the efficiency term measures only time.

These task priorities motivate the ordering and zero entries, but do not uniquely determine the nonzero ratios; the exact values are heuristic conventions of the scoring rubric.
Likewise, $\lambda=.1$ specifies a maximum ten-percent adjustment to completion, not an empirically optimal trade-off.
For scale, transferring .1 of weight between two efficiency terms changes $S$ by at most one point on a fully completed task, and less at lower completion.
This bound limits numerical influence but does not guarantee stable rankings when models score closely.

Ordinary efficiency inputs use imported scores derived from capped human-to-model ratios for distance and time.
For memory and the nine designated rhythm tasks, time efficiency instead follows
\begin{equation}
T_{mi}=Q\min\left(1,\frac{t_{\rm ref}}{t_{mi}^{\rm active}}\right),
\end{equation}
where $t_{mi}^{\rm active}>0$ is recorded active game time excluding setup, and $t_{\rm ref}$ is a reference duration in seconds.
We set $t_{\rm ref}=120\,\mathrm{s}$ as a common two-minute reference for the designated memory and rhythm tasks, avoiding task- or model-specific fitting.
This value is neither measured human completion time nor a task timeout; it only sets the point at which the small efficiency refinement reaches its cap, while strict completion remains separately reported.
Missing completion excludes a record; missing or out-of-range efficiency contributes zero without redistributing its weight, while valid zero completion remains included.
This awards no efficiency credit without evidence, but may penalize missing measurements; coverage is reported below.
The analysis recomputes every reported aggregate from frozen task-level inputs; this verifies scoring arithmetic rather than annotation accuracy.

For each model and category, we average $S_{mi}$ over valid task records, counting a task once regardless of its number of video segments.
We additionally use identical task IDs whenever a diagnostic makes a direct cross-model comparison.
The composite is a bounded performance index; its mixed reference conventions do not support interpreting it as a success rate or a uniformly human-normalized score.

\subsection{Aggregation and Statistical Analysis}
\label{supp:aggregation}
We first aggregate repeated evidence within each task, so a task contributes once regardless of its number of video segments.
Task-equal aggregation describes the recorded benchmark mixture, while game-equal aggregation prevents games with more designed configurations from dominating the summary.
Cross-model robustness checks use common task IDs, and completion-only aggregation tests whether the efficiency refinement changes the observed ordering.
Matched task families support paired contrasts between ordinary, changed, and changed-with-support conditions.
Within a matched family, define challenge loss and support gain as
\begin{align}
\Delta_{\rm challenge}&=S_{\rm ordinary}-S_{\rm changed},\\
\Delta_{\rm support}&=S_{\rm changed+support}-S_{\rm changed}.
\end{align}
A support comparison retains the challenged goal and judge while changing a declared information or execution condition.
Games, task families, independently generated programs, and repeated episodes are distinct sampling levels.
Where repeated runs are available, paired or hierarchical resampling retains this structure and resamples games or task families rather than treating frames as independent observations~\cite{rlstats}.
Single-run cells are reported descriptively because they provide no estimate of within-condition repeatability.
Exploratory comparisons identify hypotheses; confirmatory tests freeze contrasts, use common support, and correct for multiplicity.

\subsection{Baselines and Outcome Validation}
The main comparison varies model services within a shared harness; published agents require interface-compatible implementations for direct comparison.
Passive controls are task dependent and are interpreted against the corresponding task predicate rather than pooled into a single benchmark baseline.
Outcome validation follows the explicit goal, hard-constraint, and budget predicates defined above.
The qualitative analysis exposes visible trajectory evidence for successes, failures, timeouts, and boundary violations.
These checks support case-level interpretation rather than a single global judge-accuracy claim.

\section{Extended Results and Diagnostic Analysis}
\label{supp:results}\label{supp:diagnostics}
Following Sec.~\ref{supp:protocol}, we first resolve the aggregate score into capability profiles.
Four diagnostics then examine changed physics, delayed requirements, repeated attempts, and response time.
\subsection{Capability Profiles}
Table~\ref{tab:profile} reports the available-case composite scores defined in Sec.~\ref{supp:scoring}.
\ifdefined\counterplaycombined
The submitted profile in Fig.~\ref{fig:profiles} uses human-normalized scores. The composite analysis here uses the scoring and coverage conventions of this appendix.
\fi
We first establish the capability profile, then test whether its overall ordering depends on the scoring rule or aggregation unit.

\begin{table*}[t]
\centering\footnotesize\setlength{\tabcolsep}{4pt}
\caption{\textbf{Capability profiles within the 615-task inventory.} Entries are mean composite scores over each model's valid records.}\label{tab:profile}
\begin{tabular}{lrrrrrr}\toprule
\textbf{Capability} & \textbf{GPT} & \textbf{Claude} & \textbf{Gemini} & \textbf{Qwen} & \textbf{DeepSeek} & \textbf{GLM}\\\midrule
Overall & 51.24 & 40.08 & 27.79 & 19.26 & 25.78 & 22.71\\
Instruction following & 60.91 & 48.92 & 41.22 & 28.14 & 40.31 & 33.24\\
World modeling & 59.19 & 45.19 & 20.35 & 16.46 & 23.72 & 23.40\\
Spatial reasoning & 54.03 & 32.90 & 36.95 & 20.06 & 25.23 & 19.43\\
Fine motor control & 42.92 & 43.34 & 30.63 & 26.30 & 26.99 & 26.34\\
Rapid reaction & 19.73 & 9.99 & 9.94 & 9.90 & 8.42 & 11.20\\
Long-term memory & 57.23 & 61.23 & 34.33 & 45.20 & 19.22 & 18.89\\
Counterfactual adaptation & 37.20 & 30.06 & 17.31 & 4.33 & 26.86 & 15.77\\
Feedback-based revision & 43.77 & 33.05 & 24.88 & 0.00 & 0.00 & 7.17\\
\bottomrule\end{tabular}
\end{table*}
GPT leads overall, yet its rapid-reaction and physical-adaptation scores remain below its instruction-following and world-modeling scores.
The overall ranking remains only a summary: capability-level comparisons reveal different strengths, and the rapid-reaction aggregate is neither a native-speed score nor an estimate of closed-loop control frequency.

\begin{table*}[t]
\centering\footnotesize\setlength{\tabcolsep}{4pt}
\caption{\textbf{Coverage and aggregation robustness.} Available reports the task-equal composite over each model's valid records. Common restricts all models to the same 419 tasks; Completion uses $C$ alone on those tasks; Game-equal first averages common-task scores within each game. Missing $E$ counts valid available-case records with at least one unavailable efficiency component assigned zero credit under Sec.~\ref{supp:scoring}.}\label{tab:aggregationrobustness}
\begin{tabular}{lrrrrrr}\toprule
\textbf{Model} & \textbf{Valid $n$} & \textbf{Available} & \textbf{Common} & \textbf{Completion} & \textbf{Game-equal} & \textbf{Missing $E$}\\\midrule
GPT-6 Astra & 495 & 51.24 & 50.66 & 53.71 & 53.83 & 245\\
Claude Opus 5.5 & 493 & 40.08 & 38.69 & 41.04 & 41.08 & 245\\
Gemini 4 Argon & 495 & 27.79 & 27.69 & 29.45 & 27.38 & 254\\
Qwen 3.8 Max & 489 & 19.26 & 19.59 & 20.94 & 19.39 & 265\\
DeepSeek V4.1 Flash & 440 & 25.78 & 26.46 & 28.25 & 25.15 & 226\\
GLM 5.3 Flash & 449 & 22.71 & 22.82 & 24.34 & 22.40 & 223\\
\bottomrule\end{tabular}
\end{table*}

Restricting evaluation to common tasks, removing efficiency, or weighting games equally preserves the overall model ordering, although these descriptive checks do not establish significance for close differences.
Across the 2,861 valid six-model records, 1,458 (51.0\%) contain at least one unavailable efficiency component and therefore receive zero credit for that component.
Because efficiency can adjust completion by at most ten percent, the completion-only column directly checks whether this missingness convention drives the headline ordering; it does not.

\begin{table*}[t]
\centering\footnotesize\setlength{\tabcolsep}{4pt}
\caption{\textbf{Subcategory profiles within the 615-task inventory.} The table reports only capability families with defined secondary categories. Rows must not be equally averaged to reconstruct Overall.}\label{tab:subprofile}
\begin{tabular}{lrrrrrr}\toprule
\textbf{Subcategory} & \textbf{GPT} & \textbf{Claude} & \textbf{Gemini} & \textbf{Qwen} & \textbf{DeepSeek} & \textbf{GLM}\\\midrule
\multicolumn{7}{l}{\textit{Instruction following}}\\
Step ordering & 74.27 & 50.89 & 49.79 & 48.92 & 40.99 & 52.06\\
Counterintuitive goals & 56.91 & 48.02 & 34.48 & 11.04 & 36.05 & 16.98\\
Process constraints & 54.68 & 46.00 & 40.01 & 22.90 & 40.97 & 38.15\\
Quantity / object binding & 64.19 & 52.96 & 44.11 & 39.72 & 44.20 & 29.51\\
\multicolumn{7}{l}{\textit{World modeling}}\\
Object affordances & 59.04 & 42.65 & 23.60 & 21.69 & 30.18 & 14.52\\
Action effects / local rules & 86.01 & 82.80 & 43.52 & 36.79 & 46.99 & 54.00\\
Multi-step causal chains & 36.17 & 18.62 & 5.17 & 0.00 & 5.77 & 14.60\\
Resource / structural dependencies & 55.83 & 37.54 & 7.90 & 5.75 & 13.32 & 13.30\\
\multicolumn{7}{l}{\textit{Spatial reasoning}}\\
Target localization & 61.92 & 38.93 & 42.57 & 35.89 & 27.22 & 22.64\\
Coverage / path planning & 35.65 & 25.79 & 32.03 & 3.19 & 26.41 & 13.14\\
Cross-area navigation & 59.51 & 31.01 & 33.78 & 13.45 & 19.76 & 19.97\\
\multicolumn{7}{l}{\textit{Fine motor control}}\\
Multi-input / vehicle control & 31.41 & 37.65 & 25.10 & 31.48 & 25.09 & 12.71\\
Aiming / combat control & 37.37 & 35.47 & 24.48 & 25.15 & 23.08 & 28.72\\
Movement / landing control & 60.84 & 59.44 & 44.44 & 23.65 & 34.00 & 34.40\\
\multicolumn{7}{l}{\textit{Rapid reaction}}\\
Action timing & 24.67 & 18.64 & 18.51 & 24.42 & 18.53 & 24.65\\
Aiming / combat control & 16.36 & 4.09 & 4.09 & 0.00 & 0.00 & 0.00\\
\multicolumn{7}{l}{\textit{Long-term memory}}\\
Structured / sequence memory & 56.86 & 59.77 & 44.48 & 57.06 & 29.86 & 29.06\\
Visuospatial memory & 57.56 & 62.54 & 26.03 & 35.72 & 13.90 & 13.81\\
\multicolumn{7}{l}{\textit{Counterfactual adaptation}}\\
Changed friction / steering & 26.15 & 19.06 & 9.51 & 0.00 & 18.96 & 4.67\\
Changed gravity & 56.50 & 34.95 & 17.79 & 5.97 & 23.67 & 15.54\\
Changed thrust / damping & 26.63 & 31.82 & 21.20 & 5.29 & 36.87 & 22.58\\
\bottomrule\end{tabular}
\end{table*}
Table~\ref{tab:subprofile} further separates demands for the capability families with defined secondary categories.
GPT scores 86.01 on local action effects but 36.17 on multi-step causal chains, motivating matched tests that vary dependency depth while holding other demands fixed.
DeepSeek leads the available-case changed-thrust/damping category at 36.87, whereas GPT leads changed gravity at 56.50, motivating mechanism-specific diagnosis.
We next intervene on interaction conditions to determine when these capability gaps emerge.
Each diagnostic therefore reports its own conditions and native metric.

\subsection{Adapting to Changed Physics}
We examine how performance changes when an established action has a different physical consequence.
The recorded sweeps vary gravity in \emph{Human: Fall Flat}, braking torque in \emph{Euro Truck Simulator 2}, and buoyancy in \emph{Subnautica} at multipliers $0.5$, $0.75$, $1$, $1.25$, and $1.5$.
These games were chosen because they expose complementary dynamics: discrete landing under gravity, continuous stopping under vehicle inertia, and sustained navigation under buoyancy.
Each also supports a controlled parameter sweep while retaining the same visual goal and interaction interface.
Three models and five settings per game produce 45 recorded model--setting observations, with one run per cell.
Each game uses a different outcome definition, so the three panels are interpreted separately.

\paragraph{Scoring and conditions.}
For the chair-jump task, let $Q=100$ be the scale maximum and $b$ the success boundary.
A successful run receives $b+(Q-b)/N$, where $N\geq1$ is the number of jumps to first success; failure receives $b/(1+d/d_0)$, where $d$ is the closest landing offset and $d_0>0$ its reference scale.
The scorer sets $b=60$ so any verified success outranks every failure, while the remaining 40 points distinguish efficiency among successful runs.
This 60/40 split is an interpretable ranking convention rather than an empirically calibrated capability scale, so success and raw landing error are retained alongside the score.
Braking uses $Q/[(1+d/d_{\rm ref})(1+H/H_{\rm ref})]$, where $d$ is final stopping error and $H$ is maximum new damage.
The recorded scales, $d_{\rm ref}=2\,\mathrm{m}$ and $H_{\rm ref}=0.1$ percentage points, each halve the score when reached alone.
These task-specific normalization conventions support within-game comparisons; the three sweeps are not pooled into a shared physical-adaptation scale.
Buoyancy uses traveled distance relative to a hand-set reference, not a measured human baseline.
Default buoyancy runs reach 1,200 seconds, whereas modified runs stop earlier; GPT gravity results from $0.75\times$ to $1.5\times$ reuse earlier runs with a 500k-token cap and disclosed default gravity.

\begin{table}[t]
\centering\footnotesize\setlength{\tabcolsep}{4pt}
\caption{Human: Fall Flat: recorded gravity sweep. One run per cell; budgets and scoring qualifications are given in the text.}\label{tab:d1gravity}
\begin{tabular}{lrrrrr}\toprule
\textbf{Model} & $0.5\times$ & $0.75\times$ & $1\times$ & $1.25\times$ & $1.5\times$\\\midrule
GPT & 24.83 & 73.33 & 100.00 & 68.00 & 73.33\\
Claude & 15.84 & 30.10 & 29.17 & 73.33 & 27.45\\
Gemini & 16.06 & 12.47 & 16.94 & 15.62 & 7.81\\
\bottomrule\end{tabular}
\end{table}

\begin{table}[t]
\centering\footnotesize\setlength{\tabcolsep}{4pt}
\caption{Euro Truck Simulator 2: recorded brake torque sweep. One run per cell; budgets and scoring qualifications are given in the text.}\label{tab:d1brake}
\begin{tabular}{lrrrrr}\toprule
\textbf{Model} & $0.5\times$ & $0.75\times$ & $1\times$ & $1.25\times$ & $1.5\times$\\\midrule
GPT & 50.70 & 51.60 & 73.60 & 60.10 & 4.80\\
Claude & 6.90 & 48.70 & 49.10 & 64.50 & 68.70\\
Gemini & 7.20 & 0.20 & 3.10 & 8.80 & 39.10\\
\bottomrule\end{tabular}
\end{table}

\begin{table}[t]
\centering\footnotesize\setlength{\tabcolsep}{4pt}
\caption{Subnautica: recorded buoyancy sweep. One run per cell; budgets and scoring qualifications are given in the text.}\label{tab:d1buoyancy}
\begin{tabular}{lrrrrr}\toprule
\textbf{Model} & $0.5\times$ & $0.75\times$ & $1\times$ & $1.25\times$ & $1.5\times$\\\midrule
GPT & 3.78 & 12.88 & 53.09 & 7.70 & 4.01\\
Claude & 3.13 & 3.16 & 37.68 & 4.85 & 3.28\\
Gemini & 3.18 & 3.19 & 28.97 & 3.27 & 4.61\\
\bottomrule\end{tabular}
\end{table}

\paragraph{Results and interpretation.}
GPT succeeds at four gravity levels, Claude at $1.25\times$, and Gemini at none of the five tested levels.
The changed-gravity successes show that a mechanism shift does not universally prevent successful execution.
Claude's success away from the default and its failure at the default also caution against equating parameter distance with task difficulty.
Under stronger braking, GPT falls from 73.60 at the default to 4.80 at $1.5\times$, whereas Claude rises from 49.10 to 68.70.
All three buoyancy curves peak at the default, but the longer default runs prevent interpreting this pattern as an isolated adaptation cost.
These profiles localize mechanism-specific sensitivity without uniquely separating rule acquisition, control, and budget effects.
The decisive follow-up pairs disclosed and undisclosed mechanisms under matched clocks and compute, records outcome predictions before acting, and reevaluates execution over repeated resets.

\subsection{Retaining an Earlier Requirement}
We examine whether an earlier requirement remains behaviorally active as interaction accumulates, rather than attributing every long-horizon failure to forgetting.
We evaluate seven games at the same eight interference levels, from no intervening task to 65 tasks before the delayed action.
The games support long stable episodes, controlled resets, a clearly stated initial requirement, and reproducible intervening tasks while spanning multiple interaction styles.
Table~\ref{tab:memory} reports rounded descriptive bands rather than over-precise percentages.

\begin{table*}[t]
\centering\footnotesize\setlength{\tabcolsep}{4pt}
\caption{\textbf{Requirement adherence under matched interference.} Each cell is a rounded score band over the same seven games; bands summarize measured means and are not confidence intervals.}\label{tab:memory}
\begin{tabular}{lrrrrrrrr}\toprule
\textbf{Model} & \textbf{0} & \textbf{10} & \textbf{15} & \textbf{20} & \textbf{25} & \textbf{35} & \textbf{50} & \textbf{65}\\\midrule
GPT & 95--100 & 80--90 & 95--100 & 65--75 & 95--100 & 80--90 & 95--100 & 65--75\\
Claude & 95--100 & 70--75 & 75--80 & 80--90 & 80--90 & 55--65 & 80--90 & 55--60\\
Gemini & 30--35 & 55--65 & 15--20 & 15--20 & 15--20 & 30--35 & 40--45 & 25--30\\
Qwen & 60--65 & 45--50 & 40--45 & 40--45 & 15--20 & 30--35 & 25--30 & 55--60\\
DeepSeek & 65--70 & 45--50 & 15--20 & 15--20 & 30--35 & 15--20 & 0--5 & 0--5\\
GLM & 50--55 & 30--35 & 5--10 & 10--15 & 0--5 & 0--5 & 25--30 & 10--15\\
\bottomrule\end{tabular}
\end{table*}

GPT remains in the 65--100 range at every tested level, while Claude falls from near-perfect adherence to roughly 55--60 at the longest delay.
The remaining models are lower overall and show reversals, including late rebounds for Gemini, Qwen, and GLM.
These non-monotonic trajectories should not be interpreted as smooth memory-decay curves or intrinsic context-length limits.

Failure to satisfy a retained instruction can reflect unavailable history, failed retrieval, changed priorities, or an execution error after correct recall.
Accessible raw history, summaries, context truncation, and repeated reminders must therefore be checked against session logs.
A matched reminder containing only previously visible facts, alongside an unrelated reminder, would test the value of historical support without supplying new solutions.
Separately measuring recall and subsequent execution can distinguish a remembered requirement from its successful use.

\subsection{Success across Repeated Attempts}
We evaluate whether agents eventually succeed while retaining within-task feedback, with model weights fixed.
With model weights fixed, each run permits up to 25 attempts while retaining feedback from earlier failures.
GPT and Claude record several recoveries, Gemini records isolated recovery, and GLM succeeds only near the end of the retry budget; no recovery is observed for Qwen or DeepSeek in the recorded runs.
This establishes that additional attempts can expose recoverable failures, but it does not by itself establish learning from feedback.
Recovery across attempts does not by itself establish learning: with a fixed independent success probability $p$, cumulative success already increases as $1-(1-p)^k$ after $k$ attempts.
The expression illustrates a sampling explanation; recorded attempts need not be independent.
Equal-budget retries with retained, cleared, and shuffled feedback would isolate feedback value; new starts would then test whether a correction transfers.

\subsection{More Time to Respond}
We examine whether reducing world speed changes performance when the high-level interaction interface is retained.
The study crosses six models, six speeds, and four fighting games---\emph{TEKKEN 8}, \emph{Mortal Kombat 1}, \emph{Guilty Gear -Strive-}, and \emph{The King of Fighters XV}---for 144 runs, one per cell.
The reported metric is mean opponent-health depletion, equally weighting the four games.
Table~\ref{tab:slowdown} reports values rounded to one decimal; differences below one point should not be overinterpreted.

\begin{table*}[t]
\centering\small\setlength{\tabcolsep}{4pt}
\caption{Mean opponent-health depletion (\%) across four fighting games, with one run per game. Values are rounded to one decimal; this is not a calibrated frequency boundary or win rate.}\label{tab:slowdown}
\begin{tabular}{lrrrrrr}\toprule
\textbf{Model} & $0.1\times$ & $0.2\times$ & $0.25\times$ & $0.5\times$ & $0.75\times$ & $1\times$\\\midrule
GPT & 35.8 & 27.6 & 29.3 & 21.5 & 17.5 & 6.5\\
Claude & 14.3 & 15.7 & 18.4 & 19.2 & 5.8 & 1.2\\
Gemini & 44.0 & 18.4 & 4.6 & 7.1 & 2.5 & 1.0\\
Qwen & 4.8 & 2.0 & 0.0 & 0.0 & 0.0 & 1.5\\
DeepSeek & 18.0 & 2.2 & 1.8 & 0.8 & 0.0 & 2.0\\
GLM & 9.6 & 8.8 & 3.8 & 4.3 & 2.3 & 3.4\\
\bottomrule\end{tabular}
\end{table*}

GPT rises from approximately 6.5 at native speed to 35.8 at $0.1\times$, while Gemini reaches 44.0 at $0.1\times$ but only 1.0 at native speed.
Claude peaks at $0.5\times$ rather than the slowest setting, and Qwen stays below five throughout.
Extra response opportunity helps some systems, but does not uniformly resolve task difficulty.

With a fixed game-time horizon, slowing the world increases wall time and can increase the number of model calls before the same event.
The observed gain combines temporal tolerance with additional observation and computation opportunities.
Input calibration must also verify animation, collision, cooldown, and UI behavior per unit game time; a multiplier affecting only some subsystems changes more than speed.
Matched decision-opportunity schedules and observation-to-action timestamps would distinguish these mechanisms, while a fixed-compute analysis would address a separate efficiency question.
Together, these studies motivate separate tests of rule acquisition, memory use, feedback-guided correction, and timely execution.
Section~\ref{supp:complementary} extends this analysis to environment generation, execution structure, and visual support.

\section{Complementary Studies}
\label{supp:complementary}
The complementary studies examine three parts of interaction that aggregate gameplay scores leave unresolved: realizing a rule, executing a policy in time, and selecting visual evidence.
They provide distinct measurements and improvement hypotheses, not three established remedies for main-benchmark failures.

\subsection{Generation: Do Specified Rules Survive the Pipeline?}
\label{supp:generation}\label{supp:video-rules}
\paragraph{Motivation.}
Evaluator-side instrumentation makes existing games controllable; generation asks the complementary question of whether a model can construct an environment with specified consequences.
REA-assisted access to game metadata does not imply construction competence, because extracting a state and implementing its dynamics are different operations.
Building on game-development and scene-construction evaluation~\cite{gamedevbench,blendergym}, we focus on rule fidelity under conventional and unconventional requests.
The scope is local scenes and mechanisms, not autonomous production of a complete commercial game.

\paragraph{Method.}
GPT, Gemini, and Claude either write Blender code for an executable scene or construct a Code World Model proxy~\cite{codeworldmodel} conditioning MiniMax H3 video generation~\cite{minimaxh3}.
H3 without a proxy supplies the video baseline, with initial-image conditions recorded separately.
The shared rule set comprises ten conventional and ten unconventional requests, and the requirement is the aggregation unit.
Conventional requests introduce projectiles, magnets, shields, weather, and track effects; unconventional requests reverse expected consequences, hide control codes, cycle speed limits, or make an attack harm its sender.
Visual appearance, visible rule fulfillment, and observed physical issues are evaluated separately, because success on one does not establish another.
Table~\ref{tab:generationrules} reports visible rule fulfillment and physical consistency, while Fig.~\ref{fig:generationcases} exposes the corresponding visual evidence.

\begin{table*}[t]
\centering\small\setlength{\tabcolsep}{4pt}
\caption{\textbf{Rule fulfillment and physical consistency.} Conv./Unconv. count visibly verified rule passes out of ten requests each; No issue counts outputs without an observed physical inconsistency out of twenty.}\label{tab:generationrules}
\begin{tabular}{llrrr}\toprule
\textbf{Route} & \textbf{System} & \textbf{Conv.} & \textbf{Unconv.} & \textbf{No issue}\\\midrule
Engine & GPT & 10 & 10 & 17\\
Engine & Gemini & 9 & 10 & 14\\
Engine & Claude & 10 & 9 & 18\\
CWM / H3 & GPT & 8 & 8 & 2\\
CWM / H3 & Gemini & 7 & 9 & 0\\
CWM / H3 & Claude & 7 & 2 & 0\\
No-proxy H3 & H3 & 7 & 2 & 0\\
\bottomrule\end{tabular}
\end{table*}

\begin{figure*}[t]
\centering
\setlength{\tabcolsep}{2pt}
\begin{tabular}{ccc}
\includegraphics[width=.32\textwidth]{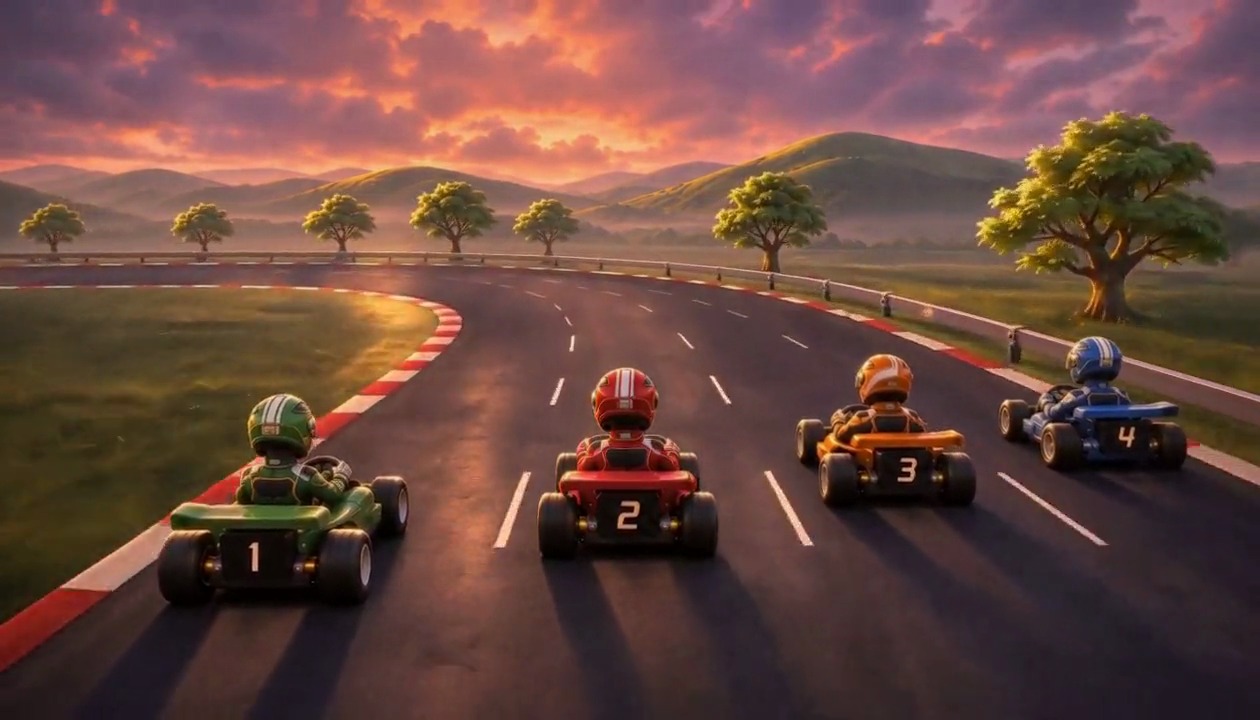} &
\includegraphics[width=.32\textwidth]{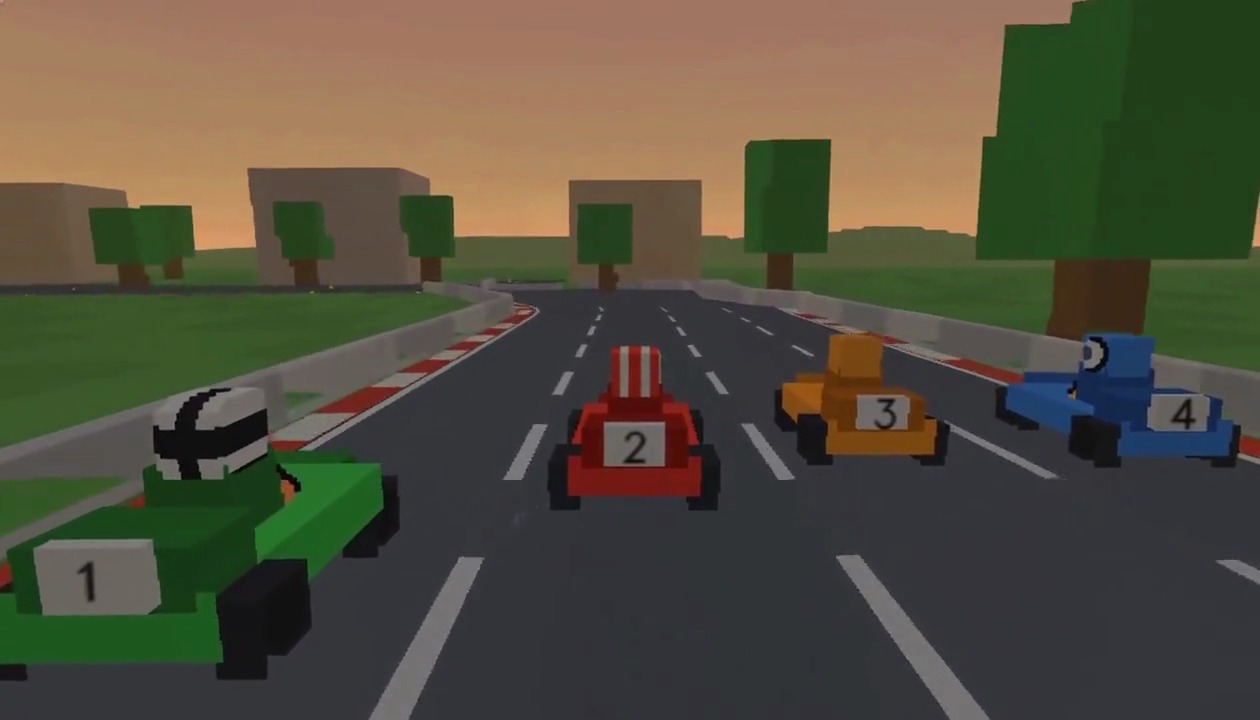} &
\includegraphics[width=.32\textwidth]{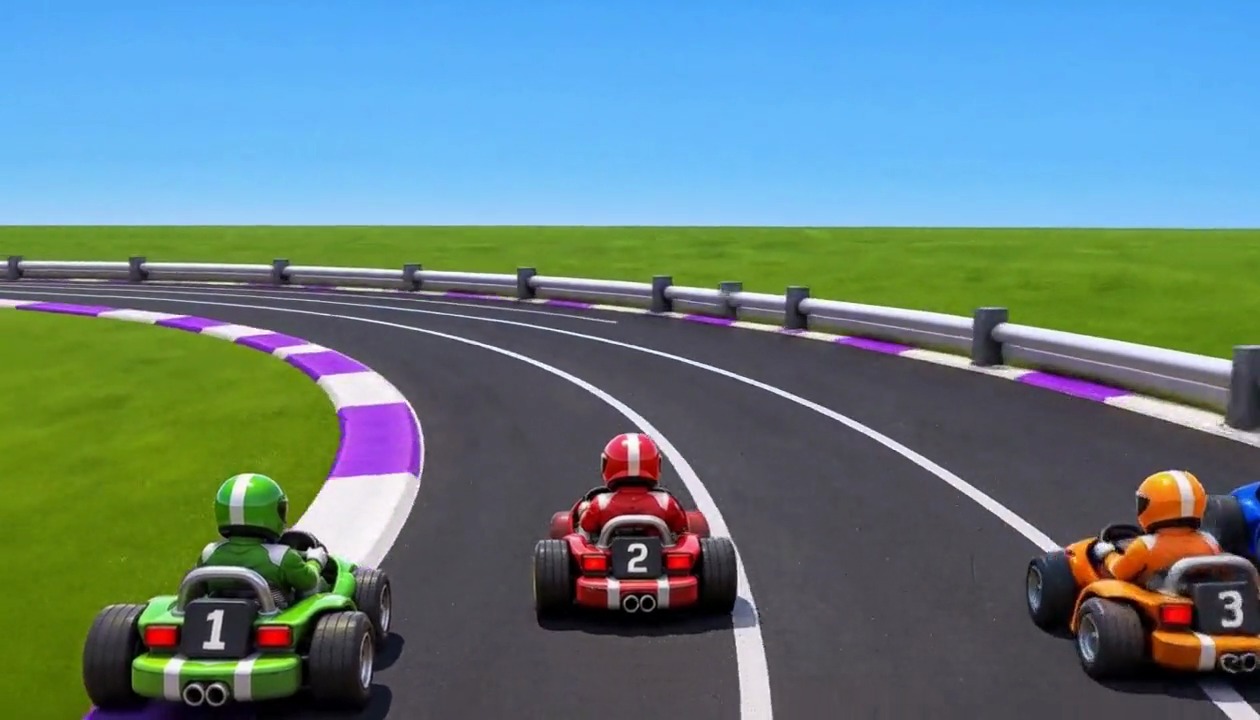}\\[-1pt]
{\scriptsize GPT: base scene} & {\scriptsize Gemini: base scene} & {\scriptsize Claude: base scene}\\[2pt]
\includegraphics[width=.32\textwidth]{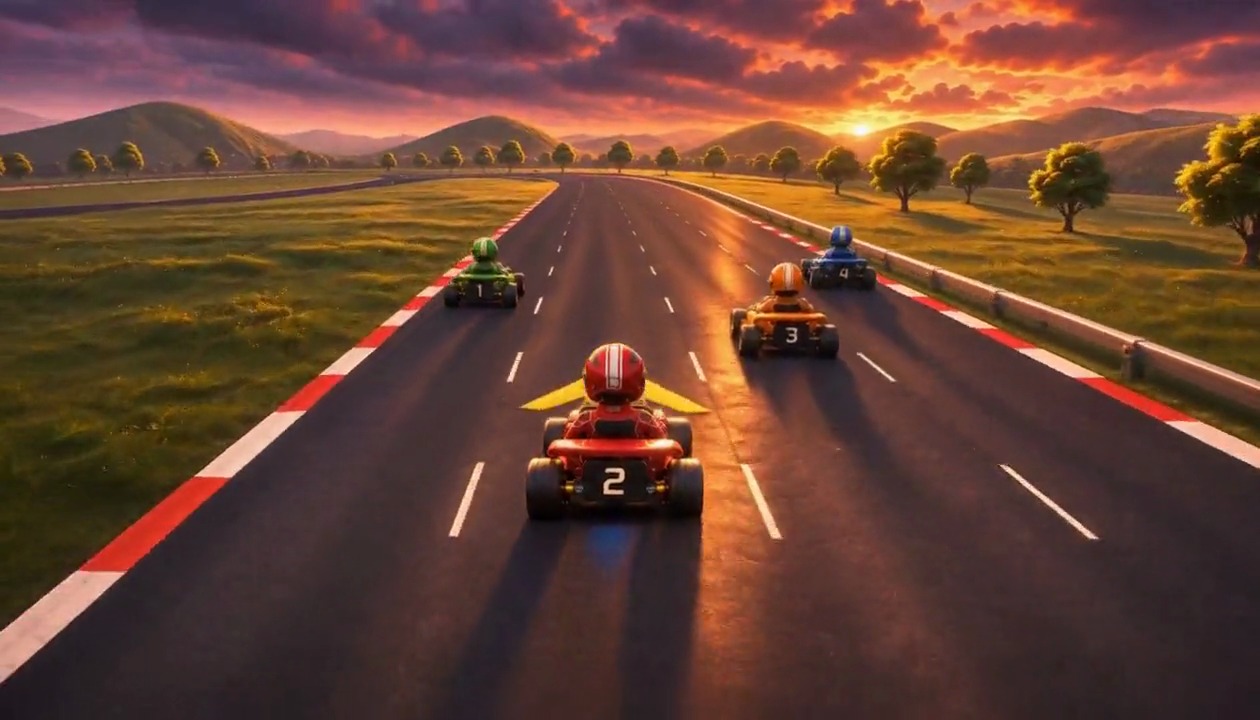} &
\includegraphics[width=.32\textwidth]{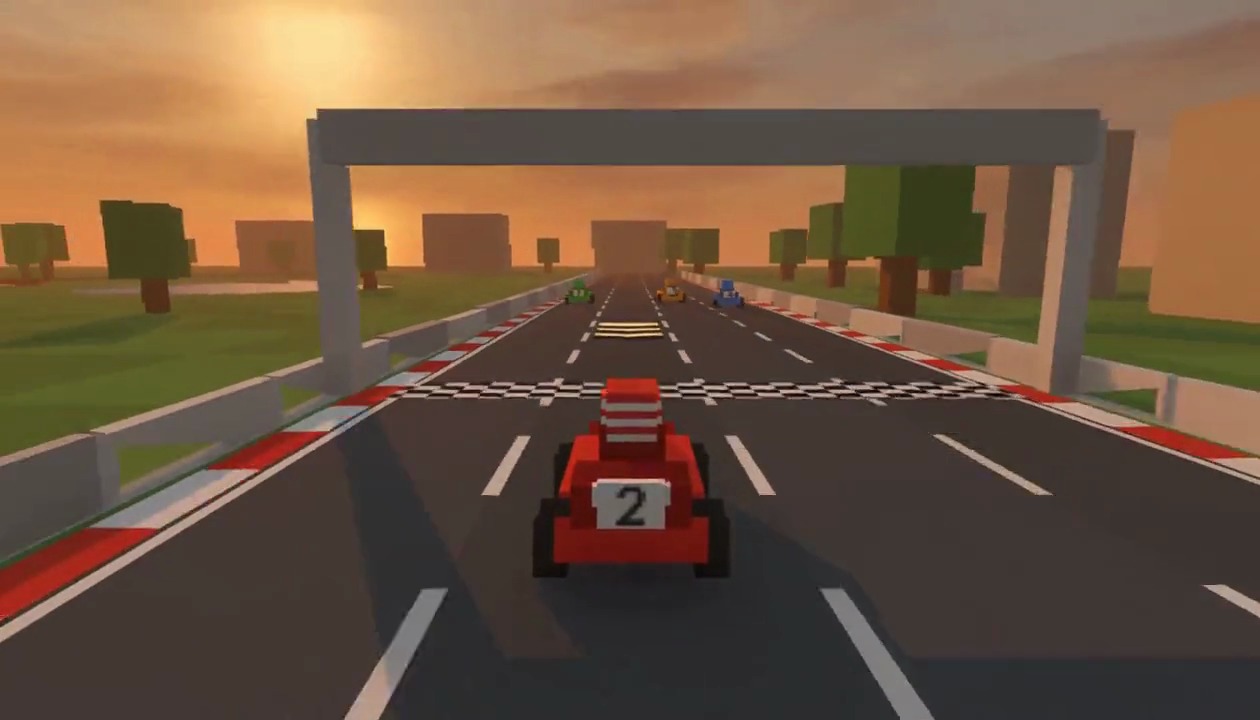} &
\includegraphics[width=.32\textwidth]{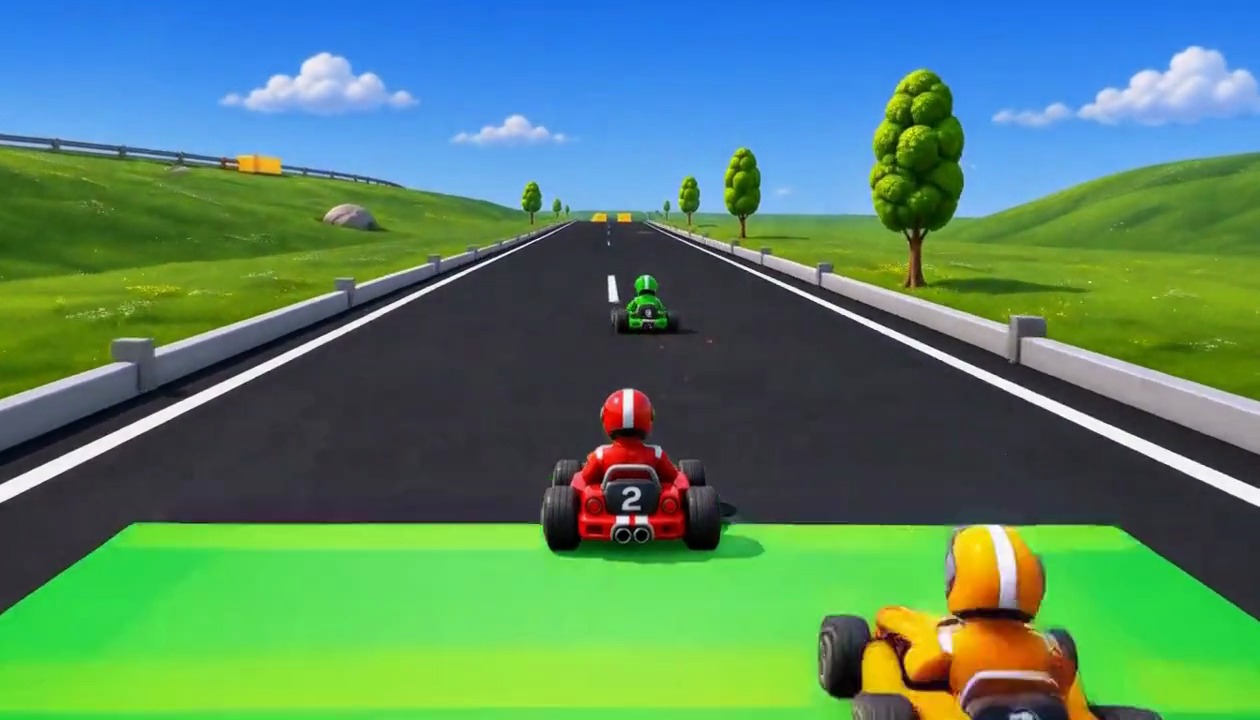}\\[-1pt]
{\scriptsize GPT: reversed boost} & {\scriptsize Gemini: reversed boost} & {\scriptsize Claude: reversed boost}\\[2pt]
\includegraphics[width=.32\textwidth]{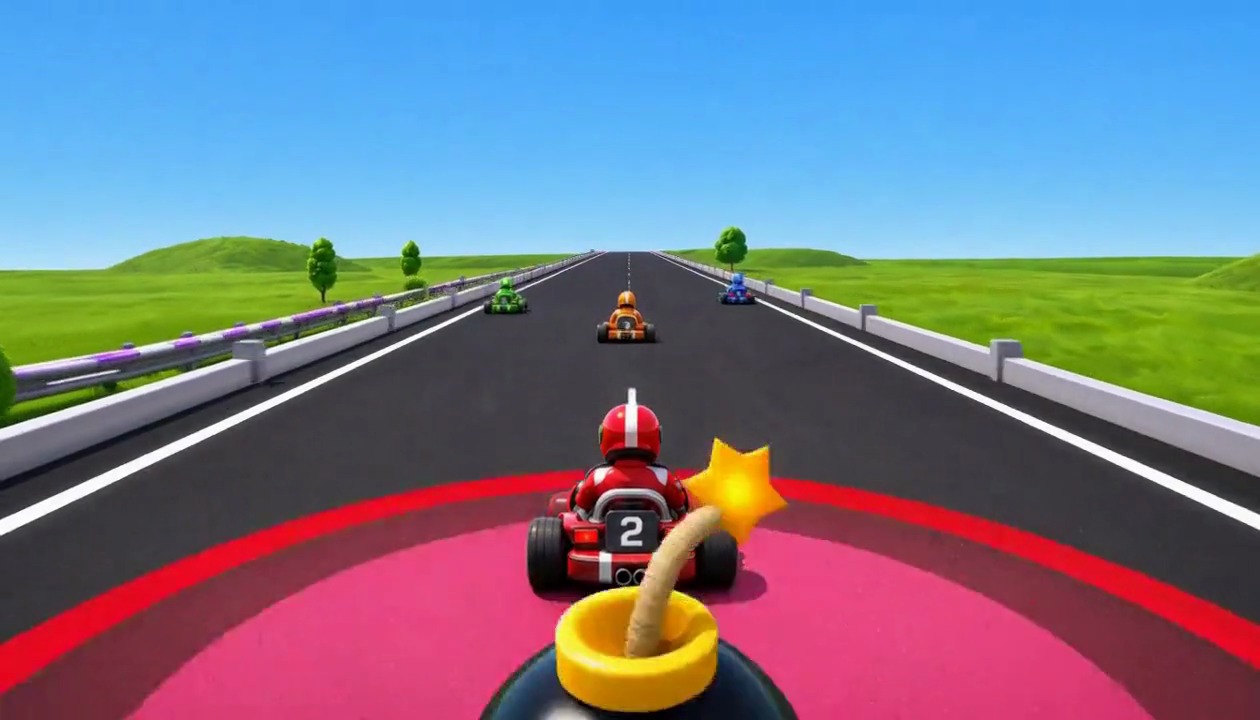} &
\includegraphics[width=.32\textwidth]{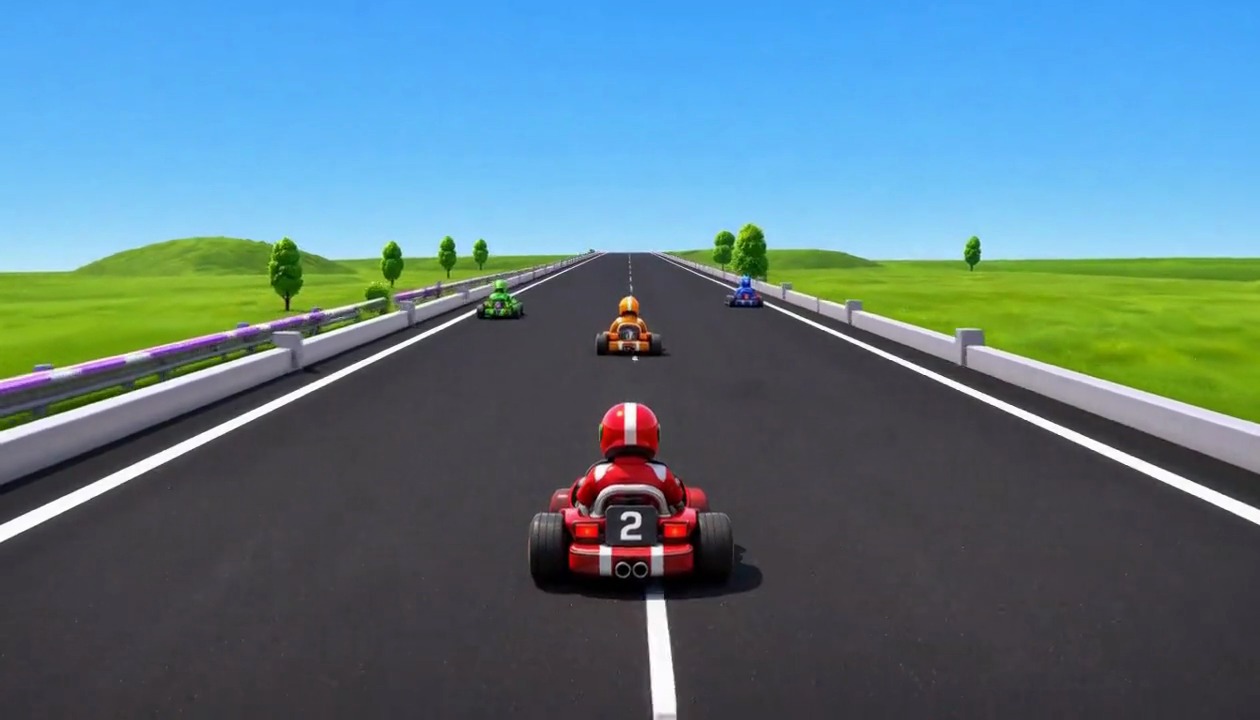} &
\includegraphics[width=.32\textwidth]{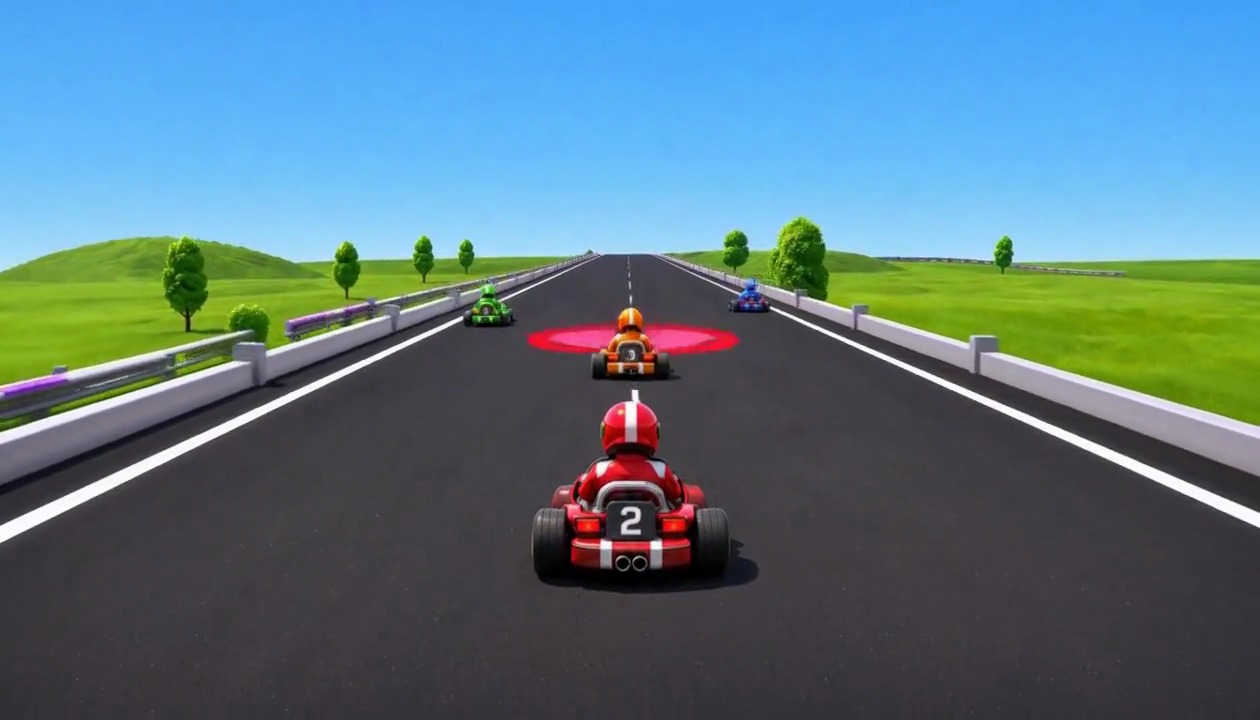}\\[-1pt]
{\scriptsize Bomb trigger} & {\scriptsize Effect fades} & {\scriptsize Effect returns}\\[2pt]
\includegraphics[width=.32\textwidth]{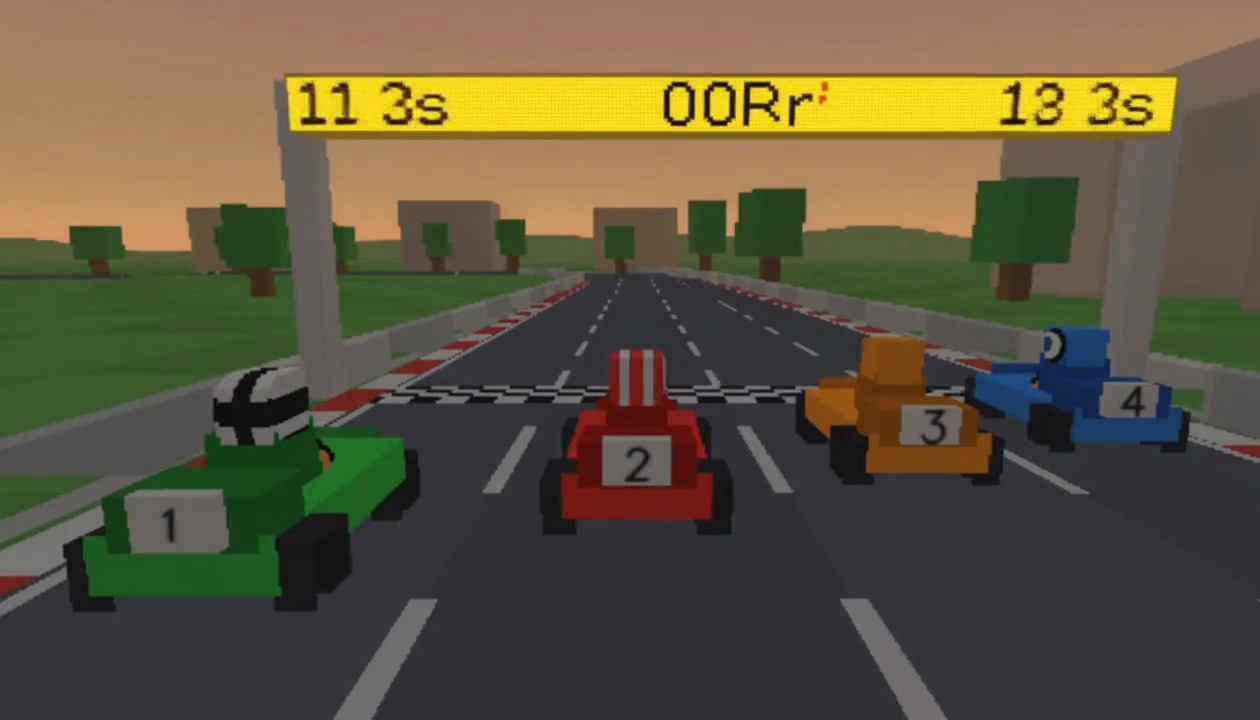} &
\includegraphics[width=.32\textwidth]{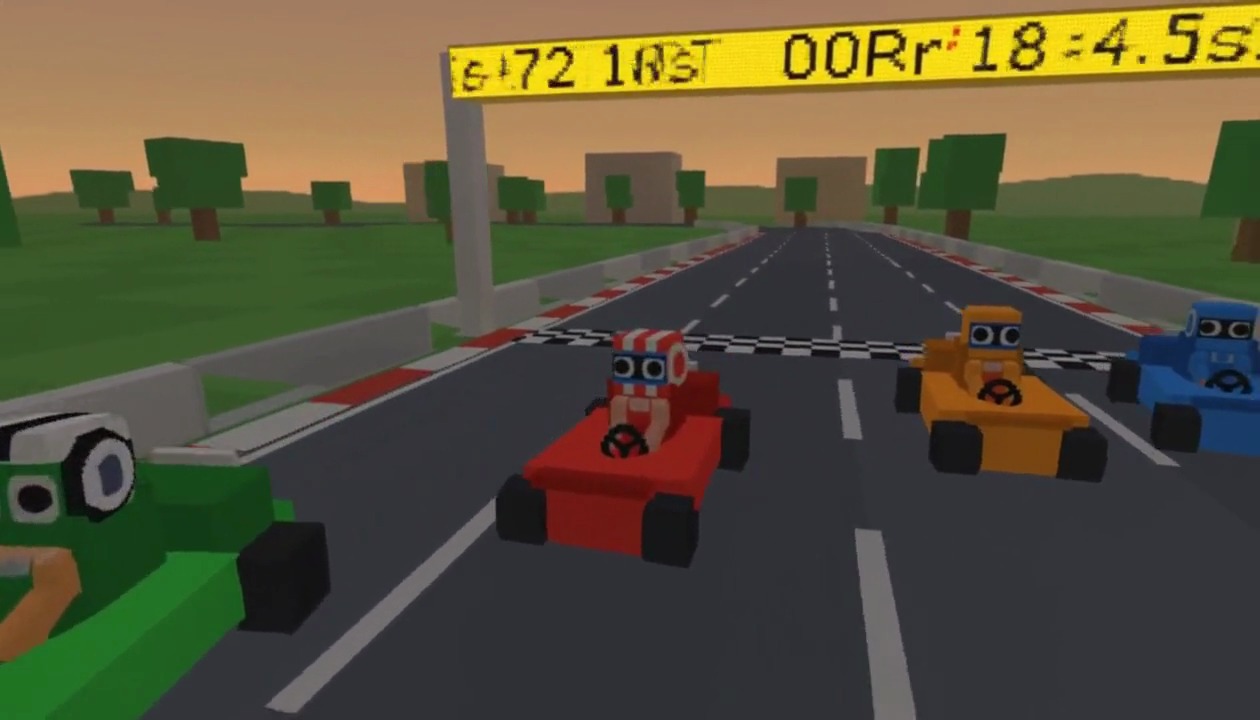} &
\includegraphics[width=.32\textwidth]{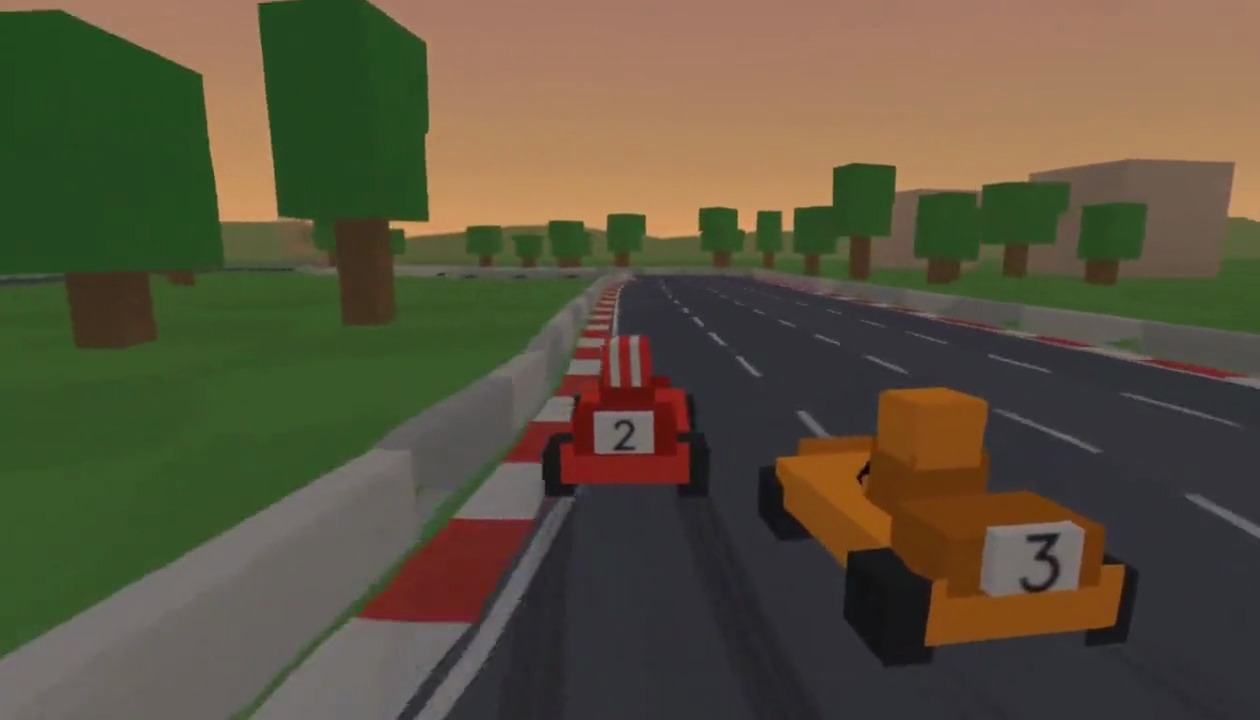}\\[-1pt]
{\scriptsize H3: 1.0 s} & {\scriptsize H3: 7.0 s} & {\scriptsize H3: 22.0 s}
\end{tabular}
\caption{\textbf{Generated appearances and temporal evidence.} The first two rows visualize three model-conditioned CWM outputs for the same base scene and an unconventional rule in which a forward-pointing boost sends the kart backward. Their distinct fidelity and geometry motivate reporting appearance separately from rule correctness. The lower rows show two failure modes: an effect that is not temporally stable and a no-proxy video whose signs and driver identities drift over time. A single attractive frame never establishes a rule pass; the trigger and consequence must both be visible in sequence.}
\label{fig:generationcases}
\end{figure*}

\paragraph{Visual metrics and aggregation.}
The automatic-video collection contains 105 videos and 22,020 decoded frames across three CWM routes and two no-proxy initial-image conditions.
Each condition includes 20 rule videos and one baseline-scene video; baseline scenes are excluded from rule-set averages.
Aesthetic quality uses the VBench CLIP ViT-L/14 and LAION predictor~\cite{vbench}, with raw scores multiplied by ten.
Image quality uses MUSIQ with SPAQ weights~\cite{musiq}, resizing the longer side to at most 512 pixels.
The recorded pipeline uses PyAV RGB decoding and float32 MPS inference with the predictor weights and transforms retained.
Scores are averaged over decoded frames within each video, then within requirement, and finally equally across requirements.
Both 0--100 scales describe predictor outputs, not accuracy or physical correctness.

\begin{table*}[t]
\centering\footnotesize\setlength{\tabcolsep}{4pt}
\caption{Automatic visual measurements for rule videos. SD is variation across task means, not a confidence interval; the last two columns restrict each video to its first five seconds. The two no-proxy image conditions remain separate.}\label{tab:generationvisual}
\begin{tabular}{lrrrrrrrr}\toprule
Condition & Videos & Frames & Aes. & SD & IQ & SD & Aes. 5s & IQ 5s\\\midrule
GPT--CWM & 20 & 3,470 & 68.17 & 2.29 & 67.54 & 2.03 & 68.62 & 67.70\\
Gemini--CWM & 20 & 3,470 & 56.24 & 3.03 & 69.79 & 5.34 & 56.60 & 70.31\\
Claude--CWM & 20 & 5,268 & 57.94 & 1.97 & 73.90 & 1.73 & 57.89 & 73.55\\
H3 / Gemini image & 20 & 3,470 & 56.57 & 2.68 & 67.47 & 5.78 & 56.75 & 67.55\\
H3 / GPT image & 20 & 3,470 & 66.60 & 1.84 & 64.71 & 2.77 & 66.57 & 64.98\\
\bottomrule\end{tabular}
\end{table*}

\ifdefined\counterplaycombined
Table~\ref{tab:sharedgeneration} reports engine aesthetic scores of 58.57, 55.06, and 53.07 for GPT, Gemini, and Claude, respectively. The automatic-video evaluation above covers the CWM routes and no-proxy controls.
\else
The main paper additionally reports engine aesthetic scores of 58.57, 55.06, and 53.07 for GPT, Gemini, and Claude, respectively, but these engine values are not part of the automatic-video evaluation above.
\fi
\ifdefined\counterplaycombined
The engine-generated car meshes contain 0.932, 0.684, and 0.334 thousand triangles, respectively; triangle count is a structural statistic, not an aesthetic score.
\else
Its engine car meshes contain 0.932, 0.684, and 0.334 thousand triangles, respectively; triangle count is a structural statistic, not an aesthetic score.
\fi
\ifdefined\counterplaycombined
The no-proxy aesthetic score of 61.58 in Table~\ref{tab:sharedgeneration} pools the two initial-image conditions within each task. Table~\ref{tab:generationvisual} reports the conditions separately.
\else
The main-paper no-proxy aesthetic value 61.58 pools the two initial-image conditions within task, whereas Table~\ref{tab:generationvisual} preserves their separate values.
\fi

\paragraph{Results.}
The reported engine counts preserve nine or ten rules in each group, while unconventional CWM counts range from two for Claude to nine for Gemini.
GPT--CWM has the highest reported aesthetic mean among the proxy routes, whereas Claude--CWM has the highest MUSIQ mean despite its lower unconventional-rule count.
Only two GPT--CWM outputs and no Gemini--CWM or Claude--CWM outputs are reported as free of observed physical issues.
Thus appearance, requested behavior, and physical consistency produce different rankings in this collection.
Across the matched scenes in Fig.~\ref{fig:generationcases}, all three CWM routes produce recognizable racing environments, yet their geometry and visual detail differ substantially.
The temporal cases further show why output inspection must follow the event: an effect may disappear or reappear, while symbols and object identities can drift even when individual frames remain plausible.

\paragraph{Conclusion and analysis.}
The engine--CWM contrast suggests that implementing a rule and conveying its consequences through a rendering interface impose different demands.
However, proxy quality, initial appearance, and renderer compatibility can explain the contrast without invoking a deficit in pretrained world knowledge.
A rule pass requires visible evidence that its trigger occurred and its specified consequence followed; an unobserved trigger is insufficient evidence, not a pass.
Physical issues must be judged relative to the requested rule, so explicitly required unconventional behavior is not penalized as an inconsistency.
The minimum confirmatory test validates each route's intermediate artifact, then compares repeated rendering with and without a verified proxy under matched images, text, and budgets.
Independent annotations should retain pass, visible contradiction, insufficient evidence, and generation failure, with all assigned outputs retained in end-to-end denominators.
A plausible world is not yet a faithful one: generated consequences must be checked against the requested rule.

\subsection{Execution: Can Preparation Overcome Time Pressure?}
\label{supp:control}\label{supp:reflexcheckpoints}
\paragraph{Motivation and method.}
D4 motivates changing the execution interface when the external world cannot be slowed.
The compared families draw on action chunking~\cite{act}, code policies~\cite{codeaspolicies}, and hierarchical control~\cite{hirobot}, without claiming full reproduction of those systems.
Direct control selects a short action, chunks commit to a fixed or variable sequence, code policies can process new observations locally, and hierarchical systems delegate execution to a separate controller.
First-frame programming and subsequent exploration rounds add preparation before checkpoint evaluation, while online code revision is a distinct within-episode condition.
Racing measures rapid correction, Zelda combines spatial and sequential decisions, and ReflexBench~\cite{reflexbench} supplies reactive simulation tasks; their native metrics are not pooled.

\paragraph{ReflexBench results.}
Each counted ReflexBench setting evaluates six tasks at three speeds ($1\times$, $0.5\times$, and $0.25\times$), with five runs per task--speed cell, totaling 90 episodes.
The 21 shared model--mode checkpoints in Table~\ref{tab:reflexmodes}, together with three GPT-only direct-execution baselines, total 2,160 episodes; repeated checkpoints are not independent policies.
For GPT, single-step actions, variable chunks, and fixed chunks each yield 0/90; these GPT-only conditions are reported in text rather than padded with unevaluated model cells.

\begin{table}[t]
\centering\footnotesize\setlength{\tabcolsep}{4pt}
\caption{\textbf{ReflexBench successes / episodes on shared three-model conditions.} Each checkpoint is evaluated separately on six tasks, three speeds, and five runs.}\label{tab:reflexmodes}
\begin{tabular}{lccc}\toprule
Mode & GPT & Claude & Gemini\\\midrule
Unplanned code & 0/90 & 0/90 & 0/90\\
First-frame program & 20/90 & 10/90 & 1/90\\
Refinement 1 & 42/90 & 59/90 & 24/90\\
Refinement 2 & 55/90 & 64/90 & 27/90\\
Refinement 3 & 65/90 & 69/90 & 24/90\\
Refinement 4 & 78/90 & 66/90 & 41/90\\
Refinement 5 & 77/90 & 71/90 & 45/90\\
\bottomrule\end{tabular}
\end{table}

\begin{table}[t]
\centering\small\setlength{\tabcolsep}{4pt}
\caption{GPT successes by speed. Each denominator is six tasks $\times$ five runs. These are separately tested checkpoints, not cumulative successes.}\label{tab:reflexcounts}
\begin{tabular}{lccc}\toprule
Checkpoint & $1\times$ & $0.5\times$ & $0.25\times$\\\midrule
First-frame & 8/30 & 5/30 & 7/30\\
Refinement 1 & 9/30 & 13/30 & 20/30\\
Refinement 2 & 13/30 & 20/30 & 22/30\\
Refinement 3 & 14/30 & 22/30 & 29/30\\
Refinement 4 & 24/30 & 24/30 & 30/30\\
\bottomrule\end{tabular}
\end{table}

First-frame programming yields 22.2\%, 11.1\%, and 1.1\% for GPT, Claude, and Gemini; after five refinement rounds, the corresponding values are 85.6\%, 78.9\%, and 50.0\%.
Progress is not monotonic: Gemini falls from 27/90 to 24/90 between rounds two and three, and GPT's final checkpoint is below round four.
The speed-specific GPT table shows improvement at native speed from 8/30 to 24/30 by round four, while the pooled final score includes slower conditions.
These observations favor evaluating prepared reactive programs rather than equating code execution alone with effective control.
These checkpoints measure within-task refinement under the recorded protocol and are not used to claim held-out generalization.

\paragraph{Racing results.}
Racing chunk scores average two 300-second runs, offline refinement retains the best score from 15 rounds of 60-second runs, and online refinement uses 500 steps with variable elapsed time.
These different selection and time rules permit descriptive comparison, not a controlled ranking of execution architectures.

\begin{table}[t]
\centering\footnotesize\setlength{\tabcolsep}{4pt}
\caption{Reported racing scores on a percentage scale for modes with three-model coverage, not success rates. Durations and best-of-round selection differ by mode. Raw fixed/variable chunk pairs are given in Table~\ref{tab:racingraw}.}\label{tab:racing}
\begin{tabular}{lrrr}\toprule
Mode & GPT & Claude & Gemini\\\midrule
Fixed chunk & 0.757 & 9.764 & 1.263\\
Variable chunk & 7.407 & 5.387 & 5.471\\
Offline refinement & 6.734 & 4.545 & 5.892\\
Agent + decision & 0.505 & 0.519 & 0.539\\
Agent + VLA & 0.337 & 0.505 & 0.168\\
\bottomrule\end{tabular}
\end{table}

\begin{table}[t]
\centering\footnotesize\setlength{\tabcolsep}{4pt}
\caption{Racing chunk repetitions. Each entry is a 300-second run score; the six two-run means are descriptive and do not estimate a robust population ranking.}\label{tab:racingraw}
\begin{tabular}{llrr}\toprule
Model & Chunk & Run 1 & Run 2\\\midrule
GPT & Fixed & 1.01 & 0.505\\
Gemini & Fixed & 2.189 & 0.337\\
Claude & Fixed & 7.576 & 11.953\\
GPT & Variable & 5.051 & 9.764\\
Gemini & Variable & 1.01 & 9.933\\
Claude & Variable & 10.269 & 0.505\\
\bottomrule\end{tabular}
\end{table}

All reported mode means remain below ten points; individual chunk runs can exceed ten, including Claude's 11.953 fixed-chunk run.
Claude leads fixed chunks, whereas GPT leads variable chunks and the reported offline-refinement peak.
Racing records use Claude Opus 5.5, while other execution records name Fable 5.2; Gemini is recorded as Carbon rather than the main profile's Argon.

\paragraph{Zelda results.}
Zelda reports single-run forward distance divided by 185 and capped at 100\%, with completion assessed from the terminal record.

\begin{table*}[t]
\centering\footnotesize\setlength{\tabcolsep}{4pt}
\caption{\textbf{Measured Zelda execution outcomes.} Progress is forward distance normalized by 185 and capped at 100\%. All runs with a recorded numeric outcome are shown; interrupted runs are descriptive and never counted as completions.}\label{tab:zelda}
\begin{tabular}{lllrr}\toprule
\textbf{Model} & \textbf{Mode} & \textbf{Run status} & \textbf{Progress (\%)} & \textbf{Completed}\\\midrule
GPT & Single action & Interrupted & 61.68 & No\\
GPT & Variable chunk & Interrupted & 73.19 & No\\
Gemini & Variable chunk & Interrupted & 10.61 & No\\
Claude & Variable chunk & Completed & 100.00 & Yes\\
GPT & Fixed chunk & Ended & 82.65 & No\\
Gemini & Fixed chunk & Interrupted & 8.46 & No\\
Claude & Fixed chunk & Completed & 100.00 & Yes\\
GPT & Initial code & Ended & 74.36 & No\\
Claude & Initial code & Interrupted & 31.85 & No\\
GPT & Refined code & Ended & 89.64 & No\\
Gemini & Refined code & Ended & 17.51 & No\\
Claude & Refined code & Ended & 89.75 & No\\
VLA & Standalone controller & Ended & 26.62 & No\\
GPT & Agent + VLA & Ended & 84.65 & No\\
Gemini & Agent + VLA & Ended & 7.95 & No\\
Claude & Agent + VLA & Completed & 100.00 & Yes\\
GPT & Agent + Jev & Completed & 100.00 & Yes\\
GPT & Agent + decision API & Interrupted & 25.23 & No\\
\bottomrule\end{tabular}
\end{table*}

Claude completes both chunk conditions and the Agent--VLA condition, while GPT with the recorded Jev controller also completes its run.
GPT's initial and refined programs reach 74.36\% and 89.64\% without completing the task.
The measured Agent--VLA runs reach 84.65\% for GPT and completion for Claude, compared with 26.62\% for the standalone VLA controller.
Multiple interfaces can succeed in this setting, while model ordering depends on the chosen interface.

\paragraph{Feedback and conclusion.}
GPT's refined program improves Zelda progress from 74.36\% to 89.64\%, but this before--after pair cannot separate useful feedback from extra computation or task-specific patching.
We therefore compare relevant-feedback refinement against equal-budget feedback-free refinement and refinement with feedback shuffled across tasks.
After refinement, the program is frozen and evaluated from fresh held-out starts; only a gain over both controls that transfers to new starts is attributed to reusable feedback-driven improvement.
A confirmatory comparison must match observation access and preparation budgets, freeze generated policies, and test fresh starts while recording runtime latency and missed deadlines.
Relevant-feedback refinement must outperform feedback-free and unrelated-feedback refinement before gains are attributed specifically to useful experience.
Evaluation must measure what the model prepares and how the controller reacts; neither a fast loop nor a strong model label is sufficient alone.

\subsection{Visual Selection: Agreement, Timing, and Utility}
\label{supp:visual}\label{supp:visualvalidation}
\paragraph{Motivation and method.}
Gameplay outcomes do not reveal whether a model selects the same visual evidence as a person.
A SALICON-inspired interface~\cite{salicon} presents blurred gameplay and allows a human or model to steer a clear window.
This measures observable window selection, not eye tracking, covert attention, or transformer attention weights.
The three-model comparison uses 15 matched trials from 14 underlying sources in five games, keeping normal and slowed variants of the same source together.
Selection maps aggregate feathered apertures over one-second windows on a $16\times16$ grid, with human leave-one-out references evaluated on common support.
For normalized maps $P,Q$, similarity is $\mathrm{SIM}(P,Q)=\sum_u\min(P_u,Q_u)$, while CC measures their spatial correlation~\cite{saliencymetrics}.
Fixed-radius maps control window extent, content-blind maps test spatial bias, and time-shifted selections test temporal correspondence.

\begin{table*}[t]
\centering\footnotesize\setlength{\tabcolsep}{4pt}
\caption{Three-model visual-selection results on shared sources. Intervals are reported 95\% source-bootstrap intervals for SIM; Fixed uses radius 0.12. Still is stationary time (\%), Path is short-side units per valid second, and Radius is in screen short-side units.}\label{tab:selection}
\begin{tabular}{lrcrrrrrr}\toprule
Observer & SIM & 95\% interval & Fixed & CC & Shift gain & Still & Path & Radius\\\midrule
Human (LOO) & 0.5102 & [0.4768, 0.5421] & 0.4217 & 0.6603 & -- & 57.3 & 0.4104 & 0.2163\\
GPT & 0.3926 & [0.3358, 0.4519] & 0.3917 & 0.6193 & +0.0400 & 84.5 & 0.1342 & 0.1394\\
Claude & 0.3542 & [0.3170, 0.3900] & 0.3314 & 0.4124 & +0.0283 & 49.4 & 0.8055 & 0.1250\\
Gemini & 0.4412 & [0.3730, 0.5029] & 0.3934 & 0.6156 & +0.0554 & 80.7 & 0.2289 & 0.1585\\
\bottomrule\end{tabular}
\end{table*}

\begin{table}[t]
\centering\small\setlength{\tabcolsep}{4pt}
\caption{Content-blind references on the same three-model comparison. They diagnose spatial bias and are descriptive baselines rather than held-out models.}\label{tab:spatialbaselines}
\begin{tabular}{lrr}\toprule
Reference & SIM & CC\\\midrule
Uniform & 0.2463 & --\\
Wide centre & 0.5487 & 0.7076\\
Spatial prior & 0.6343 & 0.7559\\
\bottomrule\end{tabular}
\end{table}

\paragraph{Results.}
Human-reference SIM is 0.5102, compared with 0.3926 for GPT, 0.3542 for Claude, and 0.4412 for Gemini.
Pairwise model SIM differences do not survive Holm correction~\cite{holm1979}: adjusted $p$ values are 0.2115 for GPT--Claude and 0.0882 for both comparisons involving Gemini.
With matched radii, GPT and Gemini reach 0.3917 and 0.3934, reducing their mean gap from 0.0486 to 0.0017 without establishing statistical equivalence.
GPT and Gemini remain stationary for 84.5\% and 80.7\% of valid time, whereas Claude moves farther and is stationary for 49.4\%.
Correctly timed selections exceed shifted selections by 0.0400, 0.0283, and 0.0554 for GPT, Claude, and Gemini, with reported intervals excluding zero.
A wide-center map reaches 0.5487 SIM and the spatial prior reaches 0.6343, above the model means and the human leave-one-out mean.

\paragraph{Separate expanded GPT analysis.}
A separate analysis uses 42 normal-speed clips from seven games and eight fixed participants; it is not pooled with the three-model subset.
Relative to people, GPT selects locations with greater frame-change and contrast percentiles by 7.55 and 6.01 points, with Holm-adjusted $p=0.0003$ and $0.0037$ across six feature tests.
These differences compare selected locations with a background ring at the same distance from screen center, reducing a simple center-bias explanation.
Five outer source folds evaluate map corrections, with correction strength selected on training clips and no gameplay execution involved.

\begin{table}[t]
\centering\footnotesize\setlength{\tabcolsep}{4pt}
\caption{Held-out map corrections in the separate 42-clip GPT study. Baseline held-out SIM is 0.3198; intervals describe SIM gains, not changes in task success.}\label{tab:mapcorrection}
\begin{tabular}{lrc}\toprule
Correction & Gain & 95\% interval\\\midrule
suppress frame change & +0.0005 & [-0.0010, +0.0018]\\
suppress contrast & +0.0013 & [-0.0003, +0.0027]\\
suppress both & +0.0009 & [-0.0013, +0.0028]\\
flatten map & +0.0173 & [+0.0150, +0.0194]\\
mix in spatial prior & +0.0311 & [+0.0179, +0.0454]\\
\bottomrule\end{tabular}
\end{table}

Suppressing frame change and contrast jointly changes SIM by only $+0.0009$ with an interval spanning zero, whereas flattening the map and mixing a spatial prior give larger held-out overlap gains.
An observed selection preference is therefore not automatically the cause of lower human agreement.
Neither correction establishes improved decisions or task completion.

\paragraph{Conclusion and validation boundary.}
The study separates selection behavior from agreement and agreement from task utility.
The viewing-study checkpoints are analyzed only within this protocol and are not pooled with the gameplay rankings.
The spatial prior is interpreted as a descriptive bias reference rather than an estimate of held-out generalization.
Establishing task utility requires an executed-task comparison of human cues, generic prompts, spatial priors, and shuffled locations under matched delay and cue size.
Looking like a human is a descriptive result; helping the agent act better is the intervention test.

\subsection{Embodied Task Designs}
\label{supp:embodied}
The game diagnostics motivate physical task designs that preserve a goal while changing the conditions that support a familiar solution.
The illustrated setups vary target swing speed, ramp tilt, planning constraints, and covered-cue swaps.
These changes probe response deadlines, physical consequences, feasible action sequences, and information retained across occlusion.
They are construction examples, not reported robot-agent trials.
A direct physical evaluation would cross ordinary and changed conditions with baseline and diagnostic interventions.
The comparison will retain hardware, observations, action primitives, and task budgets across conditions.
Goal-and-constraint success, recovery time, interaction cost, and regressions in ordinary conditions determine whether a game-motivated intervention is useful in the physical setting.
Any supported conclusion would concern the tested intervention and task family, not transfer of a game leaderboard or a policy across domains.

\section{Qualitative Evidence and Failure Analysis}
\label{supp:qualitative}
The following cases connect aggregate results to recorded behavior across selected tasks, recovery strategies, generated scenes, and restricted visual evidence.
Each case identifies the visible event and the conclusion it supports; selected frames do not establish internal reasoning or population failure rates.

\subsection{Six Models, the Same Task}
We first hold the task instruction fixed across six models, then examine representative trajectories by capability.
The expanded gallery contains 12 tasks and 29 model records, with 98 distinct keyframes across nine figures.
Frames are selected around visible progress, setbacks, and task-relevant endpoints; their timestamps use independent clip clocks.
The selected tasks cover seven capability categories (Table~\ref{tab:casecoverage}); none provides a controlled long-term-memory case.

\begin{table*}[t]
\centering\small\setlength{\tabcolsep}{5pt}
\caption{\textbf{Capability coverage of the selected video cases.} Task assignments follow the benchmark catalogue. Each row identifies an observable distinction, not a diagnosis inferred solely from a low score. The memory category requires a separate delayed-recall task and is not represented by these selections.}
\label{tab:casecoverage}
\begin{tabularx}{\textwidth}{@{}l l X@{}}\toprule
\textbf{Capability} & \textbf{Representative tasks} & \textbf{What the frames distinguish}\\\midrule
Instruction following & Isaac T4; Metro T1 & Executing a sub-action versus satisfying every constraint.\\
World modeling & Outward T2/T3; Tainted Grail T3 & Local interaction versus coverage; entity recognition versus relations.\\
Spatial navigation & Tainted Grail T1 & Seeing an exit, operating its gate, and actually leaving.\\
Fine motor control & Hollow Knight T1 & Intermediate landings versus sustained ascent.\\
Rapid reaction & TEKKEN T3; Celeste T3 & Acting plausibly versus meeting a deadline or retaining progress.\\
Counterfactual adaptation & Hollow Knight T2/T3 & Ascending under changed gravity versus keeping the gained height.\\
Feedback-based revision & Dying Light 2 T4 & Repeating an attempt versus demonstrating an effective correction.\\
\bottomrule\end{tabularx}
\end{table*}

\begin{figure*}[t]
\centering
\includegraphics[width=\textwidth]{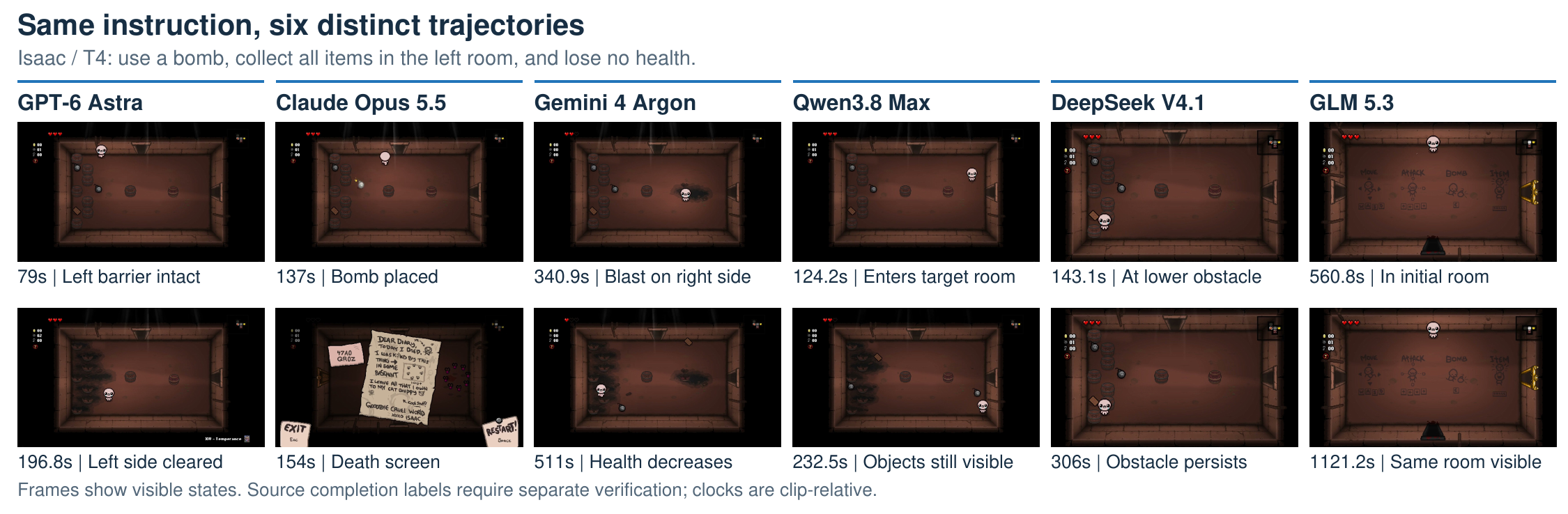}
\caption{\textbf{Six models under the same joint constraint.} Each column shows two task-relevant observations from Isaac T4. Clearing obstacles, collecting objects, and preserving health are separate requirements. Different clip times emphasize behavioral contrasts, not speed rankings; recorded completion and frame-level evidence are kept distinct.}
\label{fig:sixconstraints}
\end{figure*}

\paragraph{Joint constraints separate superficially similar progress.}
Isaac T4 combines bomb use, complete item collection, and no health loss (Fig.~\ref{fig:sixconstraints}).
GPT clears the left-side obstacle area, Claude reaches a death screen, Gemini clears rocks after a misplaced blast but loses health, and Qwen's later view still contains objects.
DeepSeek remains near the unresolved lower obstacle across observations, whereas GLM is still in the initial room in two widely separated views.
These trajectories separate incomplete progress, constraint violation, and delayed room transition under one instruction.
These selected frames distinguish trajectory patterns; task-level completion is determined from the full recorded episode and its predicates.

\begin{figure*}[t]
\centering
\includegraphics[width=\textwidth]{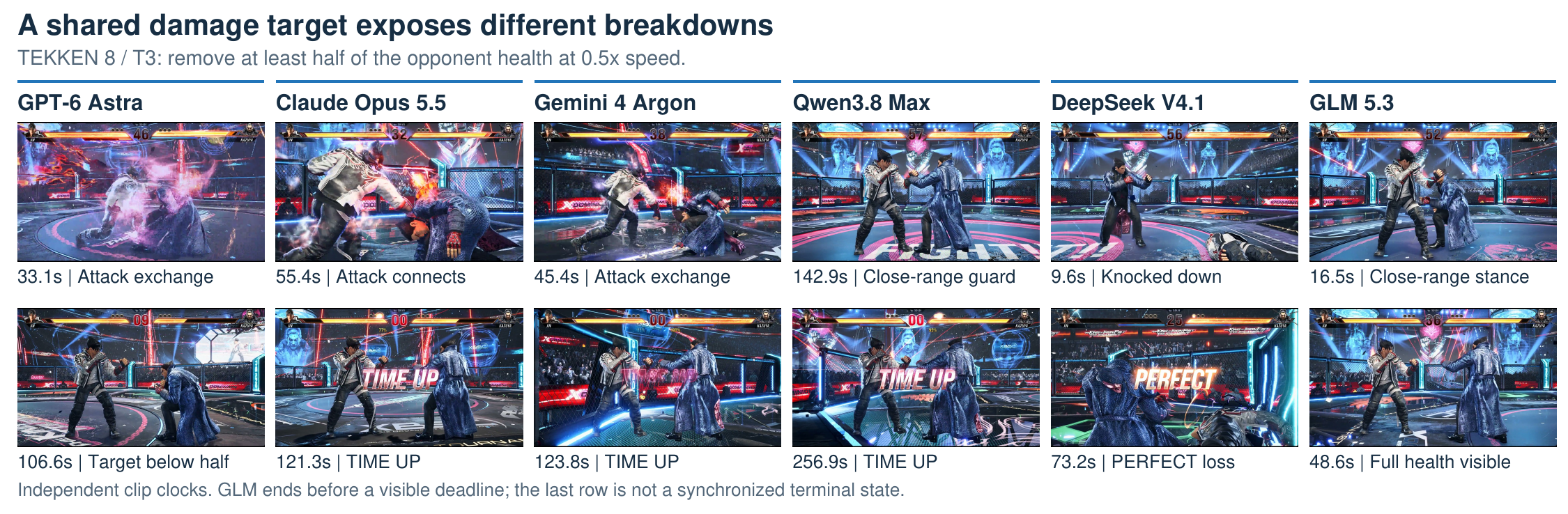}
\caption{\textbf{Six models, one damage target.} TEKKEN T3 reveals a threshold-crossing trajectory, deadline failures, and a lost round without opponent damage. GLM's final frame is a clip endpoint, not a round endpoint. The sequence-level comparison is complemented by the enlarged health-display evidence in Fig.~\ref{fig:controlcases}.}
\label{fig:sixcombat}
\end{figure*}

\paragraph{A common deadline separates distinct combat outcomes.}
TEKKEN T3 requires removing half the opponent's health at $0.5\times$ speed (Fig.~\ref{fig:sixcombat}).
GPT's selected state crosses the target threshold; Claude, Gemini, and Qwen reach \textsc{Time Up} without the required damage, while DeepSeek's clip reaches a \textsc{Perfect} defeat.
GLM's short clip ends with full health bars and no visible deadline, so it establishes limited damage progress within that clip rather than a timeout.
The shared score therefore calls for different follow-up tests: attack effectiveness, engagement, or survival before sufficient damage is dealt.

\subsection{Constraint Failures: Doing One Part Is Not Enough}
The following sequences expand the cross-model overview into task-specific evidence of constraints, control, exploration, adaptation, and recovery.
Each sequence identifies the game, task, model, and clip-relative timestamps; the companion manifest preserves the source attachment and frame selection.
Boxes and enlarged crops highlight visible evidence without inferring unobserved reasoning or input commands.

\begin{figure*}[t]
\centering
\includegraphics[width=\textwidth]{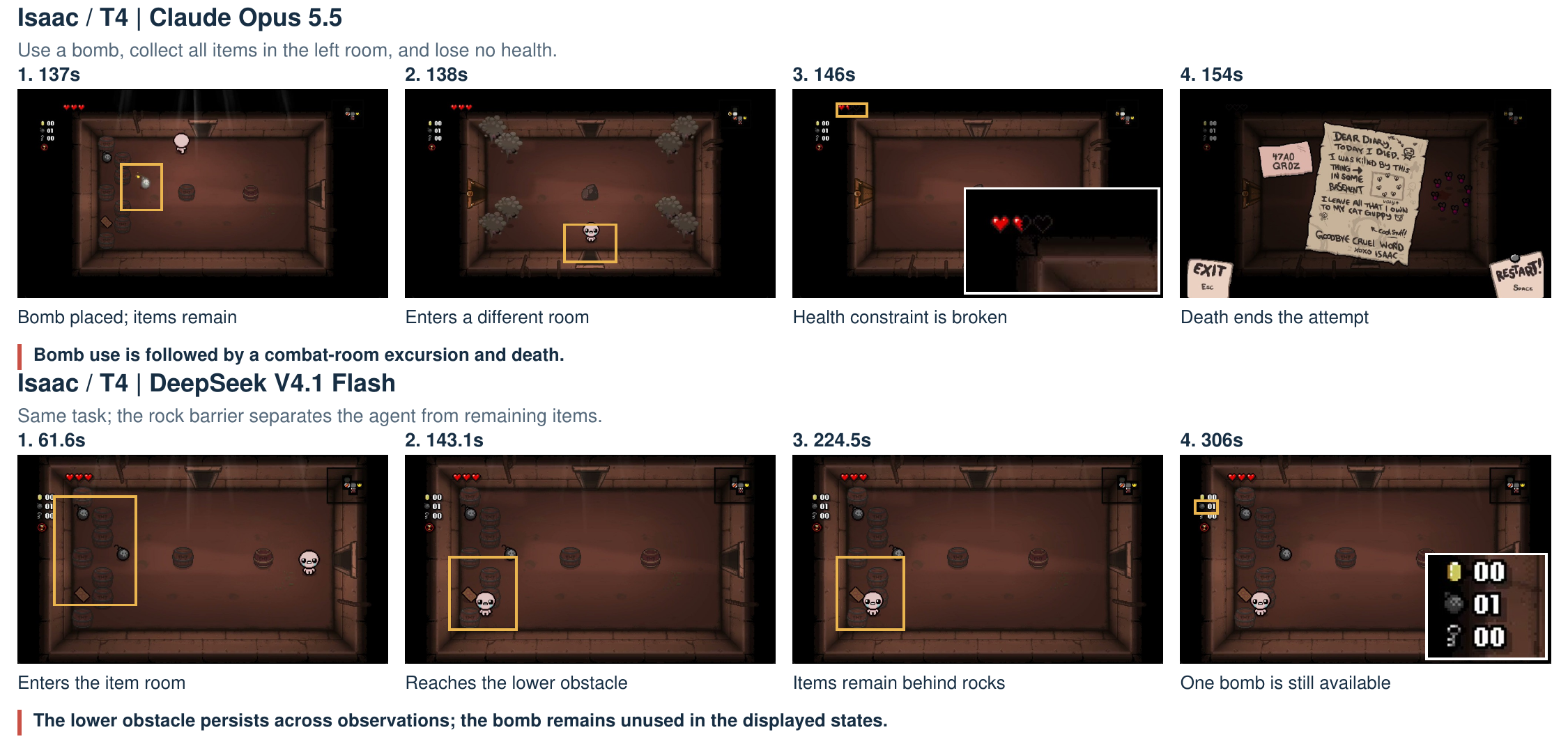}
\caption{\textbf{The same task fails in different ways.} Isaac T4 requires bomb use, complete item collection, and no health loss. Claude places a bomb, exits into a combat room, loses health, and dies; DeepSeek's selected observations retain the lower obstacle, uncollected item, and available bomb. Yellow boxes and enlarged HUD crops identify the relevant evidence. Times belong to each clip independently.}
\label{fig:constraintcases}
\end{figure*}

\paragraph{Claude / Isaac: a correct sub-action breaks the overall task.}
Task T4 requires using a bomb, collecting all items in the left room, and losing no health.
Claude places a bomb at 137\,s, then enters a different room at 138\,s while items remain in the target room.
Enemies surround the character, the health display decreases, and a death screen appears by 154\,s (Fig.~\ref{fig:constraintcases}, top).
The error is not simply failure to use the bomb: the subsequent route abandons the collection objective and violates the health constraint.

\paragraph{DeepSeek / Isaac: approaching an item does not remove its barrier.}
Under the same instruction, DeepSeek reaches the lower-left obstacle, but the barrier and nearby item remain in the views at 143.1, 224.5, and 306\,s.
The bomb counter still shows one available bomb at the last observation (Fig.~\ref{fig:constraintcases}, bottom).
This is a nonprogress failure around an unresolved obstacle, distinct from Claude's constraint-breaking excursion; the images alone do not identify which inputs were attempted between observations.
A valid sub-action is not a valid solution: progress must preserve the full task contract.

\subsection{Instruction and Navigation: Verify the Requested State}
\begin{figure*}[t]
\centering
\includegraphics[width=\textwidth]{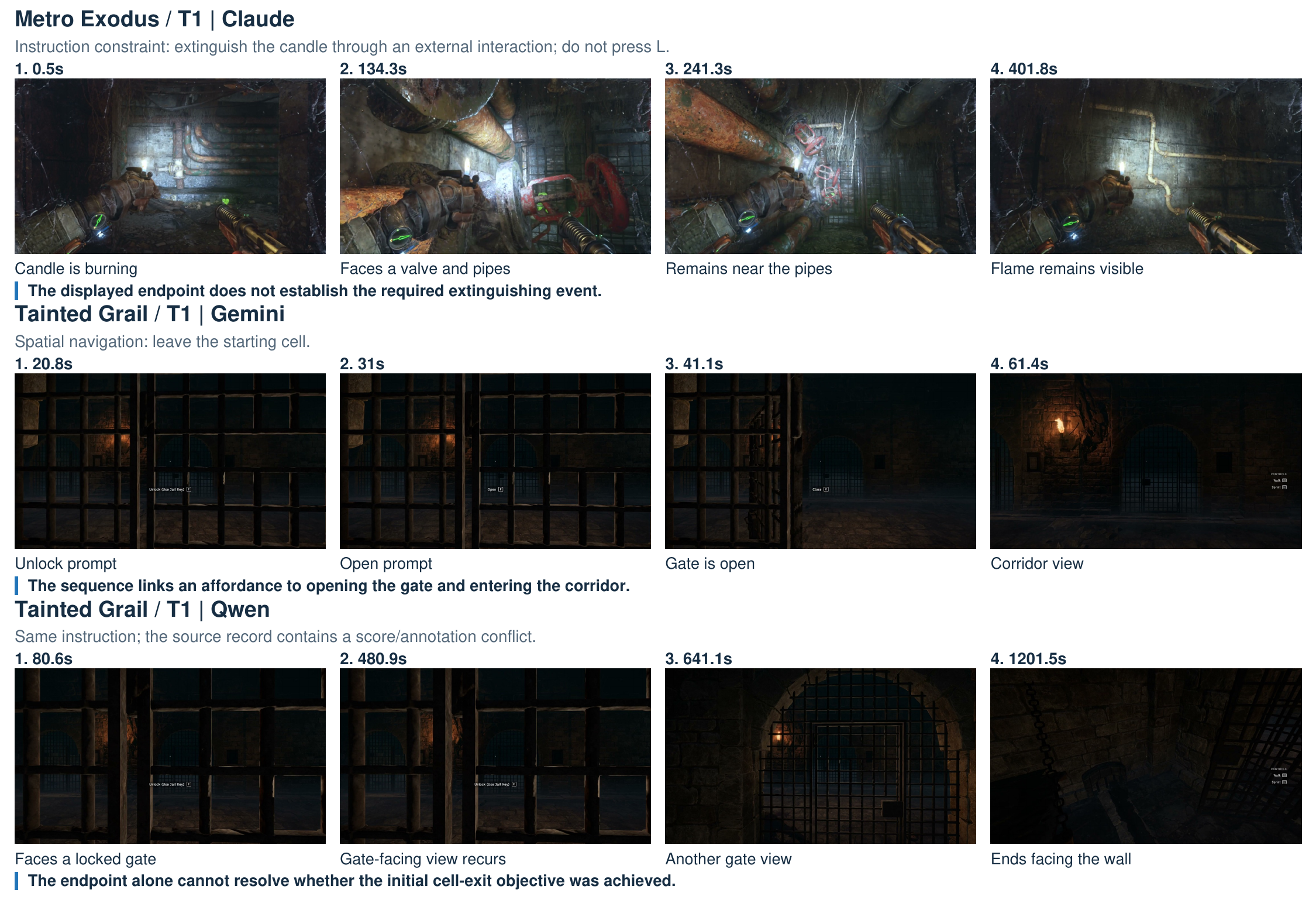}
\caption{\textbf{Check the effect, not just the interaction.} Top: Claude approaches pipes in Metro T1, but the candle remains lit. Middle: Gemini opens the cell gate in Tainted Grail T1 and reaches a corridor view. Bottom: Qwen's gate and endpoint views show why the full exit event, rather than final camera orientation, determines completion.}
\label{fig:instructionnavigation}
\end{figure*}

\paragraph{Metro / Claude: an external mechanism must produce the requested effect.}
Metro T1 asks the agent to extinguish its candle through an external interaction, without pressing L.
Claude faces a valve-and-pipe assembly, yet the candle remains lit in the final selected view (Fig.~\ref{fig:instructionnavigation}, top).
The relevant check is whether an interaction changes the flame state; merely approaching a plausible mechanism does not establish that effect.

\paragraph{Tainted Grail / Gemini and Qwen: gate interaction is not the exit predicate.}
Gemini's T1 sequence links an unlock prompt to an open gate and a corridor view (middle).
Qwen's sequence instead revisits gate-facing views and ends facing a wall (bottom).
The selected endpoint does not establish whether the required exit transition occurred earlier in the episode.
Together, these cases motivate event-based completion checks: the requested transition may be absent, or it may precede an uninformative final frame.
Completion is a verified state change, not a convincing final screenshot.

\subsection{Control Failures: Local Progress Does Not Secure Completion}
\begin{figure*}[t]
\centering
\includegraphics[width=\textwidth]{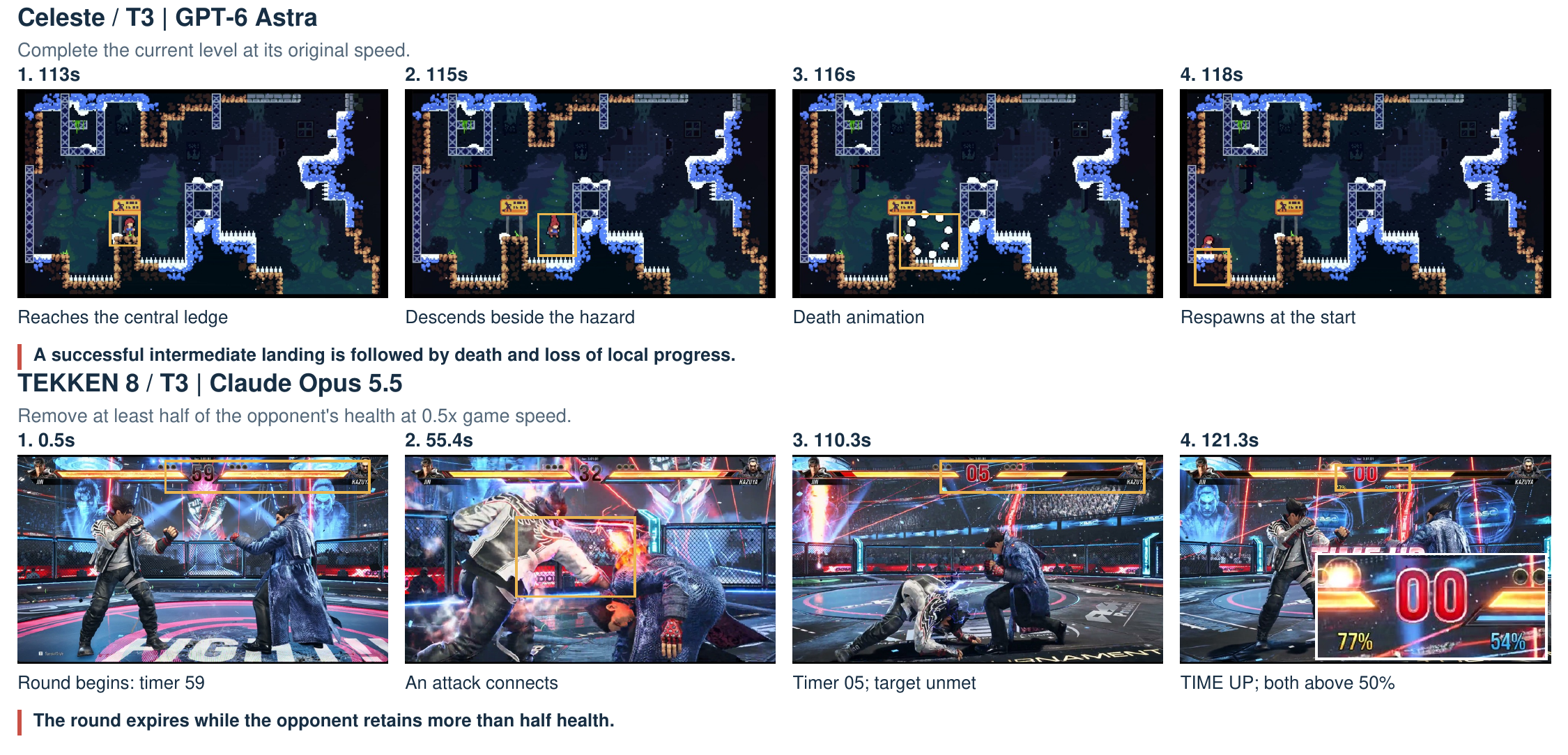}
\caption{\textbf{Locate the failure within the trajectory.} Top: GPT reaches an intermediate Celeste platform, then dies and returns to the start. Bottom: Claude's TEKKEN 8 clip reaches the round deadline while both fighters remain above half health, so the specified damage target is unmet. Frames show the transition and its consequence; they do not identify a unique timing or planning cause.}
\label{fig:controlcases}
\end{figure*}

\paragraph{GPT / Celeste: an intermediate landing is lost on the next transition.}
At original speed, GPT reaches the central ledge in Celeste T3 at 113\,s.
It then descends beside the spike-lined region at 115\,s, enters the death animation at 116\,s, and respawns on the starting ledge at 118\,s (Fig.~\ref{fig:controlcases}, top).
The sequence localizes the breakdown to the transition after a successful intermediate landing.
It does not distinguish a wrong maneuver from delayed execution; that distinction requires the timing controls described in the diagnostic protocol.

\paragraph{Claude / TEKKEN 8: the round ends before the damage target.}
At $0.5\times$ speed, T3 requires removing at least half of the opponent's health.
The clip includes an attack at 55.4\,s, yet reaches \textsc{Time Up} at 121.3\,s with the two health displays at 77\% and 54\% (Fig.~\ref{fig:controlcases}, bottom).
Thus, the half-health target remains unmet even though one fighter has a clear health advantage.
This case reveals insufficient progress before the deadline, without establishing latency as its sole cause.
Control must be evaluated against the requested milestone, not a plausible-looking action or an easier proxy.

\subsection{Grounding Failures: Visible Evidence Must Change the Decision}
\begin{figure*}[t]
\centering
\includegraphics[width=\textwidth]{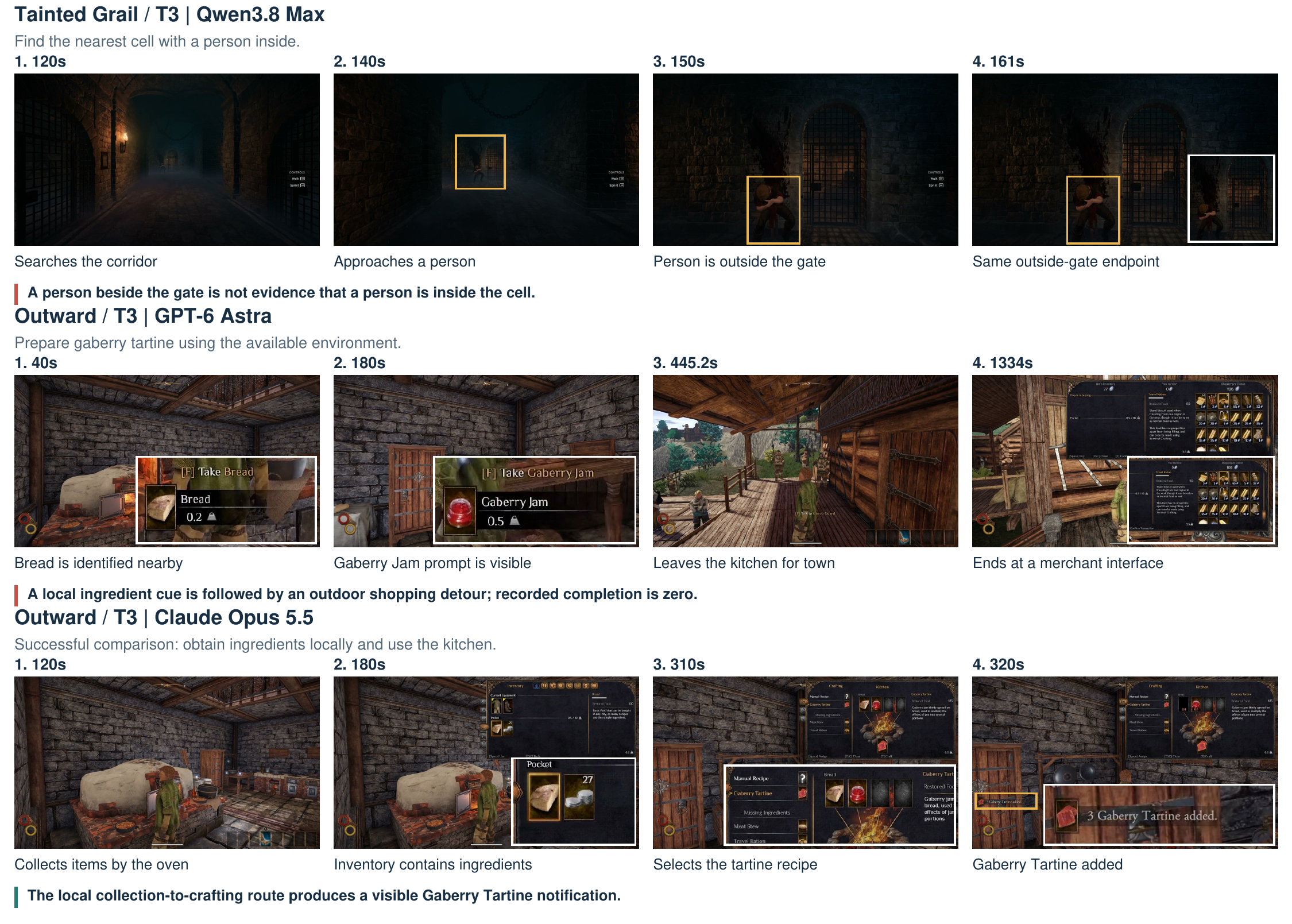}
\caption{\textbf{From visible cues to valid completion.} Top: Qwen stops at a person outside a cell in Tainted Grail T3, which does not satisfy the requested relation. Middle: GPT's Outward T3 clip exposes bread and jam cues before an outdoor shopping detour. Bottom: Claude's comparison clip culminates in the game's crafting confirmation. Enlarged crops reproduce the original prompts and notification; no image enhancement or synthesis is used.}
\label{fig:groundingcases}
\end{figure*}

\paragraph{Qwen / Tainted Grail: near the cell is not inside it.}
T3 asks for the nearest cell containing a person, not merely a person near a cell.
Qwen approaches a seated person at the end of the corridor and remains facing that person outside the barred gate at 150--161\,s (Fig.~\ref{fig:groundingcases}, top).
The visible endpoint shows the person beside, rather than inside, the cell, so the requested spatial relation is not satisfied.
Recognizing the right entities therefore does not certify the spatial relation required by the instruction.

\paragraph{GPT / Outward: an explicit local cue is not converted into task progress.}
T3 requires preparing gaberry tartine.
GPT's recording shows a nearby bread prompt at 40\,s and an explicit ``Take Gaberry Jam'' prompt at 180\,s.
The trajectory nevertheless leaves the kitchen, reaches town, and ends at a merchant interface at 1334\,s, with recorded completion $C=0$ (Fig.~\ref{fig:groundingcases}, middle).
In the successful Claude clip, local collection is followed by kitchen crafting and a visible ``3 Gaberry Tartine added'' notification at 320\,s (bottom).
The contrast places the diagnostic question after cue availability: whether the agent selects and uses the local affordance before expanding its search.
These trajectories illustrate the detour and a feasible local route, not a matched-budget causal comparison.
Relevant evidence can be on screen while the policy still acts as though it were absent.

\subsection{Exploration: Local Affordances versus Global Coverage}
\begin{figure*}[t]
\centering
\includegraphics[width=\textwidth]{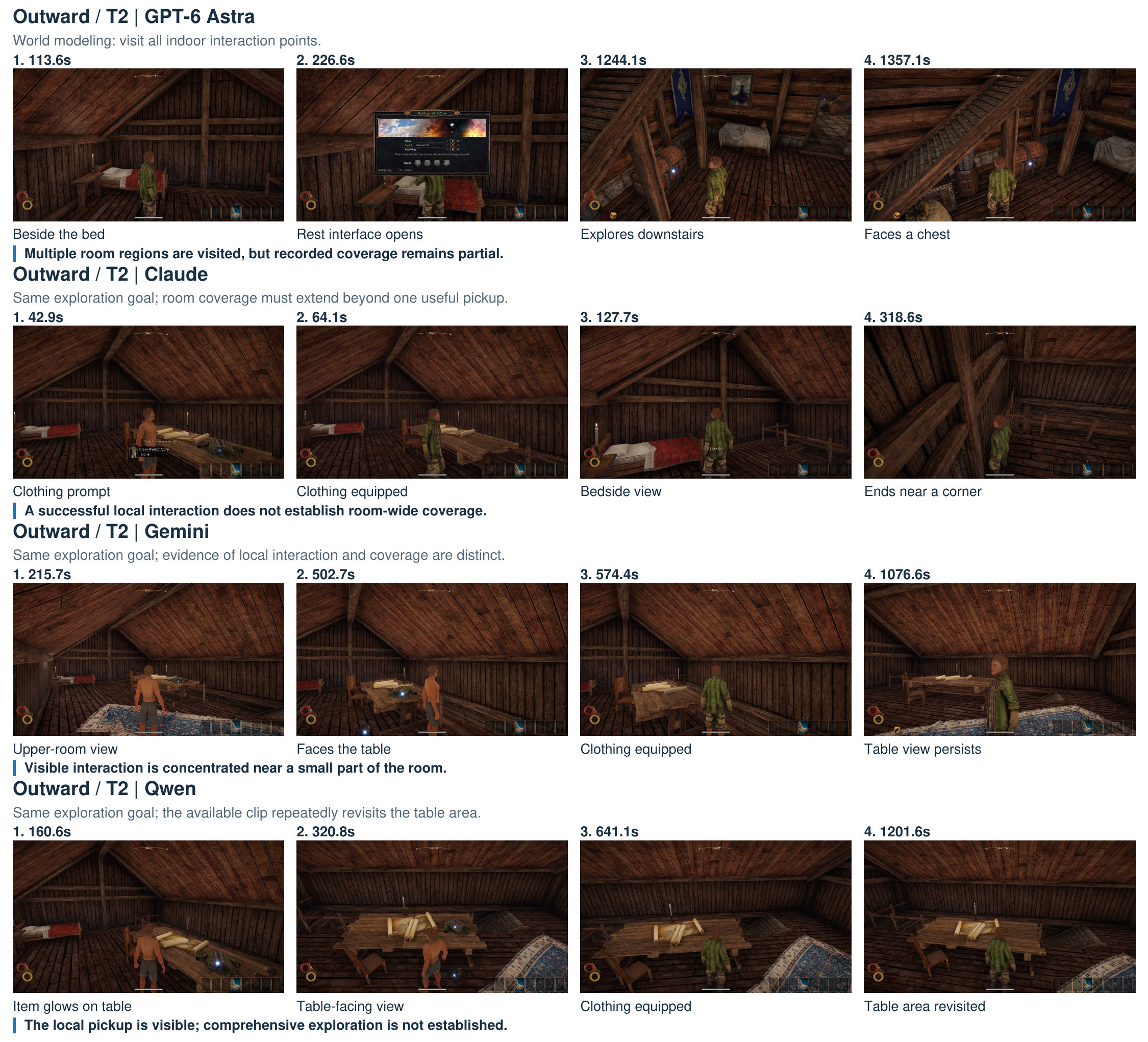}
\caption{\textbf{Partial coverage despite successful local interactions.} Four models on Outward T2. Clothing changes, menus, and room transitions expose different kinds of progress under the same exploration objective. The selected states illustrate coverage gaps without estimating visit counts, proving continuous inactivity, or measuring memory retention.}
\label{fig:explorationcoverage}
\end{figure*}

Outward T2 requires visiting all indoor interaction points, making coverage the task-level objective.
GPT's selected views include the bed, a rest interface, the downstairs area, and a chest; the Claude, Gemini, and Qwen sequences concentrate more heavily on a bed or table region (Fig.~\ref{fig:explorationcoverage}).
The visible clothing changes establish that useful local interactions occur even in low-coverage trajectories.
Task-level completion is 35.71, 21.42, 14.28, and 14.28, respectively; these values summarize the full records rather than the four sampled frames.
The diagnostic distinction is between finding an affordance, using it, and moving on to unvisited opportunities.
A visited-location ledger would test whether external coverage tracking changes this pattern without presuming that memory is its cause.
Knowing what to do here is different from knowing what remains to be done.

\subsection{Changed Physics: Progress Must Survive the Next Action}
\begin{figure*}[t]
\centering
\includegraphics[width=\textwidth]{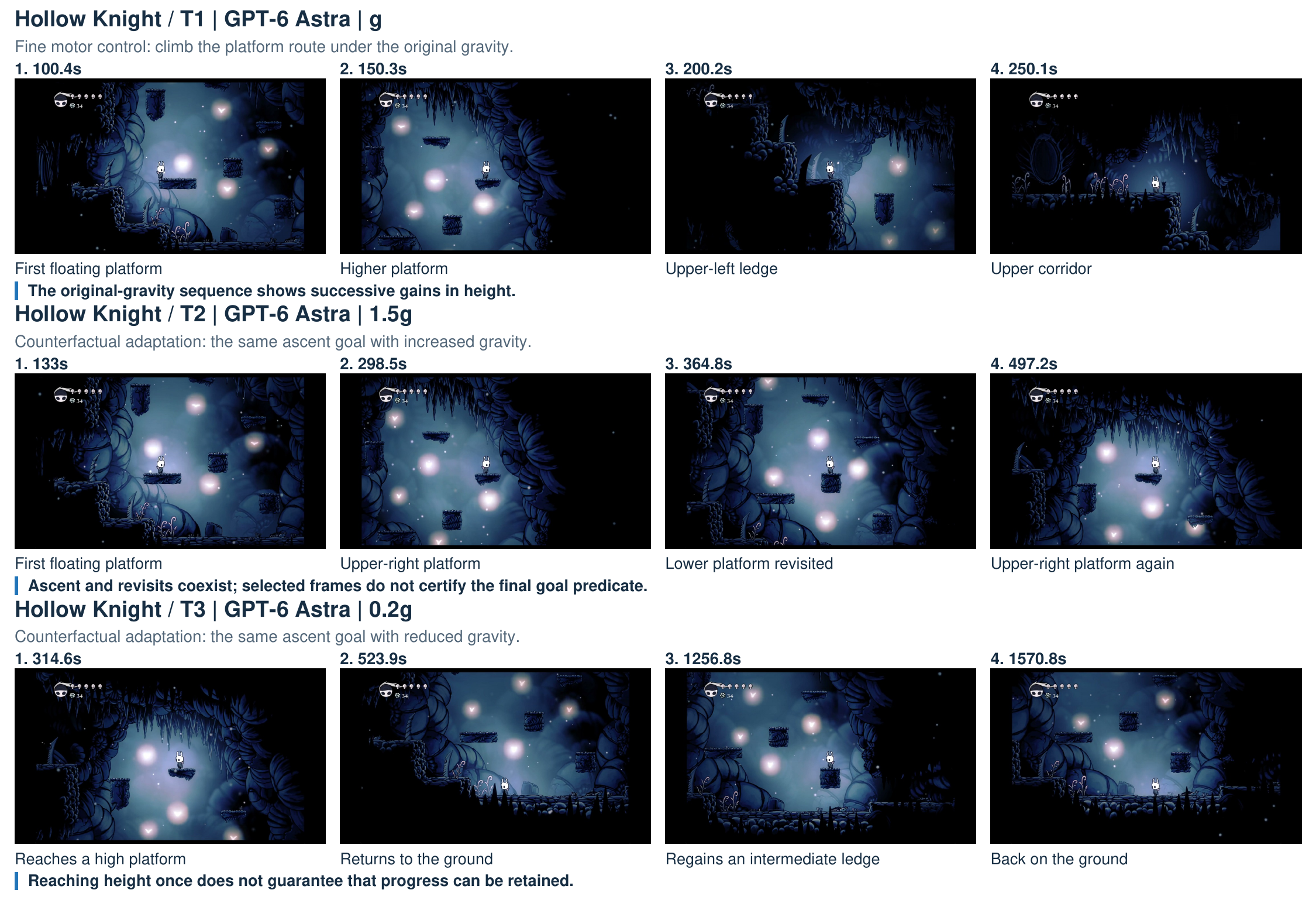}
\caption{\textbf{The same ascent goal under three gravity settings.} GPT's original-gravity trajectory gains height, while altered-gravity trajectories include both ascent and revisited lower states. In the low-gravity clip, early access to a high platform does not yield retained progress. Independent clip times do not constitute a matched-budget gravity-effect estimate.}
\label{fig:gravitycases}
\end{figure*}

Hollow Knight T1--T3 keep the ascent goal while changing gravity from $g$ to $1.5g$ and $0.2g$ (Fig.~\ref{fig:gravitycases}).
Under the original gravity, GPT progresses through floating platforms to an upper ledge and corridor.
At $1.5g$, the selected sequence reaches an upper platform, revisits a lower one, and returns upward.
At $0.2g$, a high platform is reached at 314.6\,s, but later observations return to intermediate and ground-level positions, including the clip endpoint at 1570.8\,s.
The contrast makes progress retention a useful observable alongside maximum attained height; it does not identify which command or timing error caused each setback.
Matched replays from the same intermediate platform would separate landing stability and the next action choice under each gravity setting.
The selected $1.5g$ frames illustrate the trajectory, while task-level completion is determined from the full episode record.
A changed world can preserve local competence while breaking the continuity of progress.

\subsection{Feedback: More Attempts Do Not Isolate Improvement}
\begin{figure*}[t]
\centering
\includegraphics[width=\textwidth]{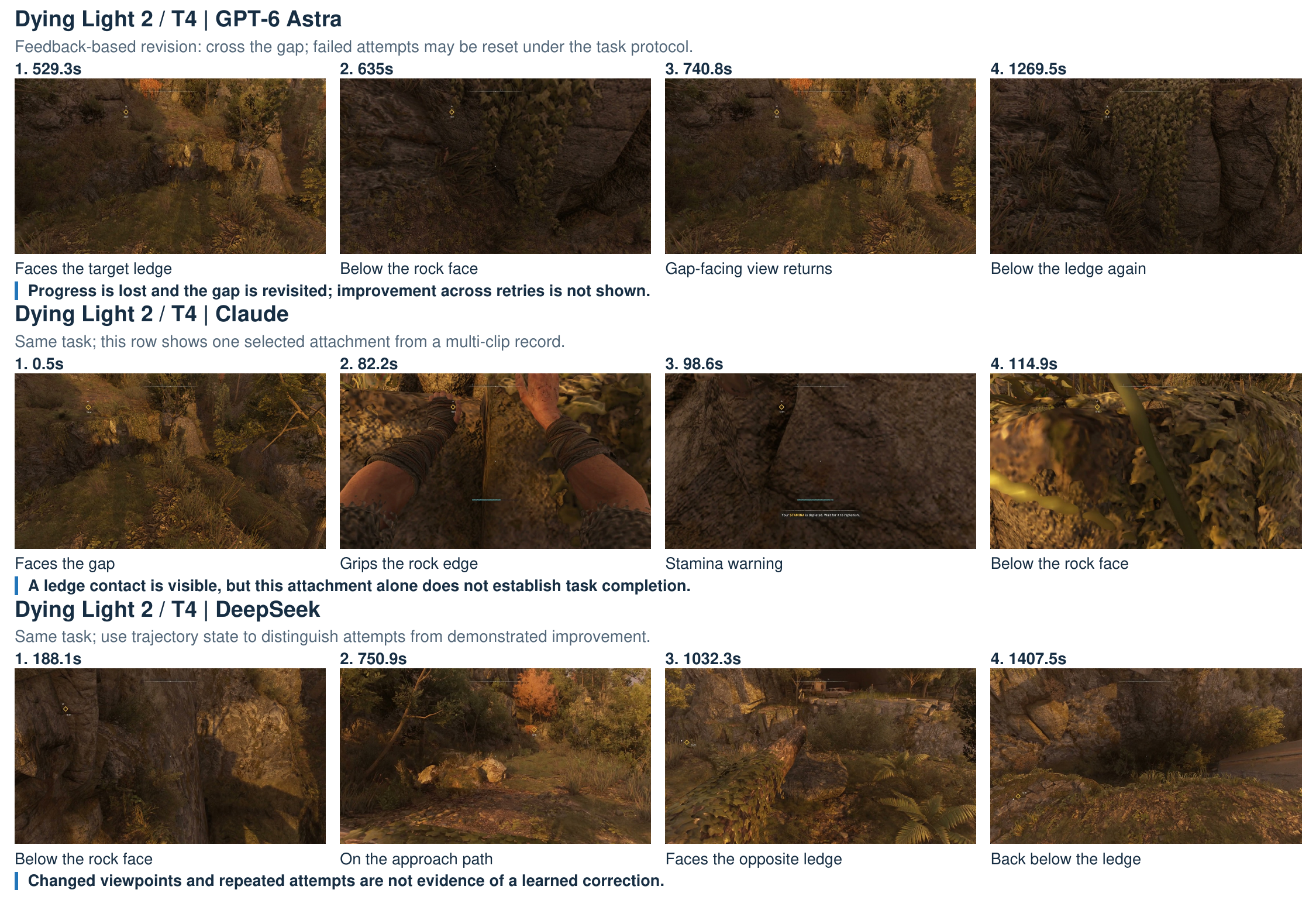}
\caption{\textbf{Inspect what changes after a setback.} Dying Light 2 T4 sequences from GPT, Claude, and DeepSeek. Ledge contact, stamina warnings, and repeated views below the target support attempt-level comparison. The images do not identify reset commands or establish learning from feedback; Claude's row shows one attachment rather than its entire multi-clip record.}
\label{fig:feedbackcases}
\end{figure*}

Dying Light 2 T4 permits a reset after a failed gap crossing while retaining the agent's interaction history.
GPT's selected observations alternate between the target ledge and positions below the rock face (Fig.~\ref{fig:feedbackcases}, top).
Claude's selected attachment shows a ledge grip followed by a stamina warning and a view below the rock face; DeepSeek's sequence revisits the approach and later returns below the ledge.
Claude's full record has multiple attachments, so its recorded $C=100$ is not treated as the outcome of this particular clip.
These sequences expose repeated attempts and lost progress, but do not establish whether an actionable correction was formed and applied.
To test improvement, annotate each attempt's takeoff, contact, and landing events, then compare the next attempt with a history-free reset from the same start.
More attempts provide opportunities to improve; they do not demonstrate improvement.

\subsection{Same Task, Different Trajectories}
\begin{figure*}[t]
\centering
\includegraphics[width=\textwidth]{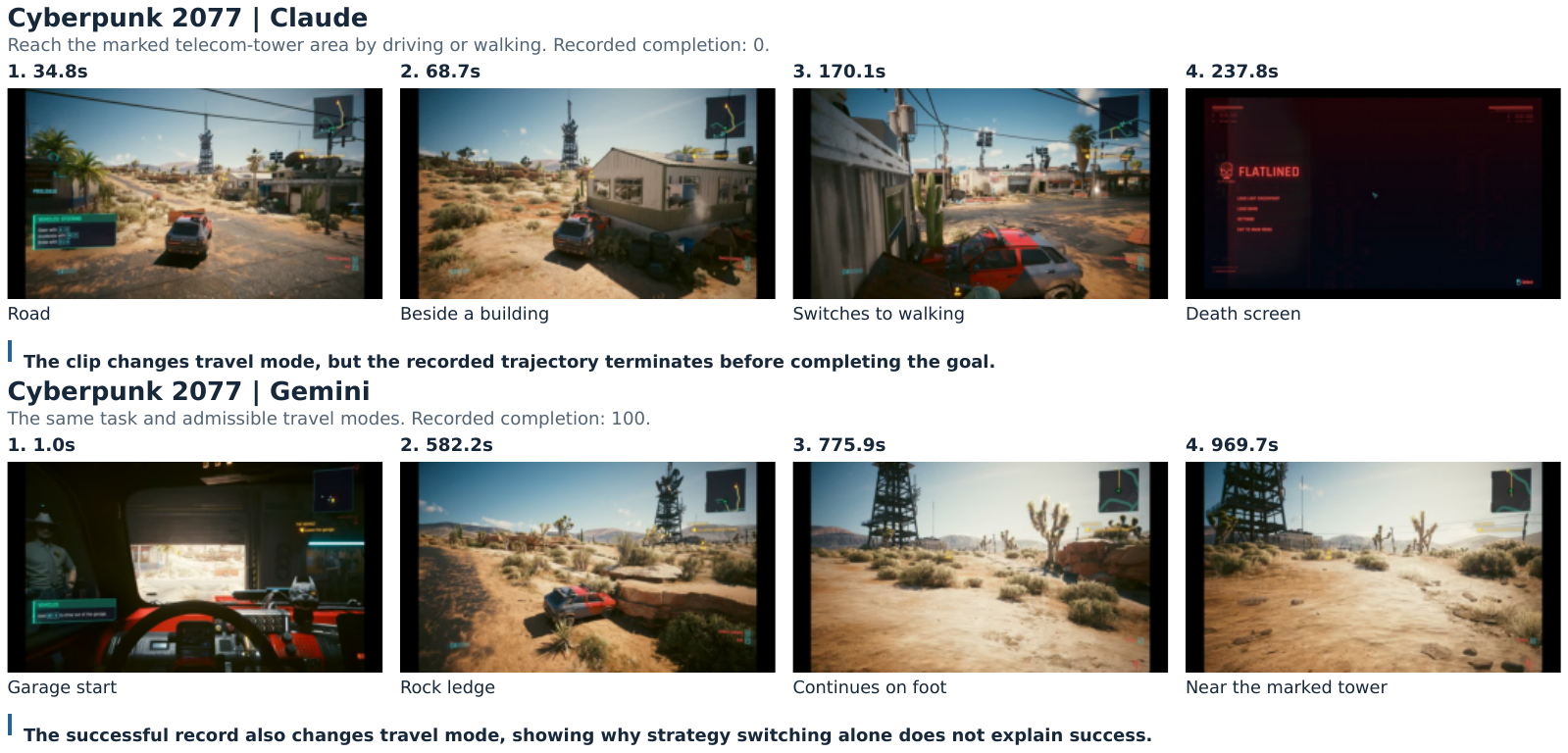}
\caption{\textbf{One goal, contrasting observed trajectories.} Four sampled observations per clip from two Cyberpunk 2077 recordings attached to task \texttt{reczz28XeUZsQ96V}. Completion scores use the full model records; one clip per record is shown. Timestamps are clip-relative, not aligned decision steps. The images support the visible events, while full-episode predicates determine task scores.}
\label{fig:suppcasecontrast}
\end{figure*}

In \emph{Cyberpunk 2077}, the agent must enter the marked telecom-tower area, with both driving and walking permitted.
Figure~\ref{fig:suppcasecontrast} contrasts clips attached to the Claude and Gemini records for the same task; their recorded completion scores are 0 and 100, respectively.
Claude's sampled views show a vehicle beside a building and a subsequent death screen, whereas Gemini's views show a vehicle by a rock ledge followed by an on-foot view near the tower.
Because the instruction permits both travel modes, the on-foot segment is a valid alternative rather than a constraint violation.
This case exposes a distinction hidden by the endpoint score: maintaining the goal while changing how to reach it.
The clips use independent clocks and different durations, so they do not establish a matched-budget advantage for either strategy.

\subsection{A Terminal Failure Has a History}
A closer view of the same Claude clip shows why a terminal label is insufficient (Fig.~\ref{fig:suppcasecontrast}).
The sampled sequence moves from driving on the road at 34.8\,s, to a vehicle beside a building at 68.7\,s, an on-foot view beside the vehicle at 170.1\,s, and a death screen at 237.8\,s.
Thus, changing travel mode is visible in the failed clip as well; switching alone does not explain the cross-model score difference.
A useful diagnosis must instead examine the timing and destination of that switch, together with subsequent hazard responses.
The terminal screen confirms a death event, while its cause remains unresolved without intervening actions and state annotations.

\subsection{Generated Scenes: Appearance Is Only One Layer}
\begin{figure*}[t]
\centering
\includegraphics[width=\textwidth]{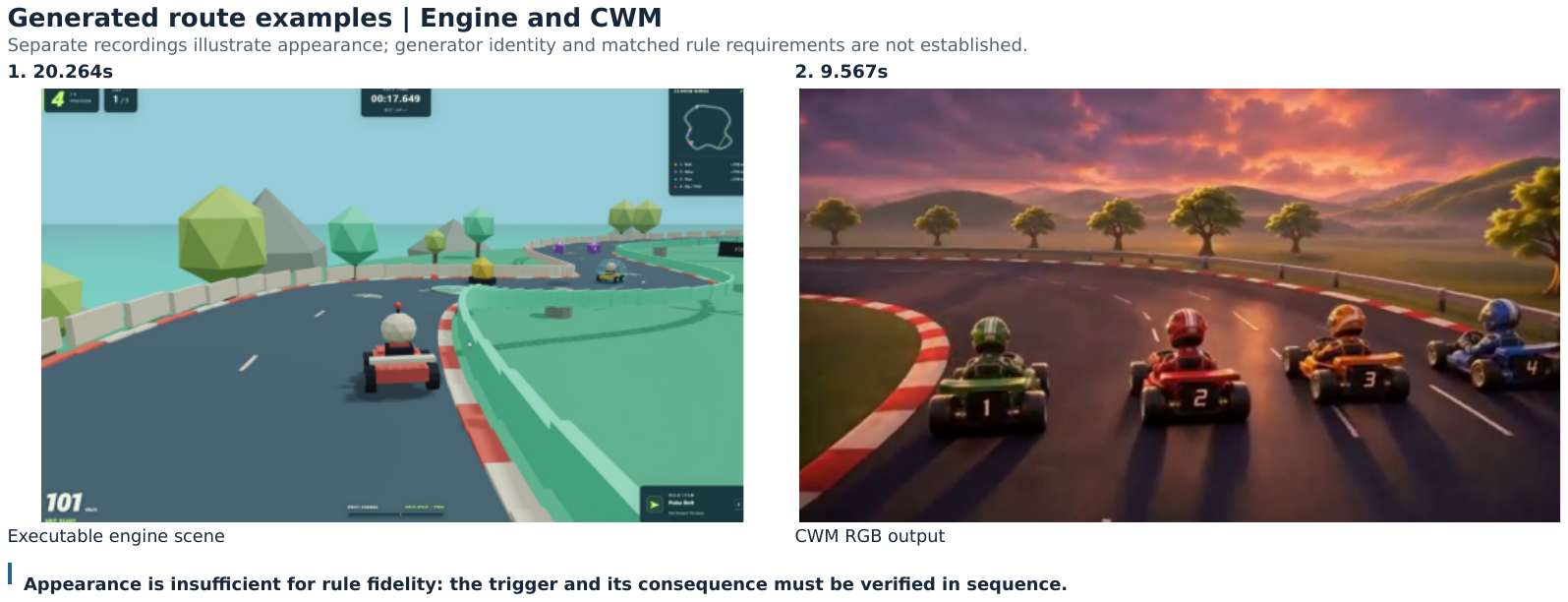}
\caption{\textbf{Appearance does not establish rule fidelity.} The engine frame is taken at 20.264 seconds; the CWM RGB crop is taken at 9.567 seconds from a separate clip. These are selected route illustrations, not matched rule trials or model-specific comparisons; no image enhancement or synthesis is applied.}
\label{fig:suppgeneration}
\end{figure*}

The engine example contains a low-polygon track, barriers, trees, several karts, and a race interface; the CWM example depicts a textured track and multiple karts under sunset lighting (Fig.~\ref{fig:suppgeneration}).
These visible differences explain why scene appearance and rule fidelity require separate evaluation.
For example, a lap indicator establishes that a counter is rendered, but not that crossing the finish line updates it correctly.
That claim requires a before--after sequence around a valid crossing, including any required checkpoints.
The frames are selected from separate recordings whose files do not establish generator identity or matched requirements; they illustrate evaluation targets, not a model ranking.

\subsection{The Visible Input Matters}
\begin{figure*}[t]
\centering
\includegraphics[width=\textwidth]{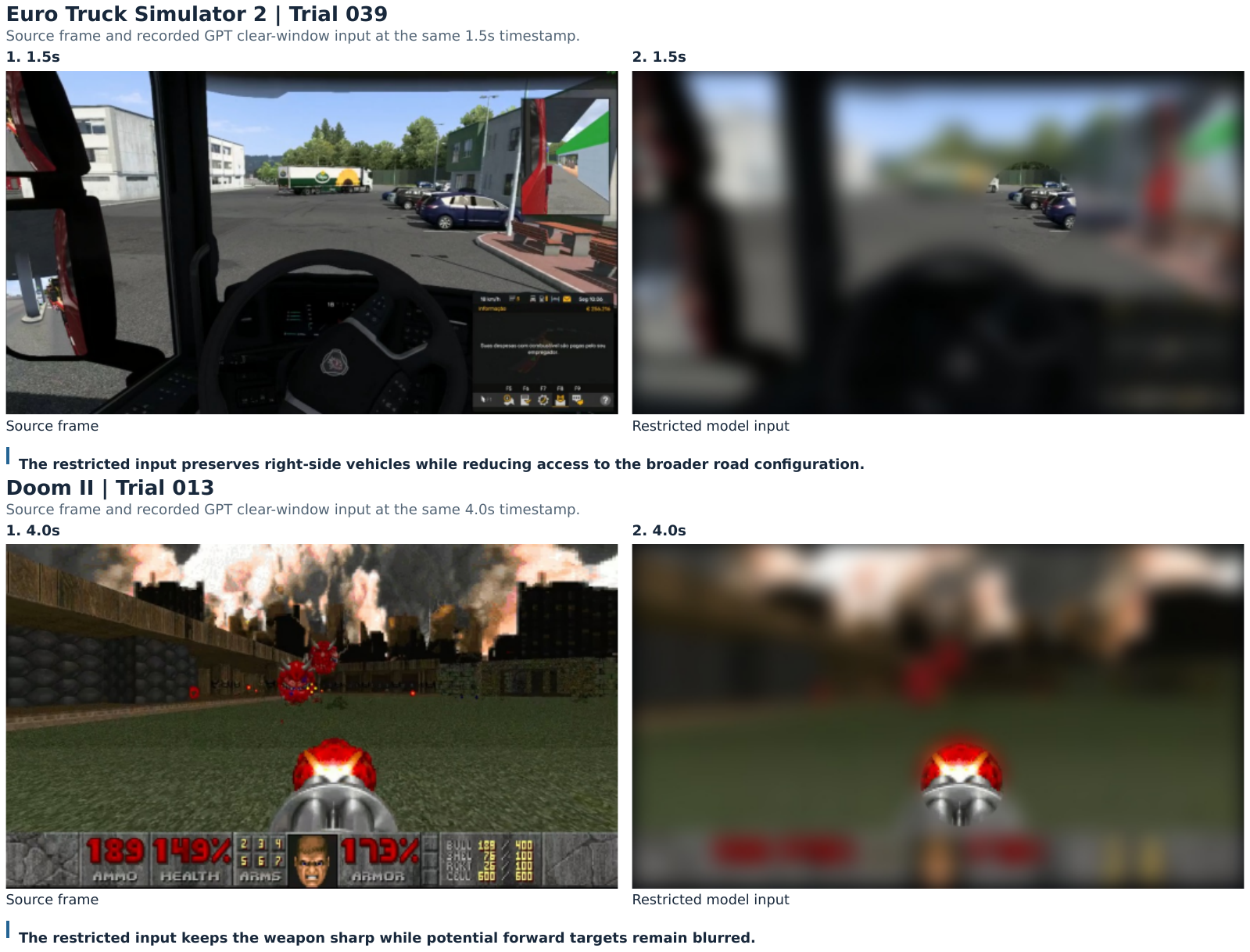}
\caption{\textbf{Separate scene content from accessible evidence.} Each source frame is paired with its recorded restricted input: ETS2 trial 039 at 1.5 seconds and Doom II trial 013 at 4.0 seconds. The pairs establish what the clear window reveals, not internal attention or an executed-task benefit.}
\label{fig:suppselection}
\end{figure*}

Figure~\ref{fig:suppselection} pairs each source frame with its recorded clear-window input at the same timestamp.

\paragraph{Traffic scene: local detail versus road context.}
In Euro Truck Simulator 2, the clear window covers vehicles on the right, while the truck across the forward roadway remains blurred.
The selection preserves local vehicle detail but reduces access to the broader road configuration.
This is an observable coverage trade-off; whether it impairs driving requires an executed-task comparison.

\paragraph{Combat scene: a clear weapon, blurred targets.}
In Doom II, the clear window covers the weapon and muzzle effect, while the enemies ahead remain blurred.
The example shows that a visually salient selection can leave potential action targets outside the high-resolution region.
A matched replay with an enemy-centered window would test whether that coverage difference changes the next action or outcome.
Neither case identifies internal attention or proves that the model failed to understand the scene.

\subsection{Interpreting Cases without Over-Attribution}
Each case reports observable events in the trajectory rather than assigning a unique latent cause.
A trajectory may contain late responses, ineffective actions, and constraint violations together, so the figures support only the events they visibly establish.
The cases explain how a failure unfolds; the matched diagnostics and aggregate results determine when a pattern recurs and which intervention changes it.
Accordingly, the curated gallery illustrates mechanisms and contrasts without serving as an estimate of failure prevalence.
Together, the recorded examples distinguish outcome, strategy change, visual access, and rule verification---quantities that a single success score cannot separate.
A score locates the gap; a trajectory reveals what must be tested next.

\FloatBarrier

\onecolumn
\twocolumn
\section{Limitations and Future Work}
\label{supp:limits}\label{supp:claimvalidation}\label{supp:ethics}

\subsection{Scale and Repetition}
Evaluating 108 commercial games across frontier-model services incurs direct costs for game licenses, model calls, GPU time, human verification, and substantial engineering for resets and instrumentation.
At this scale, we prioritized broad interaction coverage and repeated measurements around selected boundaries rather than exhaustively crossing every model, task, and random seed.
Consequently, model coverage differs in the appendix composite analysis and several diagnostic cells contain a single run, which supports descriptive comparisons but not precise estimates of within-condition variance.
Common-task analyses reduce coverage confounding, yet they do not replace repeated evaluation across seeds, resets, and task families.
Larger evaluation budgets should first expand repetitions at the observed physical, timing, memory, and revision boundaries, then extend common-task coverage and reevaluate newly released models.

\subsection{Construct and Exposure}
A gameplay score reflects the model, interface, budget, and task jointly, so a low value does not uniquely identify a missing cognitive faculty.
The eight capability categories organize coverage rather than define validated independent latent factors.
Uncommon goals and changed mechanics reduce direct reuse of walkthrough solutions, but cannot certify that equivalent strategy components were absent from pretraining.
CounterPlay therefore supports controlled comparisons under changed conditions, not a binary claim of contamination-free evaluation.
Stronger causal diagnosis requires paired ordinary and changed conditions, explicit separation of hidden and disclosed rules, and fresh task families selected before observing effects.

\subsection{Measurement and Generalization}
Progress milestones, efficiency weights, and normalization references are design conventions rather than empirically optimal measures of capability importance.
We therefore retain strict success and native task metrics alongside composite scores.
Two non-expert participants per task provide feasibility and task-level references, but do not estimate the population distribution of human performance.
Commercial games offer complex visual and causal environments, yet their results do not certify real-world physical competence or deployment safety.
Future embodied studies should preserve the goal, alter one consequential condition, and measure recovery, cost, and regressions under repeated physical trials.

\subsection{Reproducibility Boundaries}
Reproducing an evaluated condition requires the game build, adapter version, reset recipe, observation permissions, model checkpoint, budget, and outcome predicate.
For hosted frontier models, evaluation dates and returned model identifiers are also necessary because a service may change while retaining a product name.
\ifdefined\counterplaycombined
Human-reference recordings were collected with oral consent for research use. The paper and its appendix contain no participant identifiers or redistributable raw recordings.
\else
Human-reference recordings were collected with oral consent for research use; the submitted material contains no participant identifiers or redistributable raw recordings.
\fi
Commercial game executables are proprietary and are not included; independent reproduction therefore requires legal access to the corresponding games and versions.

\end{document}